\documentclass[table]{ai2style/ai2}

\usepackage[utf8]{inputenc}
\usepackage[T1]{fontenc}
\usepackage{microtype}
\usepackage{url}
\usepackage{amsmath}
\usepackage{amssymb}
\usepackage{amsfonts}
\usepackage{amsthm}
\newtheorem{definition}{Definition}
\usepackage{booktabs}
\usepackage{tabularx}
\usepackage{placeins}
\usepackage{makecell}
\usepackage{multirow}
\usepackage{graphicx}
\usepackage{xspace}
\usepackage{enumitem}
\usepackage{multicol}
\usepackage{algorithm}
\usepackage{algpseudocode}
\usepackage{pgfplots}
\pgfplotsset{compat=1.17}

\definecolor{rateGood}{HTML}{1B7837}
\definecolor{rateBad}{HTML}{B2182B}
\definecolor{rateMid}{HTML}{6E6E6E}

\newcommand{\vhead}[1]{\rotatebox[origin=l]{90}{\renewcommand{\arraystretch}{0.9}\makecell[l]{#1}}}
\newcolumntype{C}{>{\centering\arraybackslash}X}

\setlist[itemize]{leftmargin=*,itemsep=0em,parsep=0.3em,topsep=0.3em}
\setlist[enumerate]{leftmargin=*,itemsep=0em,parsep=0.3em,topsep=0.3em}
\DeclareUnicodeCharacter{2212}{\ensuremath{-}}

\definecolor{ai2offwhite}{HTML}{FBF4EE}
\definecolor{ai2darkgreen}{HTML}{105257}
\definecolor{neutralFive}{HTML}{838383}

\newcommand{\tb}{\textsc{ToyBlocks}\xspace}
\newcommand{\molmo}{Molmo2-4B\xspace}

\addto\captionsenglish{}

\title{\tb: A Simulation Framework for Scalable, Controlled Experiments in Robot Manipulation}

\newcommand{\allenAiAff}{\raisebox{.28em}{\hspace{.02em}\scalebox{0.7}{\textbf{1}}}}
\newcommand{\allenAiEq}{\raisebox{.28em}{\hspace{.02em}\scalebox{0.7}{\textbf{1,*}}}}
\newcommand{\affmark}[1]{\raisebox{.28em}{\hspace{.02em}\scalebox{0.7}{\textbf{#1}}}}

\authorOne[\allenAiEq]{Naman Shah}
\authorOne[\allenAiEq]{Yejin Kim}
\authorOne[\allenAiEq]{Rohun Tripathi}
\authorOne[\allenAiEq]{Sumeet Batra}

\authorTwo[\allenAiAff]{Xinyu Zhang}
\authorTwo[\affmark{1,2}]{Tobias J\"{u}lg}
\authorTwo[\affmark{1,3}]{Jason Lee}
\authorTwo[\allenAiAff]{Jordi Salvador}
\authorTwo[\affmark{1,4}]{Stone Tao}
\authorTwo[\affmark{1,5}]{Yichen Wei}
\authorTwo[\allenAiAff]{Alvaro Herrasti}
\authorTwo[\allenAiAff]{Harikrishnan Seetharaman}
\authorTwo[\allenAiAff]{Rose Hendrix}
\authorTwo[\affmark{1,6}]{Benned Hedegaard}
\authorTwo[\affmark{1,7}]{Dongwon Son}
\authorTwo[\allenAiAff]{Wilbert Pumacay}
\authorTwo[\affmark{1,8}]{Yiqing Xu}
\authorTwo[\allenAiAff]{Winson Han}
\authorTwo[\affmark{1,9}]{Haibo Zhao}
\authorTwo[\allenAiAff]{Eli VanderBilt}
\authorTwo[\affmark{1,9}]{Arth Shukla}
\authorTwo[\affmark{1,10}]{Cornelius Braun}
\authorTwo[\affmark{1,9}]{Yi Ru Wang}
\authorTwo[\affmark{1,9}]{Ge Yan}
\authorTwo[\affmark{1,9}]{Jesse Zhang}
\authorTwo[\allenAiAff]{Max Argus}

\authorThree[\affmark{1,11}]{Florian Shkurti}
\authorThree[\affmark{1,9}]{Dieter Fox}

\newcommand{\linkicon}[1]{\raisebox{-0.15em}{\includegraphics[height=0.95em]{#1}}}

\affiliation[\allenAiAff]{Allen Institute for AI 
}
\gappto\affiliationlist{\newline}
\affiliation[\affmark{2}]{Technische Universit\"{a}t N\"{u}rnberg}
\affiliation[\affmark{3}]{Stanford University}
\affiliation[\affmark{4}]{University of California San Diego}
\affiliation[\affmark{5}]{University of Pennsylvania}
\affiliation[\affmark{6}]{Brown University}
\affiliation[\affmark{7}]{Korea Advanced Institute of Science and Technology}
\affiliation[\affmark{8}]{National University of Singapore}
\affiliation[\affmark{9}]{University of Washington}
\affiliation[\affmark{10}]{Technische Universit\"{a}t Berlin}
\affiliation[\affmark{11}]{University of Toronto}
\gpreto\affiliationlist{\begingroup\raggedright}
\gappto\affiliationlist{\par\endgroup}
\contribution[*]{Equal contribution}

\newcommand{\mdlabel}[1]{{\sffamily\bfseries #1}}
\metadata{\begin{tabular}{@{}l@{\ }l@{\hspace{2em}}l@{\ }l@{\hspace{2em}}l@{\ }l@{}}
  \mdlabel{Webpage:} & \href{https://allenai.github.io/ToyBlocks/}{allenai.github.io/ToyBlocks} &
  \mdlabel{Data:} & \linkicon{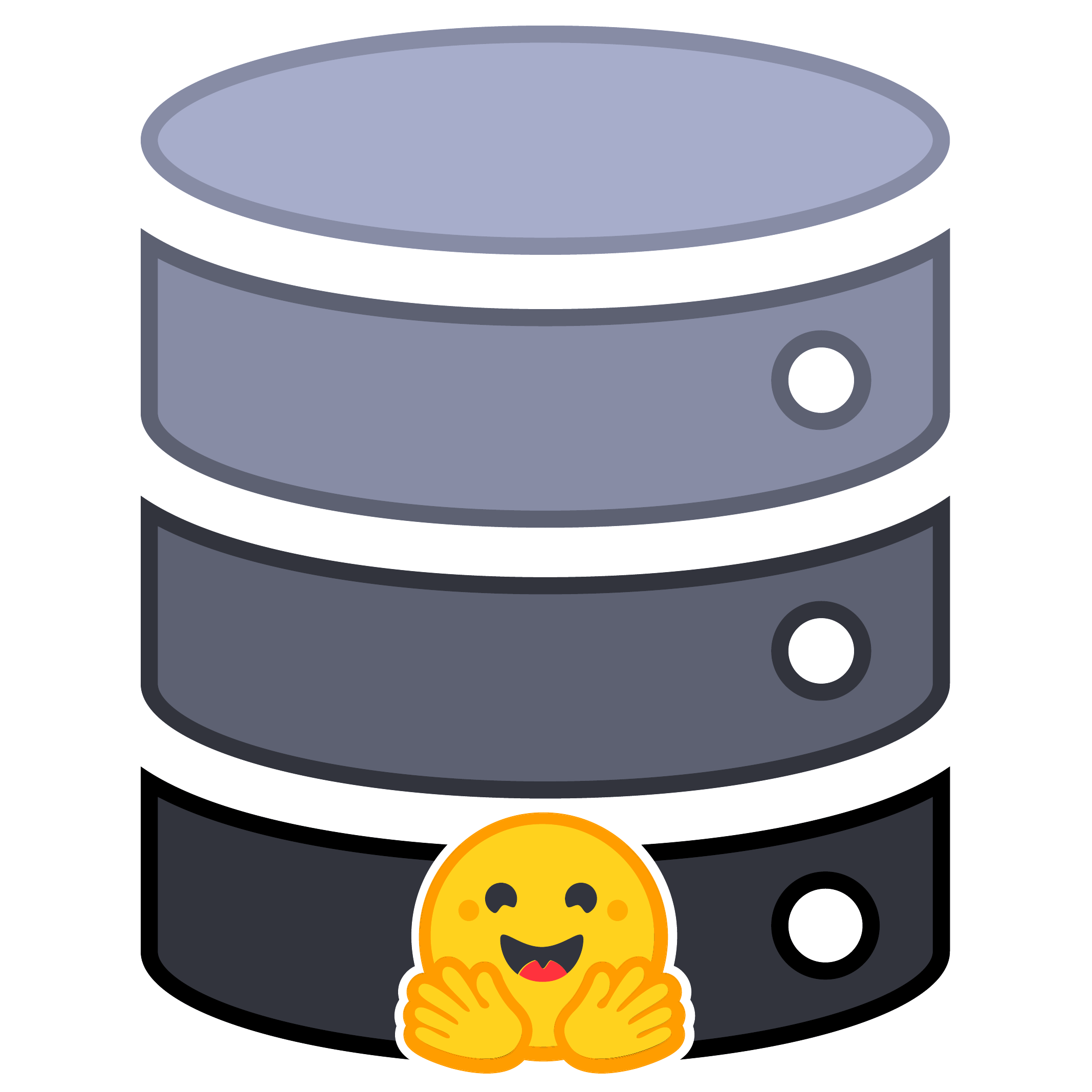}~\href{https://huggingface.co/datasets/allenai/toyblocks-v2-1M-data}{ToyBlocks datasets} &
  \mdlabel{Models:} & \linkicon{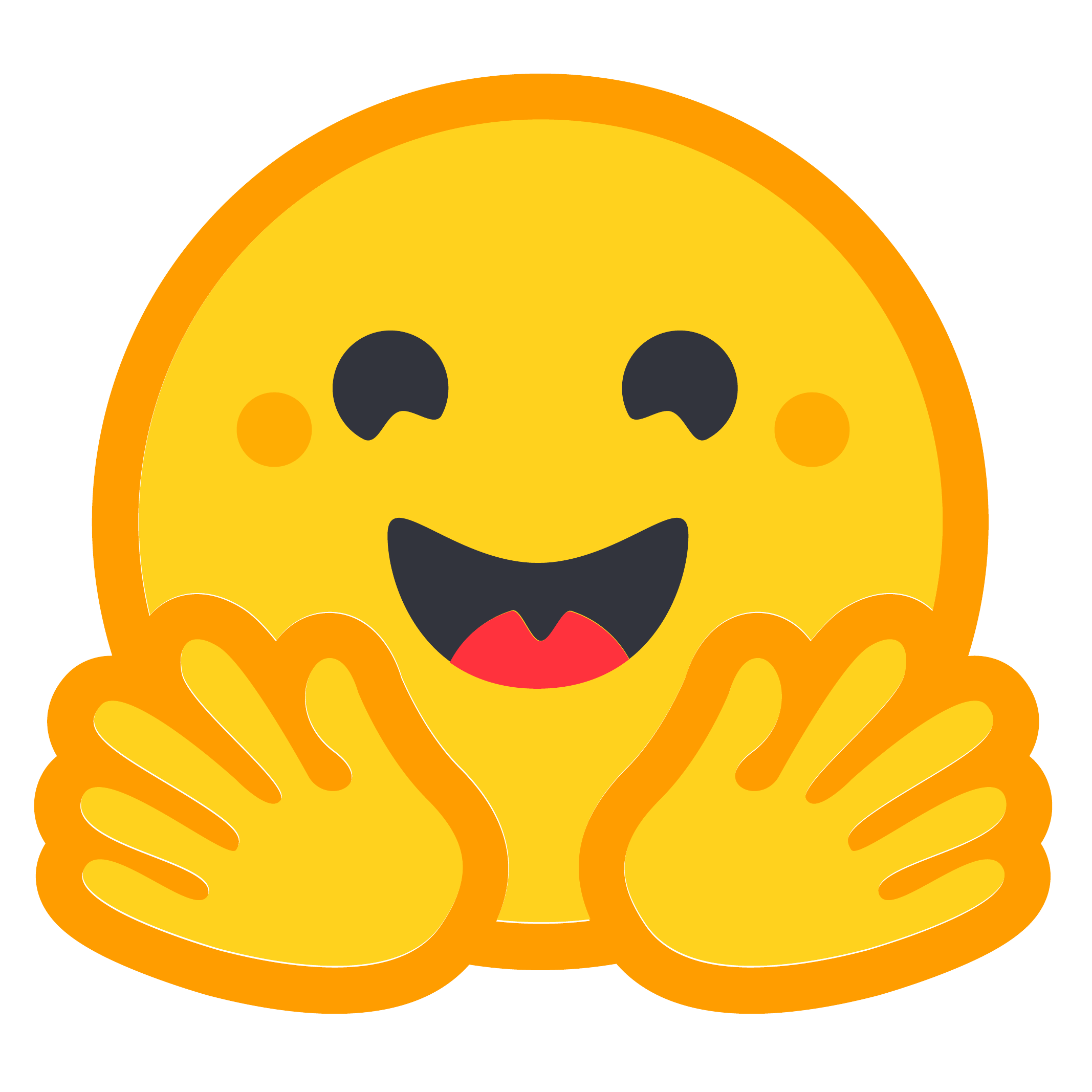}~\href{https://huggingface.co/collections/allenai/toyblocks}{ToyBlocks models} \\
  \mdlabel{Code:} & \linkicon{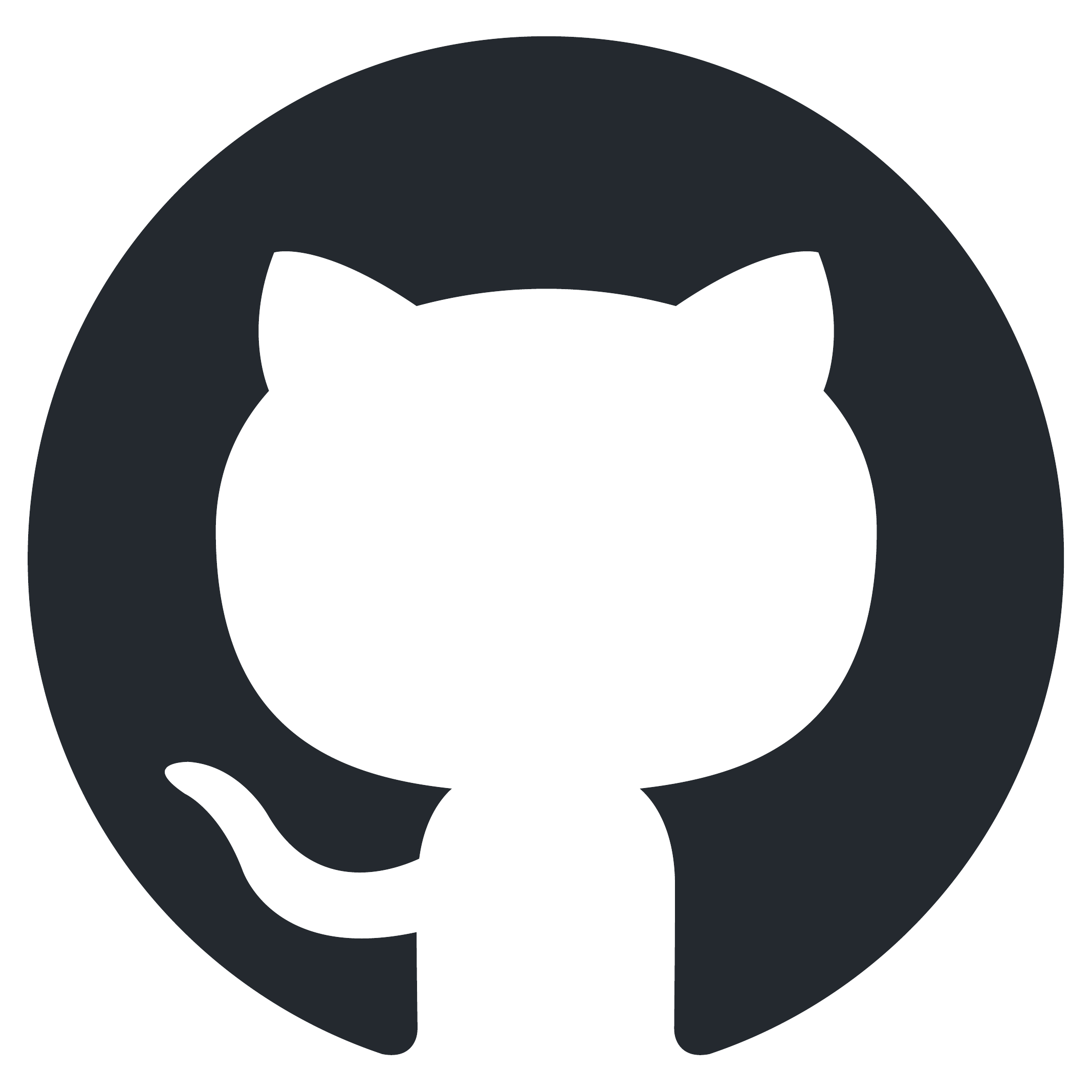}~\href{https://github.com/allenai/ToyBlocks}{ToyBlocks} &
  \mdlabel{Blog:} & \href{https://allenai.org/blog/toyblocks}{allenai.org/blog/toyblocks} &
  \mdlabel{Contact:} & \email{toyblocks@allenai.org}
\end{tabular}}

\abstract{
Evidence on how well robot foundation models generalize, or why they fail, is often inconclusive.
Real-world evaluations rarely vary camera viewpoints, object layouts, or task structure
independently, and the training data of most large robot models is not available for auditing.
Simulation benchmarks are reproducible, but they rarely provide large-scale training data or
control over how that data is generated. This paper presents \tb, a simulation framework for
contact-rich and non-prehensile manipulation of semantically annotated blocks, in which one
symbolic task specification drives data generation, policy training, and evaluation. \tb
generates verified long-horizon demonstrations without teleoperation by sequencing motion-planned
and reinforcement-learned skills with a task and skill planner across hundreds of parallel
environments, trains hierarchical and end-to-end policies on the resulting data, and evaluates them
with predicate-based measures of success and partial progress. Because the same specification is
available at evaluation time, \tb can withhold parts of the task space by construction and replace
either level of a hierarchical policy with an oracle. We use \tb for five studies. They show that
fine-tuned vision-language-action models generalize poorly to withheld workspace regions and stack
heights, and that simple changes to the training data recover much of the lost success; that the
failures of a hierarchical VLA can be attributed to its planner or to its controller; that a
frontier model acting through \tb skills plans reliably but makes perceptual errors; that video
world models predict block interactions better than latent ones; and that policies trained only
on \tb data transfer to a physical robot zero-shot. We release all code, data, models, and
training recipes.
}

\begin{document}

\maketitle

\section{Introduction}
\label{sec:intro}

Robot foundation models are trained on increasingly large datasets, yet our tools for
understanding their properties remain incomplete. For instance, some studies report that
vision-language-action (VLA) models are brittle to small changes in object layout, lighting, or
camera pose~\citep{pumacay2024colosseum,fei2025liberoplus}, while others report broad
generalization to new scenes and instructions~\citep{intelligence2025pi05}. Much of this
disagreement comes from the way evidence is collected. Real-world evaluations often change several
factors at once, so a failure observed in one scene can rarely be reproduced in another.
Additionally, because the training data of most robot foundation models is not publicly released,
outcomes cannot be attributed to the training data, which prevents a systematic investigation of
different training regimes.

\begin{figure}[t]
  \centering
  \includegraphics[width=1\linewidth]{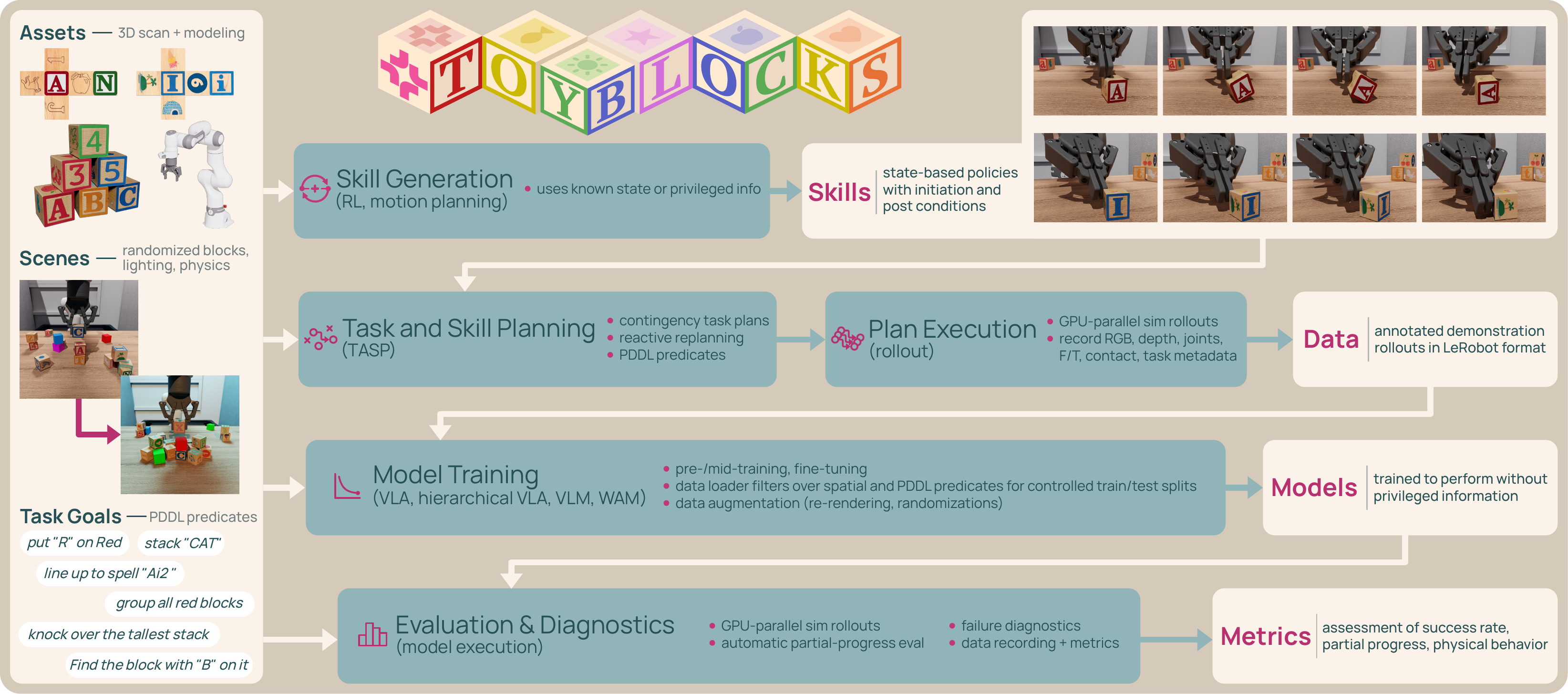}
  \caption{\tb provides tasks that are challenging for both high-level reasoning and low-level
  dexterous control, including searching for, orienting, and stacking semantic block faces
  specified by a high-level task, and precise motions such as flipping and rotating blocks. The
  semantic layout of blocks can be randomized or patterned to control task difficulty. Skills can be trained via reinforcement learning or designed manually. Demonstration data is generated automatically by task and skill planning followed by rollouts in physics simulation. Data can be filtered automatically based on various criteria to train and test models under controlled conditions, and the evaluator provides fine-grained evaluation metrics.}
  \label{fig:toyblocks}
\end{figure}

On the other hand, simulation benchmarks such as LIBERO~\citep{liu2023libero} and
RLBench~\citep{james2020rlbench} make evaluation reproducible. However, they typically come with a
small, fixed set of demonstrations, give users little control over how new data is generated, and
offer few tools for assessing reasoning capabilities and the composition of skills. This makes
existing simulation benchmarks insufficient for studying robot foundation models that act over
long time horizons and are trained in large-data regimes.

For example, consider a VLA that has been fine-tuned to stack blocks and that succeeds on the left half
of the table but fails on the right half. The failure could be due to the training data, which
may never have placed a block in that region, or due to the model, which may not be able to
extrapolate beyond the positions it has seen. It could also be due to the evaluation itself, if
the test scenes differ from the training scenes in lighting, camera pose, or block size. 
As another example, a hierarchical policy combines a high-level reasoning model, such as an LLM,  with low-level motion policies that serve as skills, such as VLAs. However, evaluating such a hierarchical policy is difficult because it is unclear which component is responsible for the observed failures.
Telling
these explanations apart requires an experiment that changes one of them while holding the
others fixed. This in turn requires control over how the training data is generated, over which
conditions appear at test time, and over how success is measured. Real-world data collection
offers none of these controls at the scale at which foundation models are trained.

This paper presents \tb, a simulation framework designed to enable controlled experiments across
a wide range of contact-rich and non-prehensile manipulation tasks. A \tb world consists of a
robot arm and blocks that are semantically annotated with letters, numbers, colors, and drawings
(Fig.~\ref{fig:toyblocks}). \tb differs from previous simulation frameworks because it provides a
comprehensive and controllable \emph{automatic data generation} system that generates verified
long-horizon trajectories without teleoperation, using GPU and CPU parallelization to scale. \tb
gives users control over the entire pipeline, from task specification
and data generation to model training, evaluation, and generalization diagnostics.

In this paper, we use \tb to investigate five questions: (1) How well do
low-level motion policies, such as VLAs, generalize to unseen spatial and structural configurations that are withheld
from their training data, and which changes to the training data improve their generalization?
(2) How do failures of a hierarchical policy divide between its high-level planner and its
low-level controller as tasks become harder? (3) How well do frontier models plan, search, and
learn about skills when they act through skill-level tool calls? (4) How accurately do
action-conditioned world models predict block interactions, and are their rollouts useful as
training data? (5) Do policies trained only on \tb data transfer to a physical robot?

Our empirical evaluation shows that (a) fine-tuned VLAs generalize poorly to held-out spatial
regions, with an average relative drop of 84\% in success, while randomizing the
initial robot pose within the training region decreases the relative drop to 30\%, and co-training and delta actions improve
generalization further; (b) replacing the oracle low-level controller of a hierarchical VLA with
ManiFlow~\citep{yan2025maniflow} lowers its success rate by 16 points on average, and hierarchical VLA performance degrades
when blocks must be re-oriented or searched for; (c) a frontier model acting through \tb tools solves 30/30 classical planning block-stacking problems, but only 63\% of search-and-spell problems, in which it has to find the letters of a word among the blocks, with most errors due to perception details; in a separate study with skills that fail in designed ways, the skill descriptions the model learns from its own experiments raise its success on stacking tasks from 24\% to 63\%; (d) video world models predict block interactions better than latent world
models, and adding world-model rollouts from a region without demonstrations raises policy success
there from 19\% to 74\% with Wan~2.2 (32--74\% across video WMs); and (e) policies trained only on
\tb data transfer to a Franka FR3 zero-shot, with 69.2\% skill-level success on
the real robot compared with 71.8\% in simulation.

The main contributions of this paper are: (1) a high-throughput, scalable data generation system
with two components, a task and skill planner that compiles symbolic task specifications into
verified and labeled long-horizon demonstrations, and an integrated reinforcement learning (RL)
framework for training low-level skills; (2) a training pipeline for hierarchical and end-to-end
policy models, paired with a GPU-parallelized evaluation and diagnostics suite that supports
oracle substitution at either level; (3) a sim-to-real pipeline that deploys policies trained on
\tb data on a physical arm; and (4) five studies that use the framework to probe the
generalization of low-level policies, attribute the failures of hierarchical policies, evaluate
frontier models acting through tools, benchmark action-conditioned world models, and measure
sim-to-real transfer. We make all the code, data, models, and training recipes publicly available.

\subsection{Why blocks?}
\label{sec:why-blocks}

\begin{figure}[t]
  \centering
  \setlength{\tabcolsep}{2pt}
  \begin{tabular}{ccc}
    \includegraphics[width=0.27\linewidth]{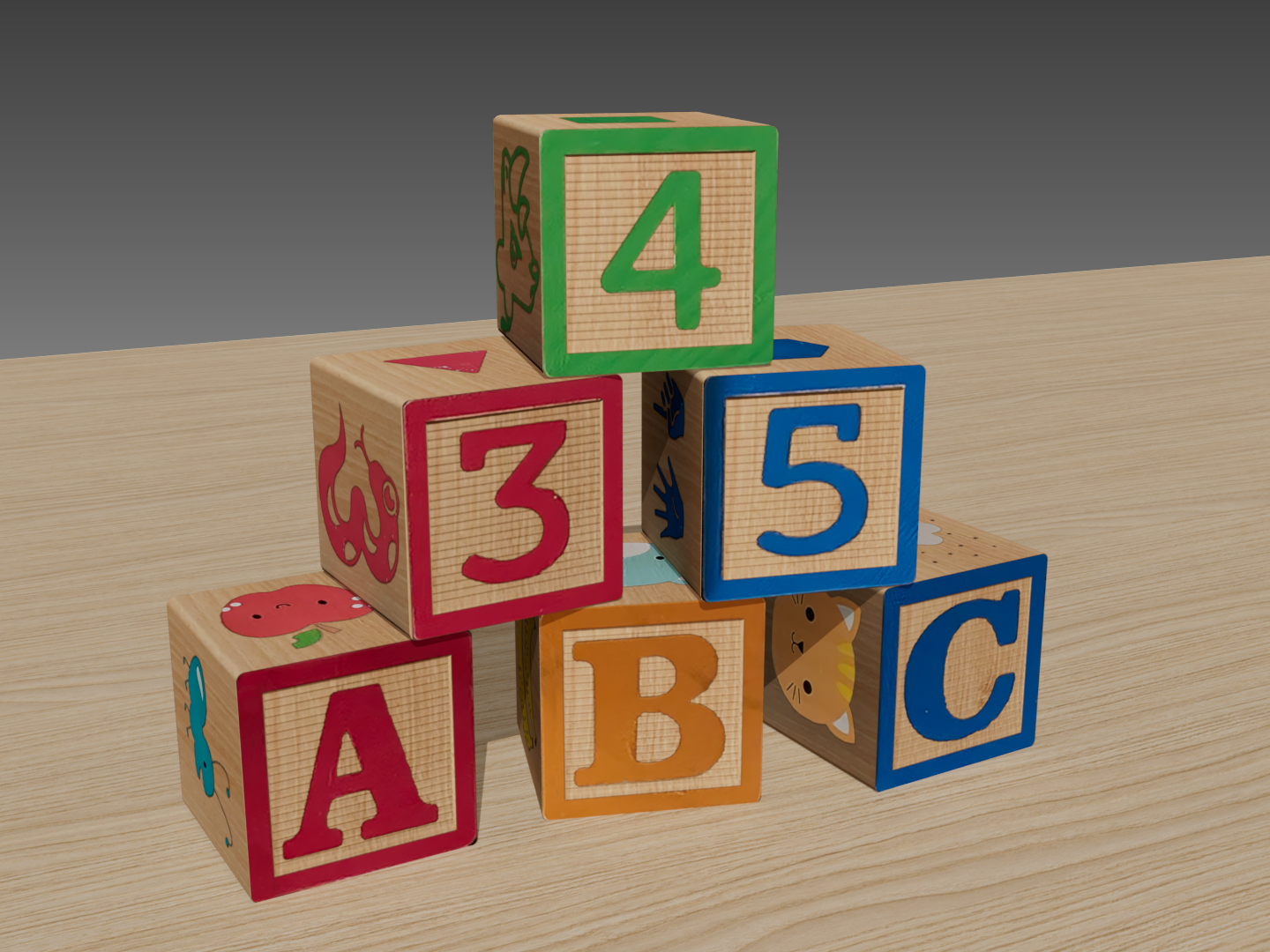} &
    \includegraphics[width=0.27\linewidth]{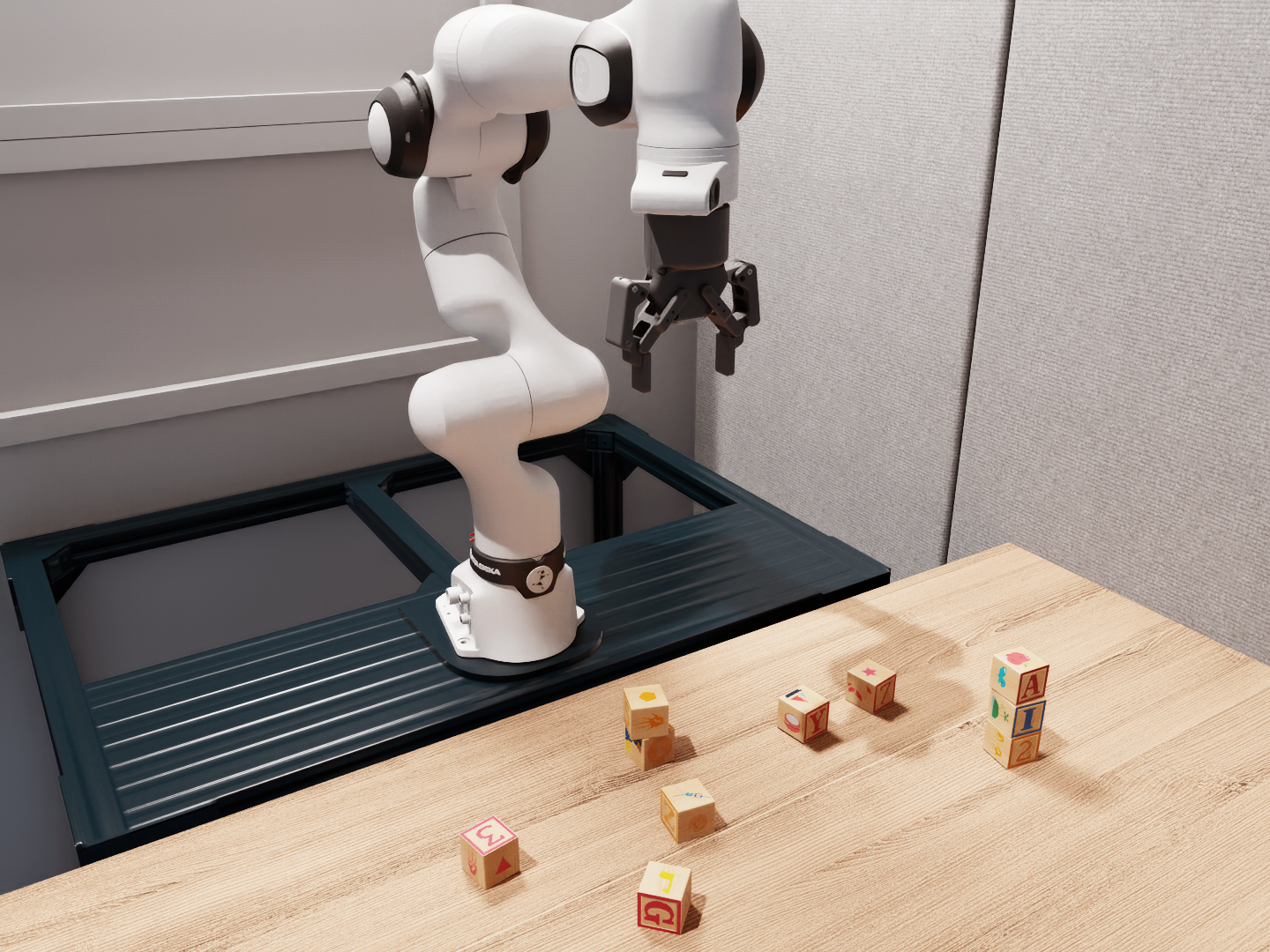} &
    \includegraphics[width=0.27\linewidth,height=0.2025\linewidth]{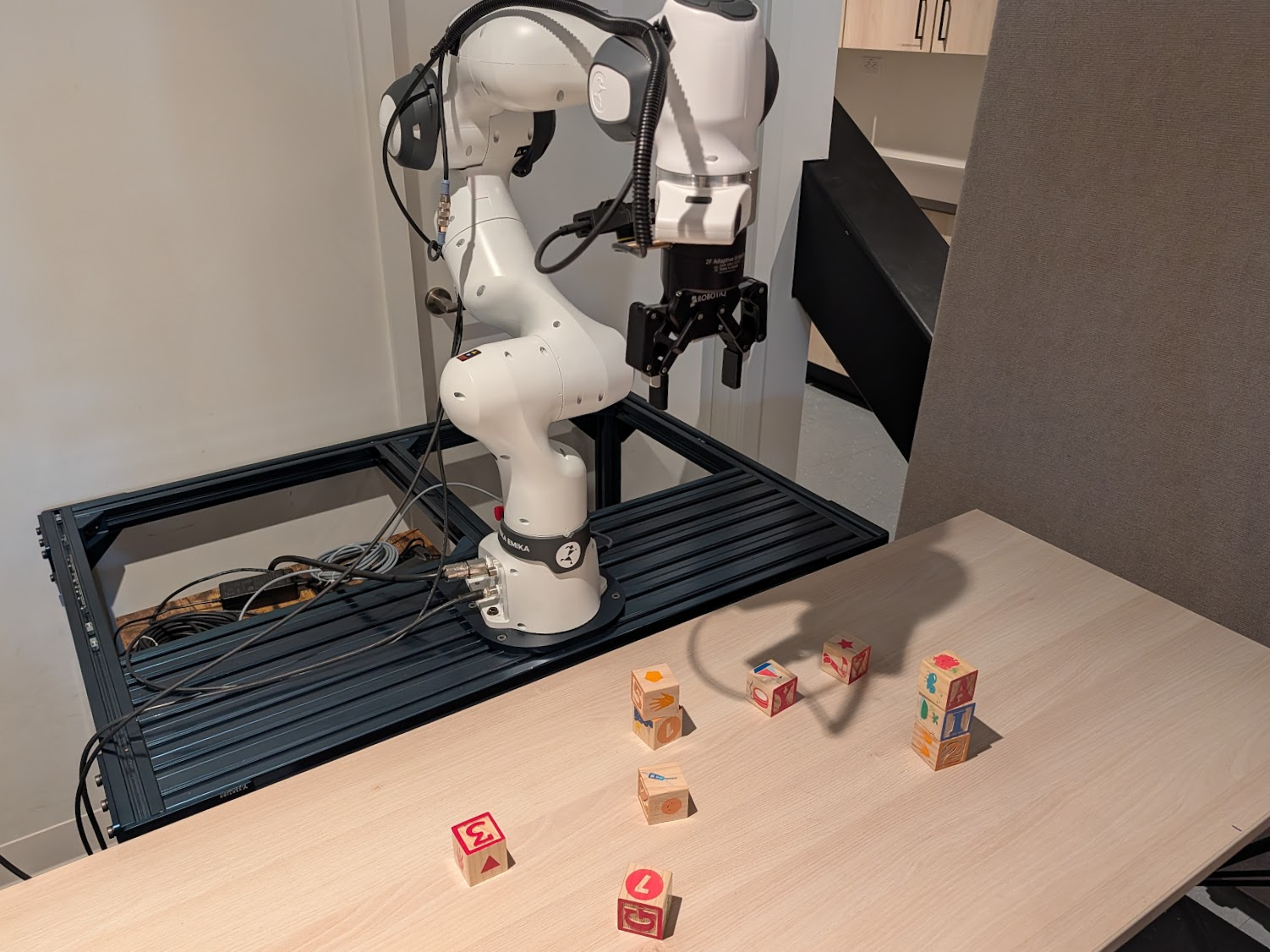} \\
    \small (a) Simulated blocks & \small (b) Simulated setup & \small (c) Real setup
  \end{tabular}
  \caption{\tb is built around one kind of object. (a) Rendered alphabet blocks: each block
  carries an uppercase and a lowercase letter and four pictures of things whose names start
  with that letter. (b) The simulated scene with a Franka FR3, a Robotiq 2F-85 gripper, and a
  front camera that faces the robot. (c) The real setup with the same arm, gripper, and
  wooden blocks.}
  \label{fig:why-blocks}
\end{figure}


Children learn implicit models of physics, object permanence, and an intuitive understanding of how the world evolves over time from playing with everyday objects. 
\tb provides robot learning researchers with a specialized playground to scientifically investigate how robots can develop similar capabilities. 
A \tb world consists of a robot arm, a table, and blocks (Fig.~\ref{fig:why-blocks}) that can be arranged to produce environments and tasks of arbitrary complexity, yielding the following five desirable properties: 

\begin{tcolorbox}[colback=ai2offwhite, colframe=ai2pink, boxrule=0.6pt, arc=2pt,
  left=6pt, right=6pt, top=4pt, bottom=4pt]
\textbf{Blocks in short.} Blocks are simple enough that (1) the simulator models them
faithfully, (2) every fact about a scene is known, and (3) tasks and demonstrations can be
generated without authoring new assets. At the same time, (4) manipulating them requires
precise and contact-rich skills, many of them non-prehensile, over long horizons, and (5) their semantic
faces make tasks partially observable and open to visual reasoning.
\end{tcolorbox}

\emph{(1) Blocks can be simulated faithfully.} A rigid cube is one of the objects that physics
engines simulate most accurately, and a domain with a handful of asset types lets us model each one
carefully. The simulated glyph blocks are modeled after the 4\,cm wooden blocks that we use on the
real robot, and the simulated arm is identified from real trajectories (Sec.~\ref{sec:sim2real}).

\emph{(2) Everything about a scene is known.} The simulator knows the identity, size, pose, and
visible faces of every block at every step, and every relation between blocks is decided by a
classifier with explicit tolerances (Sec.~\ref{sec:framework}). Outcomes can therefore be checked
exactly, and when a policy fails we can ask whether the training data, the model, or the evaluation
caused it, and change one of them while keeping the other two fixed.

\emph{(3) Tasks scale without new assets.} Most simulation benchmarks grow by adding objects and
scenes that have to be modeled and tuned. In \tb, new tasks come from new compositions of the same
blocks, sampled by procedural generators and demonstrated automatically.

\emph{(4) Blocks are simple, but manipulating them is not.} Stacking 3--5\,cm blocks needs
accurate placement, turning a block onto another face without grasping it needs
non-prehensile skills such as flipping, rotating, and pushing, and these skills have to be composed
over long horizons of up to 24 skills. Difficulty can be set precisely through the
number of blocks, the clutter, and their initial orientations.

\emph{(5) Semantic faces make tasks partially observable.} Each glyph block shows a letter or a
digit on two faces and pictures on the other four. Spelling a word may require the robot to turn
blocks over to find the letters it needs. On patterned blocks, the faces of a block are related
(e.g., A, a, 1 apple, ant, airplane), so a model can infer a hidden face from the visible ones, and
switching to unpatterned blocks isolates how much a model can take advantage of such inferences.

Together, these properties make the domain small enough to cover completely and rich enough to
challenge both the high-level reasoning and the low-level control of current robot foundation
models.


\section{Related Work}
\label{sec:related-ns}

\definecolor{rwG}{HTML}{4E9E68}
\definecolor{rwY}{HTML}{FBE38E}
\definecolor{rwR}{HTML}{F4A6A6}
\definecolor{rwN}{HTML}{EEEEEE}
\defcitealias{isaaclab2025arena}{NVIDIA, 2025}
\newcommand{\rwhead}[1]{{\scriptsize\makebox[\linewidth][c]{\vhead{#1}}}}
\newcolumntype{Q}{>{\centering\arraybackslash}p{0.52cm}}

\begin{table*}[!p]
  \centering
  \footnotesize
  \captionsetup{font=footnotesize}
  \setlength{\tabcolsep}{1.3pt}
  \renewcommand{\arraystretch}{1.0}
  \begin{tabular}{@{}l!{\hspace{2pt}}*{14}{Q!{\color{white}\vrule width 1pt}}Q@{}}
    \toprule
    & \multicolumn{4}{c}{Tasks} & \multicolumn{6}{c}{Data} & \multicolumn{3}{c}{Evaluation}
      & \multicolumn{2}{c@{}}{Realism}\\
    \cmidrule(lr){2-5}\cmidrule(lr){6-11}\cmidrule(lr){12-14}\cmidrule(l){15-16}
    & \rwhead{Contact-rich,\\non-prehensile skills}
    & \rwhead{Partial\\observability}
    & \rwhead{Spatial\\reasoning}
    & \rwhead{Formality of\\goal specification}
    & \rwhead{Automation of\\data generation}
    & \rwhead{Task plan\\length}
    & \rwhead{Planning capabilities\\for data generation}
    & \rwhead{Support for\\high-speed motion}
    & \rwhead{Control over\\training distribution}
    & \rwhead{Scalable\\data generation}
    & \rwhead{Scalable policy\\evaluations}
    & \rwhead{Granularity of\\automated metrics}
    & \rwhead{Support for\\agentic policies}
    & \rwhead{Real-world\\validation}
    & \rwhead{Asset and scene\\diversity} \\
    \midrule
    \multicolumn{16}{@{}l}{\textit{Fixed-task simulation suites}}\\
    Meta-World~\citep{yu2019metaworld} & \cellcolor{rwG} & \cellcolor{rwR} & \cellcolor{rwY} & \cellcolor{rwR} & \cellcolor{rwY} & \cellcolor{rwR} & \cellcolor{rwY} & \cellcolor{rwY} & \cellcolor{rwY} & \cellcolor{rwY} & \cellcolor{rwY} & \cellcolor{rwR} & \cellcolor{rwR} & \cellcolor{rwR} & \cellcolor{rwY} \\\noalign{\vskip 0.65pt}
    robosuite~\citep{zhu2020robosuite} & \cellcolor{rwG} & \cellcolor{rwR} & \cellcolor{rwY} & \cellcolor{rwR} & \cellcolor{rwR} & \cellcolor{rwY} & \cellcolor{rwR} & \cellcolor{rwR} & \cellcolor{rwY} & \cellcolor{rwR} & \cellcolor{rwN} & \cellcolor{rwY} & \cellcolor{rwR} & \cellcolor{rwR} & \cellcolor{rwY} \\\noalign{\vskip 0.65pt}
    RLBench~\citep{james2020rlbench} & \cellcolor{rwY} & \cellcolor{rwY} & \cellcolor{rwY} & \cellcolor{rwR} & \cellcolor{rwY} & \cellcolor{rwY} & \cellcolor{rwY} & \cellcolor{rwY} & \cellcolor{rwY} & \cellcolor{rwN} & \cellcolor{rwN} & \cellcolor{rwR} & \cellcolor{rwR} & \cellcolor{rwR} & \cellcolor{rwY} \\\noalign{\vskip 0.65pt}
    CALVIN~\citep{mees2022calvin} & \cellcolor{rwG} & \cellcolor{rwY} & \cellcolor{rwY} & \cellcolor{rwR} & \cellcolor{rwR} & \cellcolor{rwY} & \cellcolor{rwR} & \cellcolor{rwR} & \cellcolor{rwR} & \cellcolor{rwR} & \cellcolor{rwN} & \cellcolor{rwY} & \cellcolor{rwR} & \cellcolor{rwR} & \cellcolor{rwR} \\\noalign{\vskip 0.65pt}
    LIBERO~\citep{liu2023libero} & \cellcolor{rwR} & \cellcolor{rwY} & \cellcolor{rwY} & \cellcolor{rwY} & \cellcolor{rwR} & \cellcolor{rwY} & \cellcolor{rwR} & \cellcolor{rwR} & \cellcolor{rwR} & \cellcolor{rwR} & \cellcolor{rwY} & \cellcolor{rwR} & \cellcolor{rwR} & \cellcolor{rwR} & \cellcolor{rwY} \\\noalign{\vskip 0.65pt}
    RoboEval~\citep{wang2025roboeval} & \cellcolor{rwY} & \cellcolor{rwR} & \cellcolor{rwY} & \cellcolor{rwR} & \cellcolor{rwR} & \cellcolor{rwY} & \cellcolor{rwR} & \cellcolor{rwR} & \cellcolor{rwR} & \cellcolor{rwR} & \cellcolor{rwN} & \cellcolor{rwY} & \cellcolor{rwR} & \cellcolor{rwR} & \cellcolor{rwN} \\\noalign{\vskip 0.65pt}
    \midrule
    \multicolumn{16}{@{}l}{\textit{Compositionality and reasoning suites}}\\
    VIMA-Bench~\citep{jiang2023vima} & \cellcolor{rwY} & \cellcolor{rwR} & \cellcolor{rwG} & \cellcolor{rwY} & \cellcolor{rwY} & \cellcolor{rwY} & \cellcolor{rwY} & \cellcolor{rwY} & \cellcolor{rwY} & \cellcolor{rwN} & \cellcolor{rwN} & \cellcolor{rwY} & \cellcolor{rwN} & \cellcolor{rwR} & \cellcolor{rwY} \\\noalign{\vskip 0.65pt}
    ClevrSkills~\citep{haresh2024clevrskills} & \cellcolor{rwG} & \cellcolor{rwR} & \cellcolor{rwG} & \cellcolor{rwG} & \cellcolor{rwG} & \cellcolor{rwG} & \cellcolor{rwY} & \cellcolor{rwY} & \cellcolor{rwY} & \cellcolor{rwY} & \cellcolor{rwN} & \cellcolor{rwY} & \cellcolor{rwN} & \cellcolor{rwR} & \cellcolor{rwY} \\\noalign{\vskip 0.65pt}
    VLABench~\citep{zhang2025vlabench} & \cellcolor{rwG} & \cellcolor{rwY} & \cellcolor{rwG} & \cellcolor{rwR} & \cellcolor{rwY} & \cellcolor{rwG} & \cellcolor{rwY} & \cellcolor{rwY} & \cellcolor{rwY} & \cellcolor{rwY} & \cellcolor{rwY} & \cellcolor{rwG} & \cellcolor{rwG} & \cellcolor{rwR} & \cellcolor{rwG} \\\noalign{\vskip 0.65pt}
    RoboCerebra~\citep{han2025robocerebra} & \cellcolor{rwR} & \cellcolor{rwG} & \cellcolor{rwG} & \cellcolor{rwY} & \cellcolor{rwR} & \cellcolor{rwG} & \cellcolor{rwY} & \cellcolor{rwR} & \cellcolor{rwR} & \cellcolor{rwR} & \cellcolor{rwN} & \cellcolor{rwG} & \cellcolor{rwG} & \cellcolor{rwR} & \cellcolor{rwY} \\\noalign{\vskip 0.65pt}
    \midrule
    \multicolumn{16}{@{}l}{\textit{Generalization and robustness benchmarks}}\\
    COLOSSEUM~\citep{pumacay2024colosseum} & \cellcolor{rwG} & \cellcolor{rwY} & \cellcolor{rwY} & \cellcolor{rwR} & \cellcolor{rwY} & \cellcolor{rwY} & \cellcolor{rwY} & \cellcolor{rwY} & \cellcolor{rwY} & \cellcolor{rwN} & \cellcolor{rwY} & \cellcolor{rwR} & \cellcolor{rwY} & \cellcolor{rwR} & \cellcolor{rwY} \\\noalign{\vskip 0.65pt}
    GemBench~\citep{garcia2025gembench} & \cellcolor{rwY} & \cellcolor{rwY} & \cellcolor{rwY} & \cellcolor{rwR} & \cellcolor{rwY} & \cellcolor{rwY} & \cellcolor{rwY} & \cellcolor{rwY} & \cellcolor{rwY} & \cellcolor{rwN} & \cellcolor{rwN} & \cellcolor{rwR} & \cellcolor{rwY} & \cellcolor{rwR} & \cellcolor{rwY} \\\noalign{\vskip 0.65pt}
    LIBERO-Plus~\citep{fei2025liberoplus} & \cellcolor{rwR} & \cellcolor{rwY} & \cellcolor{rwY} & \cellcolor{rwY} & \cellcolor{rwY} & \cellcolor{rwY} & \cellcolor{rwN} & \cellcolor{rwR} & \cellcolor{rwY} & \cellcolor{rwN} & \cellcolor{rwN} & \cellcolor{rwR} & \cellcolor{rwN} & \cellcolor{rwR} & \cellcolor{rwG} \\\noalign{\vskip 0.65pt}
    LIBERO-PRO~\citep{zhou2025liberopro} & \cellcolor{rwR} & \cellcolor{rwY} & \cellcolor{rwY} & \cellcolor{rwY} & \cellcolor{rwR} & \cellcolor{rwY} & \cellcolor{rwN} & \cellcolor{rwR} & \cellcolor{rwR} & \cellcolor{rwR} & \cellcolor{rwY} & \cellcolor{rwR} & \cellcolor{rwN} & \cellcolor{rwR} & \cellcolor{rwN} \\\noalign{\vskip 0.65pt}
    SimplerEnv~\citep{li2024simpler} & \cellcolor{rwR} & \cellcolor{rwR} & \cellcolor{rwY} & \cellcolor{rwR} & \cellcolor{rwR} & \cellcolor{rwY} & \cellcolor{rwR} & \cellcolor{rwR} & \cellcolor{rwR} & \cellcolor{rwR} & \cellcolor{rwY} & \cellcolor{rwR} & \cellcolor{rwN} & \cellcolor{rwY} & \cellcolor{rwY} \\\noalign{\vskip 0.65pt}
    RoboLab~\citep{yang2026robolab} & \cellcolor{rwR} & \cellcolor{rwY} & \cellcolor{rwY} & \cellcolor{rwY} & \cellcolor{rwR} & \cellcolor{rwG} & \cellcolor{rwR} & \cellcolor{rwR} & \cellcolor{rwR} & \cellcolor{rwR} & \cellcolor{rwN} & \cellcolor{rwY} & \cellcolor{rwR} & \cellcolor{rwY} & \cellcolor{rwY} \\\noalign{\vskip 0.65pt}
    \midrule
    \multicolumn{16}{@{}l}{\textit{Large scene and asset benchmarks}}\\
    BEHAVIOR-1K~\citep{li2022behavior1k} & \cellcolor{rwG} & \cellcolor{rwY} & \cellcolor{rwY} & \cellcolor{rwG} & \cellcolor{rwR} & \cellcolor{rwG} & \cellcolor{rwR} & \cellcolor{rwR} & \cellcolor{rwR} & \cellcolor{rwR} & \cellcolor{rwY} & \cellcolor{rwG} & \cellcolor{rwR} & \cellcolor{rwY} & \cellcolor{rwG} \\\noalign{\vskip 0.65pt}
    RoboCasa~\citep{nasiriany2024robocasa} & \cellcolor{rwY} & \cellcolor{rwY} & \cellcolor{rwY} & \cellcolor{rwR} & \cellcolor{rwY} & \cellcolor{rwY} & \cellcolor{rwY} & \cellcolor{rwR} & \cellcolor{rwY} & \cellcolor{rwY} & \cellcolor{rwN} & \cellcolor{rwR} & \cellcolor{rwN} & \cellcolor{rwR} & \cellcolor{rwG} \\\noalign{\vskip 0.65pt}
    RoboCasa365~\citep{nasiriany2026robocasa365} & \cellcolor{rwY} & \cellcolor{rwY} & \cellcolor{rwY} & \cellcolor{rwR} & \cellcolor{rwY} & \cellcolor{rwG} & \cellcolor{rwY} & \cellcolor{rwR} & \cellcolor{rwY} & \cellcolor{rwY} & \cellcolor{rwY} & \cellcolor{rwR} & \cellcolor{rwY} & \cellcolor{rwR} & \cellcolor{rwG} \\\noalign{\vskip 0.65pt}
    MolmoSpaces~\citep{kim2026molmospaces} & \cellcolor{rwR} & \cellcolor{rwY} & \cellcolor{rwY} & \cellcolor{rwR} & \cellcolor{rwR} & \cellcolor{rwY} & \cellcolor{rwR} & \cellcolor{rwR} & \cellcolor{rwY} & \cellcolor{rwR} & \cellcolor{rwY} & \cellcolor{rwY} & \cellcolor{rwY} & \cellcolor{rwY} & \cellcolor{rwG} \\\noalign{\vskip 0.65pt}
    RoboVerse~\citep{geng2025roboverse} & \cellcolor{rwG} & \cellcolor{rwY} & \cellcolor{rwG} & \cellcolor{rwY} & \cellcolor{rwY} & \cellcolor{rwY} & \cellcolor{rwY} & \cellcolor{rwY} & \cellcolor{rwY} & \cellcolor{rwY} & \cellcolor{rwY} & \cellcolor{rwR} & \cellcolor{rwY} & \cellcolor{rwY} & \cellcolor{rwG} \\\noalign{\vskip 0.65pt}
    \midrule
    \multicolumn{16}{@{}l}{\textit{Scalable simulation and data generation}}\\
    ManiSkill3~\citep{tao2024maniskill3} & \cellcolor{rwG} & \cellcolor{rwY} & \cellcolor{rwY} & \cellcolor{rwR} & \cellcolor{rwY} & \cellcolor{rwY} & \cellcolor{rwY} & \cellcolor{rwY} & \cellcolor{rwY} & \cellcolor{rwY} & \cellcolor{rwG} & \cellcolor{rwY} & \cellcolor{rwR} & \cellcolor{rwY} & \cellcolor{rwG} \\\noalign{\vskip 0.65pt}
    Isaac Lab-Arena$^\ddagger$~\citepalias{isaaclab2025arena} & \cellcolor{rwY} & \cellcolor{rwY} & \cellcolor{rwY} & \cellcolor{rwG} & \cellcolor{rwY} & \cellcolor{rwY} & \cellcolor{rwN} & \cellcolor{rwR} & \cellcolor{rwY} & \cellcolor{rwY} & \cellcolor{rwG} & \cellcolor{rwG} & \cellcolor{rwG} & \cellcolor{rwR} & \cellcolor{rwN} \\\noalign{\vskip 0.65pt}
    OCBench~\citep{park2026ocbench} & \cellcolor{rwY} & \cellcolor{rwY} & \cellcolor{rwY} & \cellcolor{rwR} & \cellcolor{rwY} & \cellcolor{rwG} & \cellcolor{rwY} & \cellcolor{rwY} & \cellcolor{rwY} & \cellcolor{rwG} & \cellcolor{rwG} & \cellcolor{rwY} & \cellcolor{rwN} & \cellcolor{rwR} & \cellcolor{rwR} \\\noalign{\vskip 0.65pt}
    MolmoBot~\citep{deshpande2026molmobot} & \cellcolor{rwR} & \cellcolor{rwY} & \cellcolor{rwY} & \cellcolor{rwR} & \cellcolor{rwY} & \cellcolor{rwR} & \cellcolor{rwY} & \cellcolor{rwY} & \cellcolor{rwY} & \cellcolor{rwY} & \cellcolor{rwY} & \cellcolor{rwR} & \cellcolor{rwR} & \cellcolor{rwY} & \cellcolor{rwG} \\\noalign{\vskip 0.65pt}
    RoboTwin 2.0~\citep{chen2025robotwin2} & \cellcolor{rwY} & \cellcolor{rwY} & \cellcolor{rwY} & \cellcolor{rwY} & \cellcolor{rwY} & \cellcolor{rwY} & \cellcolor{rwY} & \cellcolor{rwY} & \cellcolor{rwY} & \cellcolor{rwY} & \cellcolor{rwY} & \cellcolor{rwR} & \cellcolor{rwY} & \cellcolor{rwY} & \cellcolor{rwG} \\\noalign{\vskip 0.65pt}
    RoboDojo~\citep{chen2026robodojo} & \cellcolor{rwY} & \cellcolor{rwY} & \cellcolor{rwY} & \cellcolor{rwR} & \cellcolor{rwY} & \cellcolor{rwY} & \cellcolor{rwY} & \cellcolor{rwY} & \cellcolor{rwR} & \cellcolor{rwY} & \cellcolor{rwG} & \cellcolor{rwY} & \cellcolor{rwR} & \cellcolor{rwR} & \cellcolor{rwY} \\\noalign{\vskip 0.65pt}
    \midrule
    \textbf{\tb} & \cellcolor{rwG} & \cellcolor{rwG} & \cellcolor{rwG} & \cellcolor{rwG} & \cellcolor{rwG} & \cellcolor{rwG} & \cellcolor{rwG} & \cellcolor{rwG} & \cellcolor{rwG} & \cellcolor{rwG} & \cellcolor{rwG} & \cellcolor{rwG} & \cellcolor{rwG} & \cellcolor{rwY} & \cellcolor{rwR} \\\noalign{\vskip 0.65pt}
    \bottomrule
  \end{tabular}
  \caption{Comparison of simulation benchmarks and frameworks for robot manipulation, grouped
    by what they are built for. Each cell rates how well a benchmark supports the property in
    its column: red (absent or weak), yellow (partial), or green (strong or a defining
    feature); gray means the property is not reported. Criteria for each column (red / yellow
    / green):
    \emph{Contact-rich, non-prehensile skills}: pick-and-place only / a few pushing or pressing
    tasks / many contact-rich skills, such as flipping, rotating, or pushing.
    \emph{Partial observability}: fully observable / occlusion only / the agent must act to
    reveal information.
    \emph{Spatial reasoning}: minimal / simple relations, such as \emph{on} or \emph{in} /
    complex 3D relations and arrangements.
    \emph{Formality of goal specification}: success defined only by task-specific code or
    language / goal states or templated goal conditions / symbolic goals used for both
    planning and evaluation.
    \emph{Automation of data generation}: teleoperation or no data generation / task-specific seeds, scripts or programs, written by a human or an LLM / a single general solver that generates and verifies data from formal goals, with no task-specific code other than the goal specification
    \emph{Task plan length}, the fewest skill-level actions (a pick-and-place counts
    as one) needed to reach the goal on a benchmark's longest tasks, estimated from
    reference solutions if no symbolic model exists: 1 / 2--5 / more than 5.
    \emph{Planning capabilities for data generation}: none / fixed skill sequences from a human or an LLM /
    a general-purpose task planner over symbolic goals, including non-monotonic plans.
    \emph{Support for high-speed motion}: teleoperated at human speed / scripted or
    motion-planned at nominal speed / time-optimized motion at adjustable speed.
    \emph{Control over training distribution}: fixed dataset / randomization parameters or fixed held-out splits /
    randomization parameters and configurable held-out splits.
    \emph{Scalable data generation}: no generation, or slow and serial / parallel on CPU, or
    partly on GPU / GPU-parallel at scale. \emph{Scalable policy evaluations}: serial, or real-world only / parallel on CPU / GPU-parallel.
    \emph{Granularity of automated metrics}: binary success / stage or progress metrics defined
    for each task / partial progress derived automatically from goals.
    \emph{Support for agentic policies}: none / frontier VLMs used only in specific baselines
    / an interface for frontier VLMs as high- or low-level policies, including for exploration.
    \emph{Real-world validation}: no zero-shot sim-to-real evidence, or only results after
    real-data training / policy successes in simulation transfer zero-shot to the real
    world / both successes and failures transfer zero-shot.
    \emph{Asset and scene diversity}: few assets in one scene / moderate / large asset and
    scene libraries.
    $\ddagger$: rated from documentation (no paper).}
  \label{tab:rw-matrix}
\end{table*}

%

There is a rich ecosystem of simulation environments and benchmarks focused on robot learning for manipulation. Table~\ref{tab:rw-matrix} compares \tb with 27 existing simulation benchmarks and frameworks for robot
manipulation. The columns fall into four groups: the tasks a benchmark poses, how its training
data is produced, how policies are evaluated, and how close it comes to the real world. We rated
every cell from the papers, or from the documentation for the two frameworks without a paper, on
a three-level scale. The benchmarks fall into five families.

\emph{Fixed-task simulation suites.} Meta-World~\citep{yu2019metaworld}, robosuite~\citep{zhu2020robosuite},
RLBench~\citep{james2020rlbench}, CALVIN~\citep{mees2022calvin}, LIBERO~\citep{liu2023libero} and
RoboEval~\citep{wang2025roboeval} each come with a hand-authored list of tasks. Every task has its own
code and success check, and data comes from teleoperation, per-task scripts, or RL. These suites are efficient to run and have been the standard for measuring progress in robot learning for a long time. These benchmarks primarily measure 
skills that involve grasping; most tasks are relatively short-horizon, and success is binary, except for the 
stage-wise progress of RoboEval. Physics runs on CPUs, and none of them have shown correlations between progress
on the benchmark and real world performance. 
demonstrations.

\emph{Compositionality and reasoning suites.} VIMA-Bench~\citep{jiang2023vima},
ClevrSkills~\citep{haresh2024clevrskills}, VLABench~\citep{zhang2025vlabench} and
RoboCerebra~\citep{han2025robocerebra} compose tasks from templates, predicates or LLM-written
specifications to test compositional and high-level reasoning. They are the closest to \tb in
task design. VIMA-Bench acts through suction and planar primitives that abstract contact away.
ClevrSkills writes goals as predicates, generates data with scripted solvers that greedily pick
the next predicate to achieve, and evaluates transfer from simpler to more compositional levels.
VLABench includes tasks with missing preconditions and hidden information, and evaluates VLMs as
agents over a skill library. RoboCerebra evaluates VLM planners on top of a VLA trained on
teleoperated data. 
None of the tasks in these suites generates data on the GPU, and none reports real-robot results.

\emph{Generalization and robustness benchmarks.} COLOSSEUM~\citep{pumacay2024colosseum},
GemBench~\citep{garcia2025gembench}, LIBERO-Plus~\citep{fei2025liberoplus} and
LIBERO-PRO~\citep{zhou2025liberopro} add perturbations or generalization levels to the tasks of
RLBench and LIBERO. They provide systematic held-out axes and diagnostics for each factor, inheriting
 the skills, task structure, and data of the suite they extend. SimplerEnv~\citep{li2024simpler} rebuilds the real setups of the Google Robot and WidowX
(BridgeData~V2) evaluations in simulation, narrowing the visual gap by matching real
backgrounds and textures or by averaging over scene variants, and narrowing the control gap by
performing system identification on the robot's controller. Its evaluations of policies trained on real data, such as
RT-1 and Octo, predict their relative real-world performance, but it covers only a handful of short-horizon tasks and provides no training data. RoboLab~\citep{yang2026robolab} uses a language model to write the scenes and task code for
more than a hundred tasks in Isaac Lab, validates each task with a geometric solver and a physics check, and
scores policies with a library of predicates that yields both binary success and a graded score
over subtasks, broken down along visual, procedural and relational axes. It is an evaluation-only benchmark: the policies it tests are trained on real DROID data, and its ranking of four of them matches their RoboArena Elo. COLOSSEUM, SimplerEnv, RoboLab, and \tb are among the few entries that measure how sim results correlate with the real world. \tb also adds configurable held-out splits of the training and evaluation datasets, to filter data based on desired conditions.

\emph{Large scene and asset benchmarks.} BEHAVIOR-1K~\citep{li2022behavior1k},
RoboCasa~\citep{nasiriany2024robocasa}, RoboCasa365~\citep{nasiriany2026robocasa365},
MolmoSpaces~\citep{kim2026molmospaces}, LW-BenchHub~\citep{lightwheel2025lwbenchhub}, and
RoboVerse~\citep{geng2025roboverse} provide thousands of objects and scenes for household and
generalist policies, far more than the blocks of \tb. While they provide training data, it is limited
to teleoperation or generated from MimicGen~\citep{mandlekar2023mimicgen} applied to human seed demonstrations.
MolmoSpaces shows a strong
correlation between simulated and real success on 752 pick tasks from RoboArena.

\emph{Scalable simulation and data generation platforms:} ManiSkill3~\citep{tao2024maniskill3},
Isaac Lab-Arena~\citep{isaaclab2025arena}, OCBench~\citep{park2026ocbench},
RoboTwin~2.0~\citep{chen2025robotwin2}, and RoboDojo~\citep{chen2026robodojo} are built for
throughput through GPU-parallel simulation and evaluation or the automated generation of expert data.
They are the closest to \tb in infrastructure. ManiSkill3 runs thousands of parallel
environments, and Isaac Lab-Arena reports a thousand on one GPU. MolmoBot~\citep{deshpande2026molmobot} trains a policy only on 1.7M episodes generated in
MolmoSpaces by scripted, phase-based experts for picking, pick-and-place and opening
articulated objects, using about 6,500 GPU-hours. It reaches above 75\% success in 120 real Franka trials with no real-robot data, but each task is a single pick-and-place or opening skill, and
contact-rich manipulation is out of scope. OCBench is one of the closest prior works to \tb in terms of design philosophy and motivation. Its Tower of Hanoi and chamber tasks need plans that move objects out of the way and back, and it exposes knobs on the statistics of its training data, which it collects at up
to 200K environment steps per second on one H100. Its experts are scripted per task, and unlike \tb, it does not support configurable held-out regions or task structure from training to perform conditional generalization tests. RoboTwin~2.0 has multimodal LLMs write an
expert program for each task and refine it in simulation. RoboDojo collects its data from manually
specified skill sequences executed with cuRobo, or from teleoperation for harder tasks such as
pushing and sweeping, and keeps a fixed training set. In all frameworks, each task needs its own expert task plan, whether scripted, written by an LLM or seeded by human demonstrations. 


\emph{Where \tb fits.} By infrastructure, \tb belongs with the scalable platforms, and by task
design, it belongs with the compositional suites. It is the only system in
Table~\ref{tab:rw-matrix} that combines the two. Because training data in \tb is generated from goals rather than recorded, the training distribution becomes an experimental variable: unlike the fixed held-out splits of CALVIN or VIMA-Bench, \tb regenerates the training data with any
chosen conditions withheld and then tests on exactly those conditions, allowing for precise and controlled experiments. For example, withholding regions of the workspace measures spatial generalization, and withholding certain stack heights measures generalization to new stack heights.


\emph{Automatic data generation.} MimicGen~\citep{mandlekar2023mimicgen} and
SkillMimicGen~\citep{garrett2024skillmimicgen} multiply a few human demonstrations by adapting
them to new object poses. OPTIMUS~\citep{dalal2023optimus} distills task and motion planning
(TAMP) into visuomotor policies. GenSim~\citep{wang2023gensim} and RoboGen~\citep{wang2023robogen}
use language models to propose tasks, and DREAM~\citep{sato2026dream} and
AnyTask~\citep{gong2025anytask} generate tasks with foundation models and solve them with TAMP or
RL. \tb needs no human demonstrations. It generates tasks procedurally as PDDL goals, solves all of
them with one task and skill planner over motion-planned and RL skills, records labels for both
levels of a hierarchical policy, and decouples rendering from physics and
planning~\citep{shen2026embodiedswe}. It builds on task and skill planning
(TASP)~\citep{hedegaard2025tasp}, which extends TAMP~\citep{garrett2021integrated,shah2020anytime}
to black-box skills packaged as composable interaction
primitives~\citep{abbatematteo2024composable}.

\emph{Foundation models as policies and agents.} VLAs map images and language to
actions~\citep{brohan2023rt2,black2024pi0,intelligence2025pi05,fang2026molmoact2}, and
hierarchical variants pair a high-level vision-language model with a low-level
controller~\citep{shi2025hirobot,belkhale2024rth}. Language models have also been used to sequence
robot skills~\citep{ahn2022saycan,liang2023cap} and as agents, although their initial versions planned unreliably even in environments such as Blocksworld~\citep{valmeekam2023planbench}. \tb provides the data and
the oracles to train and diagnose each component of such systems individually, and it exposes the same skills to agents as tools.
\section{The \tb Framework}
\label{sec:framework}

\tb has four components (Fig.~\ref{fig:toyblocks}): a task specification layer, a data
generator, a training stack, and an evaluator. All four share one symbolic description of the
world.

\subsection{Formal setup}
\label{sec:formal}

Let $x \in \mathcal{X}$ be the simulator state, i.e., the configuration $q$ of the robot and
the poses of all blocks $\mathcal{B}$. \tb describes states with a vocabulary $\mathcal{V}$ of
predicates. Each predicate $p \in \mathcal{V}$ of arity $k$ is defined by a classifier
$h_p : \mathcal{X} \times \mathcal{B}^k \rightarrow \{0, 1\}$ over the continuous poses with
explicit geometric tolerances. E.g., \texttt{on}$(a, b)$ holds iff the center of $a$ lies within
2\,cm of the center of $b$ in the table plane and at most 9\,cm above it, and
\texttt{ori\_of}$(a, o)$ holds iff block $a$ rests in one of 24 canonical orientations $o$ within
$5^\circ$ of tilt and $40^\circ$ of total rotation (Table~\ref{tab:predicates}). The abstraction
$\alpha(x) = \{ p(\bar{b}) : h_p(x, \bar{b}) = 1 \}$ maps a state to the set of grounded predicates
that hold in it.

\begin{definition}
A \tb \textbf{ task} is a pair $\langle x_0, G \rangle$, where $x_0 \in \mathcal{X}$ is an initial
state and $G$ is a goal formula over grounded predicates. A trajectory $x_{0:T}$
\textbf{solves} the task iff $\alpha(x_T) \models G$.
\end{definition}

Goals can use conjunction, disjunction, negation, and quantifiers, e.g., a letter that reads the
same in two orientations can be placed in either of them. The actions available to a planner are
given by a PDDL~\citep{mcdermott1998pddl} domain $\langle \mathcal{V}, \mathcal{A} \rangle$, where
each action $a \in \mathcal{A}$ has a precondition $\mathit{pre}_a$ and an effect
$\mathit{eff}_a = (\mathit{add}_a, \mathit{del}_a)$. Each action corresponds to a skill
(Tab.~\ref{tab:skills} and Sec.~\ref{sec:skills}). The data generator uses $\alpha$ to describe the initial state to the
planner, to check the effect of every executed skill, and to label every episode, and the
evaluator uses the same $\alpha$ to score learned policies. A policy is therefore evaluated under
the same conditions under which its training data was accepted.

A \emph{task generator} defines a distribution $\rho_\theta$ over tasks. The parameters $\theta$
collect the variables that a controlled study needs to set: the blocks that may appear, their
number, the regions where they spawn, their initial orientations, the goal family, the physical
and visual randomization, and the speed of free-space motions. Changing one component of $\theta$
while fixing the others gives the splits of Sec.~\ref{sec:experiments}.

\subsection{Assets, scenes, and tasks}

\tb has 36 glyph blocks (A--Z and 1--10) and color blocks. A glyph block carries an uppercase
character on its front face, the lowercase character on its back face, and four illustrations on
the other faces, e.g., an apple, an airplane, and an ant on the A block, so its full 3D
orientation can be seen and named. A Franka FR3 arm with a Robotiq 2F-85 gripper is mounted in
front of a table in a DROID-style scene~\citep{khazatsky2024droid}, with a front camera that faces
the robot and a wrist camera. Physics runs in Isaac Lab~\citep{nvidia2025isaaclab} at 100\,Hz and
control at 25\,Hz. Block size, friction, and table height are randomized through $K = 8$ scene
profiles per task package, and lighting, backgrounds, textures, and cameras are randomized when
the recorded data is rendered. Procedural generators produce tasks for stacking, flipping,
rotating, pushing a block against another one, spelling a word, and searching for a letter, each
with disjoint training and validation pools of blocks. In the three-block stacking tasks that most
of our studies use, the initial orientations of the letters set the difficulty. Letters start
readable (\emph{easy}), visible but not upright (\emph{medium}), or at random orientations
(\emph{hard}). Appendix~\ref{app:framework} gives the details of the assets, scene profiles,
predicates, and task generators.

\section{Skills}
\label{sec:skills}
\label{sec:cip}

Standard task and motion planning (TAMP)~\citep{garrett2021integrated,shah2020anytime} refines
every action into a motion plan, so it needs a kinematic model of each action. Contact-rich
skills such as flipping a block do not have such a model. \tb uses the more general setting of
task and skill planning (TASP)~\citep{hedegaard2025tasp}, where each action is a skill with a
black-box controller, and the planner only needs to know where the skill can start and what it
achieves.

Each skill is a composable interaction primitive (CIP)~\citep{abbatematteo2024composable}
$\sigma = \langle I_\sigma, \pi_\sigma, \mathit{pre}_\sigma, \mathit{eff}_\sigma \rangle$. Its
controller $\pi_\sigma$ can be started from states in the initiation set
$I_\sigma \subseteq \mathcal{X}$, $\mathit{pre}_\sigma$ is the set of grounded predicates that
must hold before it, and $\mathit{eff}_\sigma = (\mathit{add}_\sigma, \mathit{del}_\sigma)$ are
the grounded predicates it makes true and false. Together, the preconditions and effects of all
skills form the PDDL domain of Sec.~\ref{sec:formal}. Executing a skill has three stages. A
collision-free motion plan (the \emph{head}) moves the robot into $I_\sigma$, the controller
$\pi_\sigma$ performs the interaction with the block, and another collision-free motion plan
(the \emph{tail}) moves the robot away once $\pi_\sigma$ terminates. Only the middle stage is
specific to a skill, and the head and tail can connect any two skills, so skills can be chained
in any order. Each stage can be a motion plan, a hand-designed motion, or a learned policy,
so only the contact-rich part of a skill has to be learned.

\begin{table}[t]
  \centering
  \small
  \setlength{\tabcolsep}{4pt}
  \begin{tabularx}{\linewidth}{@{}llXl@{}}
    \toprule
    Skill & Controller & Interaction & Effect checked \\
    \midrule
    Pick & motion planned & grasp from above, lift & \texttt{holding}$(g, a)$ \\
    Place & motion planned & lower onto a block or a free table spot, release &
      \texttt{on}$(a, b)$ or \texttt{on\_table}$(a)$ \\
    Rotate (cw, ccw) & scripted or RL & turn the block by $90^\circ$ around the vertical axis &
      \texttt{ori\_of}$(a, o')$ \\
    Flip (4 directions) & scripted or RL & press the top edge and pull until the block tips onto
      the next face & \texttt{ori\_of}$(a, o')$ \\
    Push-align (4 sides) & RL & push a block to a staging point, then align it flush against a
      side of another block & \texttt{on\_}$s(a, b)$ \\
    \bottomrule
  \end{tabularx}
  \caption{\tb skills. Every skill starts with a collision-free motion plan to its initiation
  set and ends with a collision-free motion away from the blocks.}
  \label{tab:skills}
\end{table}

\begin{figure}[t]
  \centering
  \includegraphics[width=0.9\linewidth]{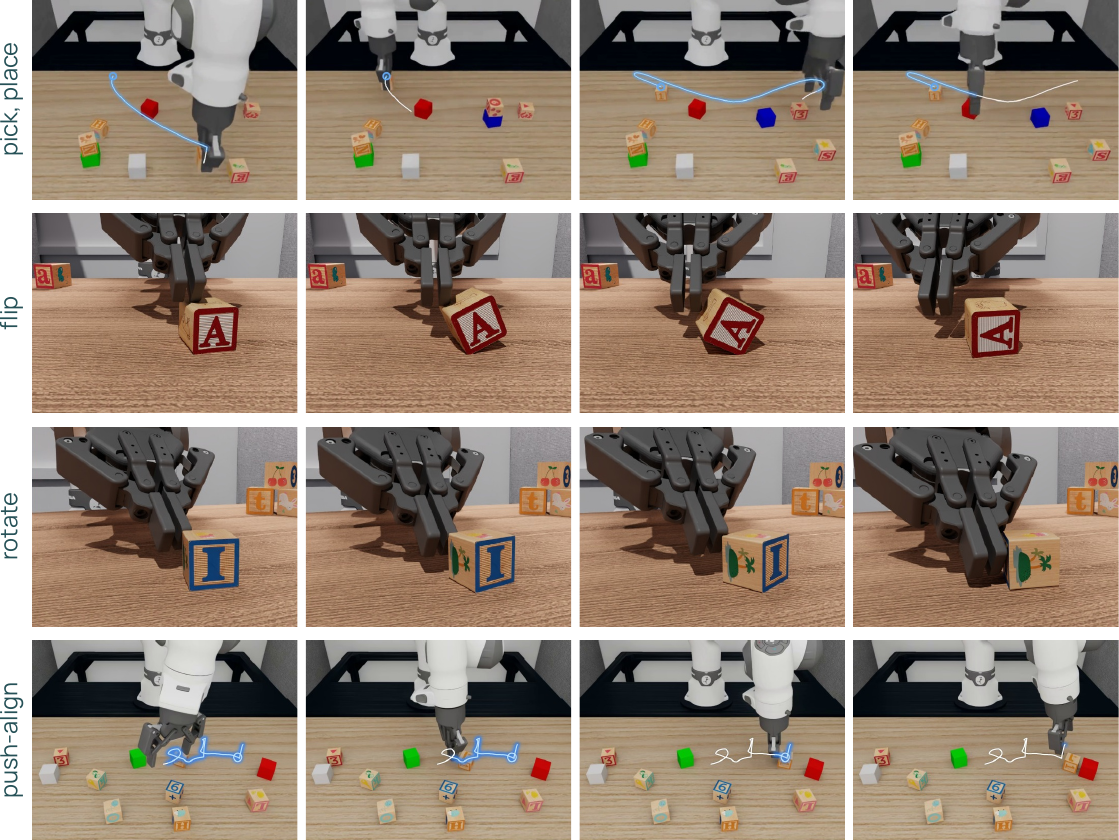}
  \caption{The skills of \tb. First row: pick and place, moving the 1 block and then stacking
  it on the S block. The arm follows a collision-free path planned with cuRobo, drawn in the image.
  Second row: flip presses on the top edge of the A block and pulls until the block tips onto its
  next face. Third row: rotate turns the I block by $90^\circ$ around the vertical axis. Fourth row:
  push-align pushes the 1 block toward the red cube and then aligns it flush against the cube, in
  a scene with 10 blocks. The end-effector path is drawn in the image.}
  \label{fig:skill-strips}
\end{figure}

\tb comes with five skills (Table~\ref{tab:skills} and Fig.~\ref{fig:skill-strips}). \emph{Pick} and \emph{place} are motion
planned with cuRobo~\citep{sundaralingam2023curobo}. \emph{Flip} and \emph{rotate} have both a
scripted variant and a learned RL variant, while \emph{push-align} is learned with
RL. Together, they can move, stack, turn, tip, and push a block, so any arrangement of blocks can
be reached by a sequence of skills.

\emph{Effect checks and retries.} When a skill terminates, the data generator checks its effect
on the state $x$ it reached, i.e., whether $\mathit{add}_\sigma \subseteq \alpha(x)$ and
$\mathit{del}_\sigma \cap \alpha(x) = \emptyset$ (Table~\ref{tab:skills}). E.g., a picked block
must be held by the gripper, and a flipped block must show the intended face. If the effect
does not hold, the simulator is restored to a snapshot taken just before the skill started, and
the skill is attempted again with newly sampled parameters, such as a different grasp or
placement. Flips and rotations change the scene even when they fail, so they are retried from
the state they left behind. After three failed attempts, the data generator re-plans from the
current state (Sec.~\ref{sec:planning}).

\emph{Implementations.} The heads and tails of all skills and the transport motions of pick and
place are planned with cuRobo~\citep{sundaralingam2023curobo} on a collision world built from the
current poses and sizes of the blocks, so each skill adapts to the state left by the skill before
it. The scripted flip presses down on the top edge of the block and pulls until the block tips,
and the scripted rotate grasps the block, turns the wrist, and releases it. The RL skills are
trained with SAC~\citep{haarnoja2018sac} in 4,096 parallel environments from privileged state
(the robot joints and the poses of the target and nearby blocks) under a compliant controller,
and push-align chains a push policy and an align policy. All skills command joint position
targets, and motion-planned segments fold the inverse dynamics of the plan into the target, so
the recorded action is exactly what a learned policy has to output. The skills use privileged
simulator state and cannot run on a real robot. Their purpose is to generate demonstrations,
which are distilled into policies that use only sensor observations (Sec.~\ref{sec:training}),
and to serve as the low-level oracle during evaluation. Appendix~\ref{app:skills} describes each
skill in detail.

\section{Automatic Data Generation}
\label{sec:datagen}

\begin{figure}[t]
  \centering
  \includegraphics[height=0.2415\linewidth]{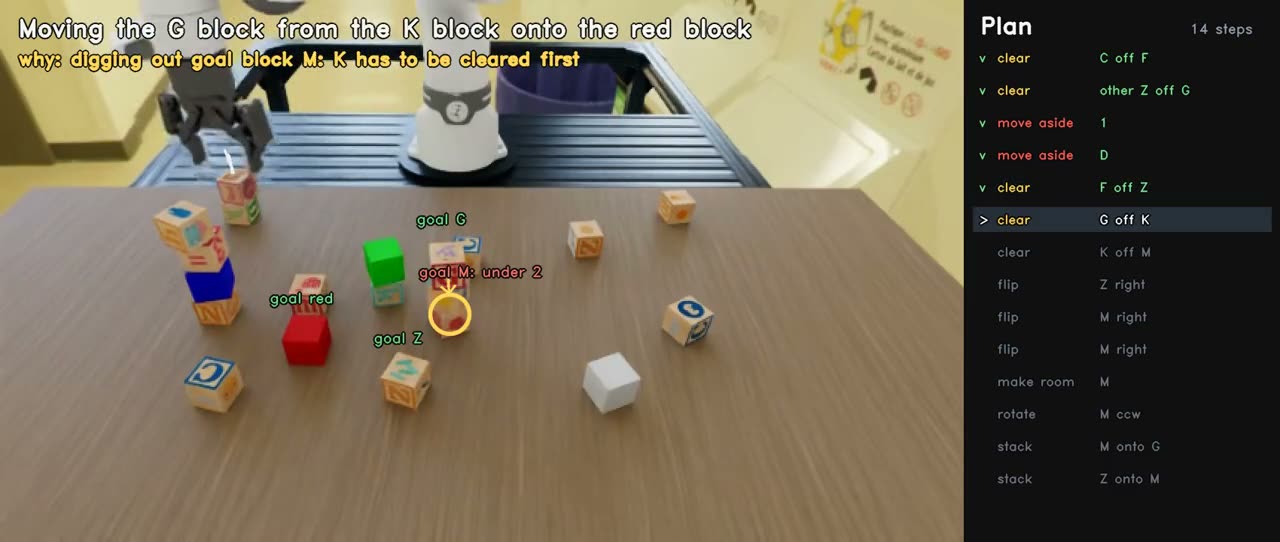}\hfill
  \includegraphics[height=0.2415\linewidth]{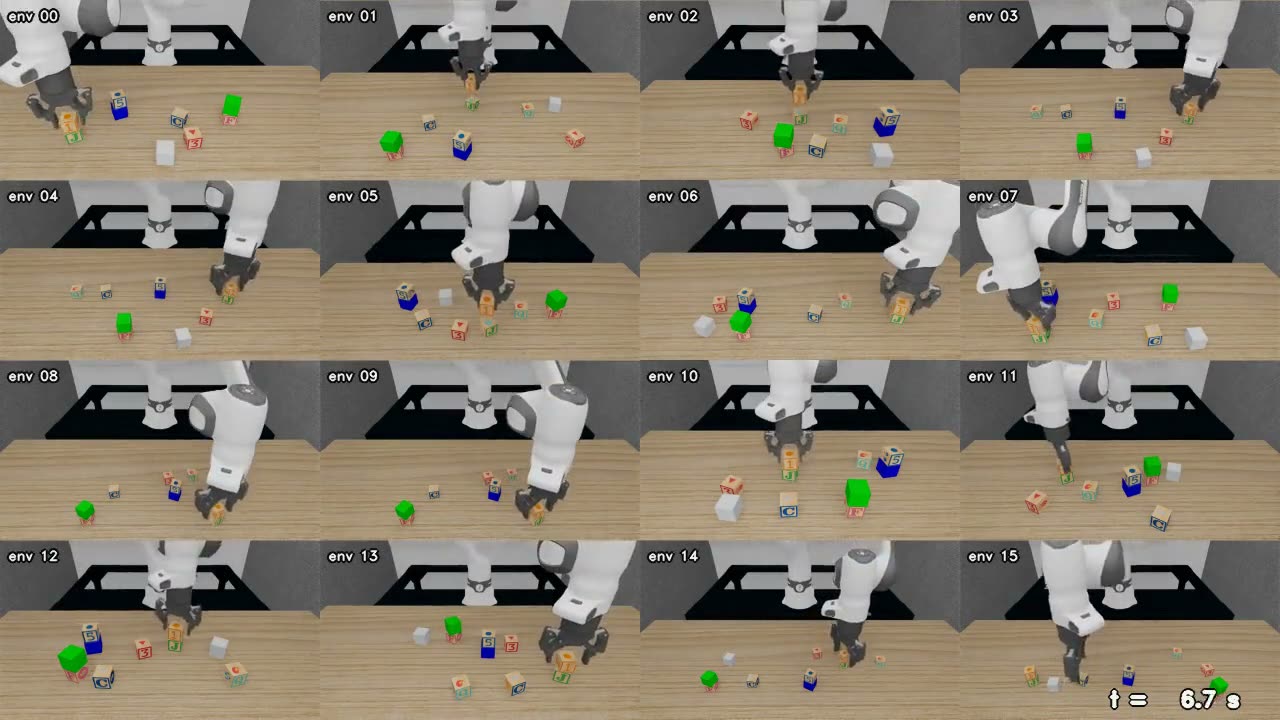}\\[1pt]
  {\small\makebox[0.57\linewidth]{(a) Planning}\hfill\makebox[0.42\linewidth]{(b) Vectorized execution}}\\[4pt]
  \includegraphics[height=0.2965\linewidth]{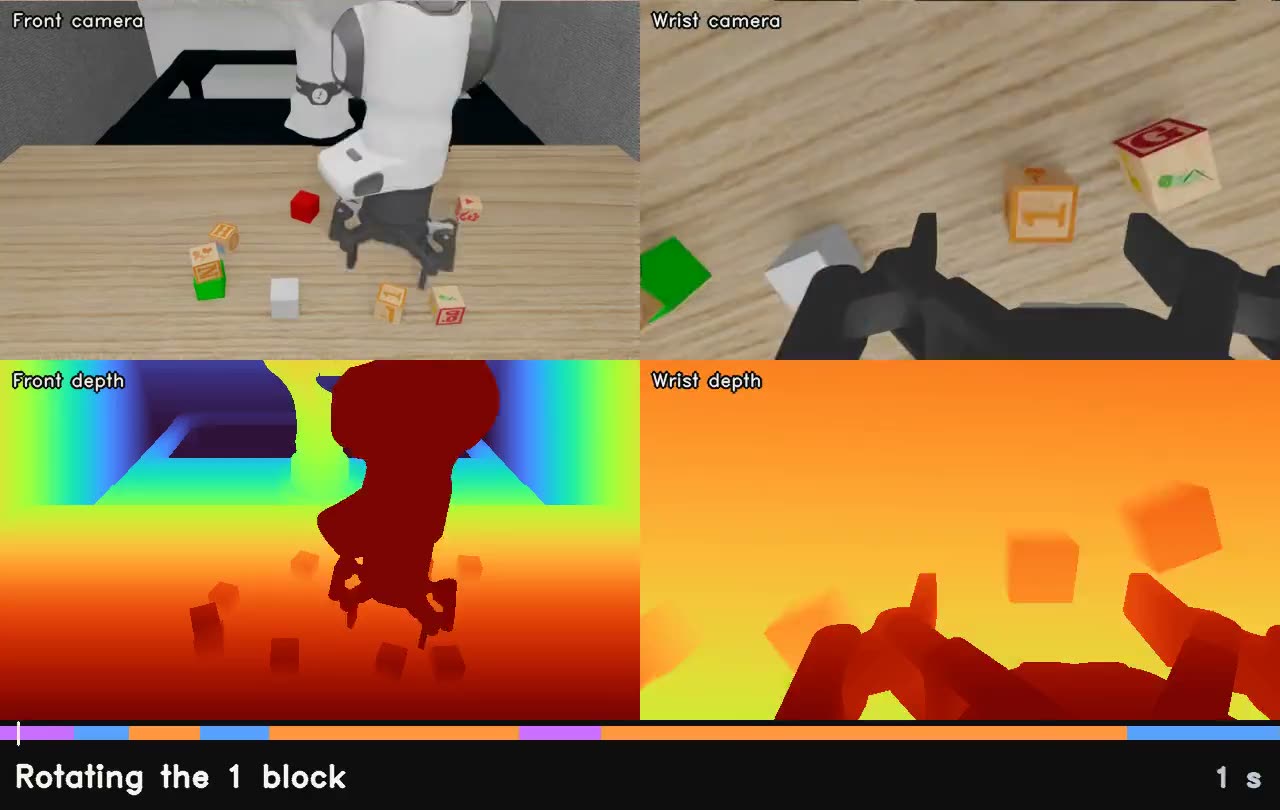}\hfill
  \includegraphics[height=0.2965\linewidth]{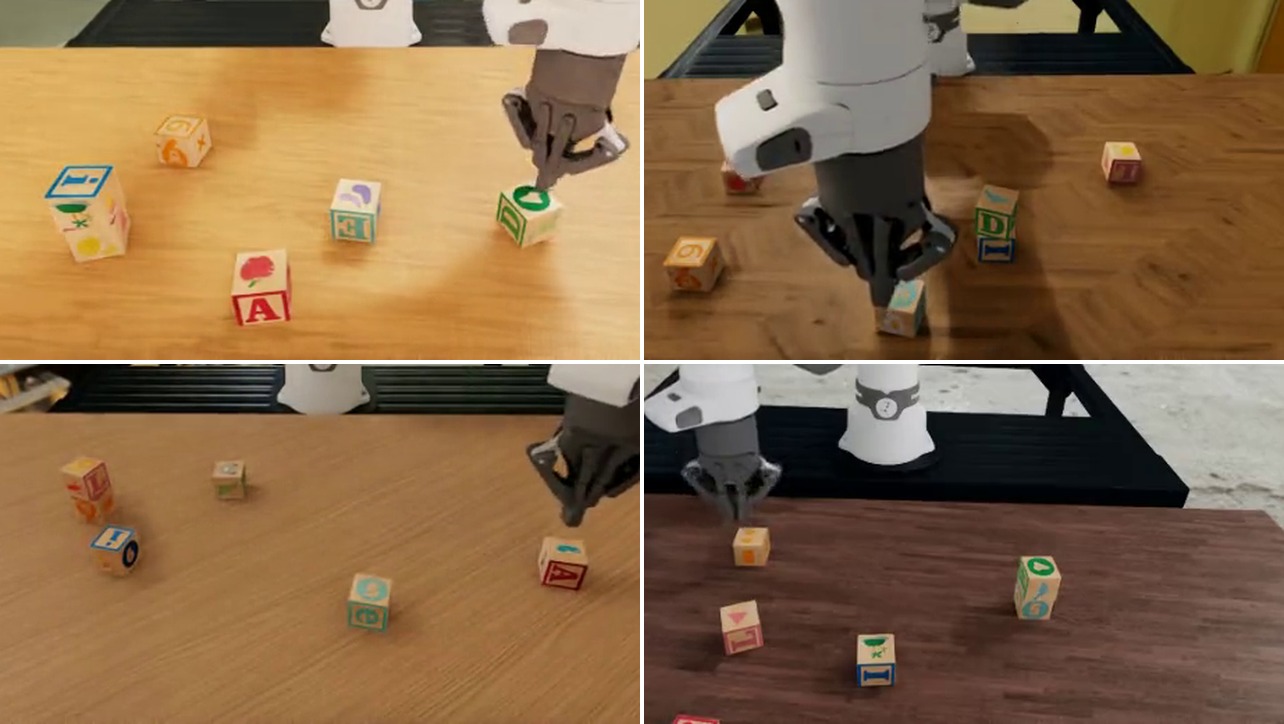}\\[1pt]
  {\small\makebox[0.47\linewidth]{(c) Recorded streams}\hfill\makebox[0.52\linewidth]{(d) Skill play data}}
  \caption{Automatic data generation. (a) The task is to stack Z on M on G on red. Before moving,
  the planner checks the space around every pick, flip, and rotation. D is moved aside because it
  sits where M will land when it is flipped right, and each flip goes to the only free side. The
  plan is shown on the right. (b) 16 environments in one process, each working on a three-block
  stacking task from its own initial state. (c) What is recorded: RGB and depth images from the
  front and wrist cameras, together with joint states, actions, and the current skill. (d) Four
  rendered play episodes, mostly flips and rotations that expose letters.}
  \label{fig:datagen}
\end{figure}

\tb generates all training and evaluation data automatically, without teleoperation. The data
generator plans every episode with a symbolic planner, executes the plan with the skills of
Sec.~\ref{sec:skills} in a physics simulator, checks the effect of every skill on the simulated
state, and records the episode with labels for both levels of a hierarchical policy. Every step of
a plan is executed and checked before the next step begins, so the demonstrations reflect real
contact and physics and not an idealized replay of a planned motion (Fig.~\ref{fig:datagen}).

\begin{figure}[t]
  \centering
  \includegraphics[width=\linewidth]{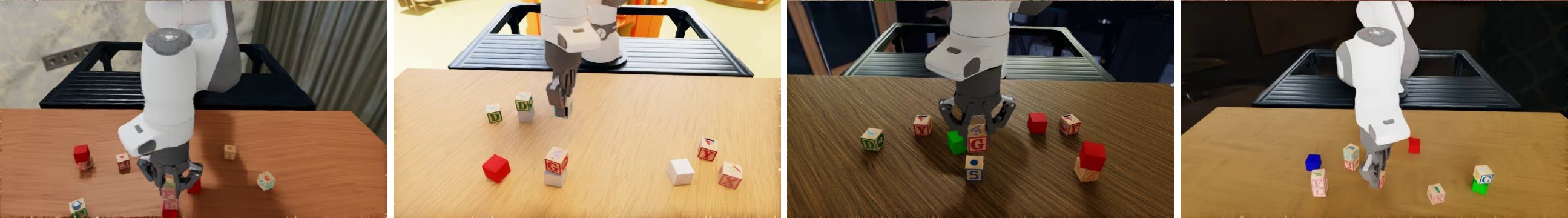}\\[2pt]
  \includegraphics[width=\linewidth]{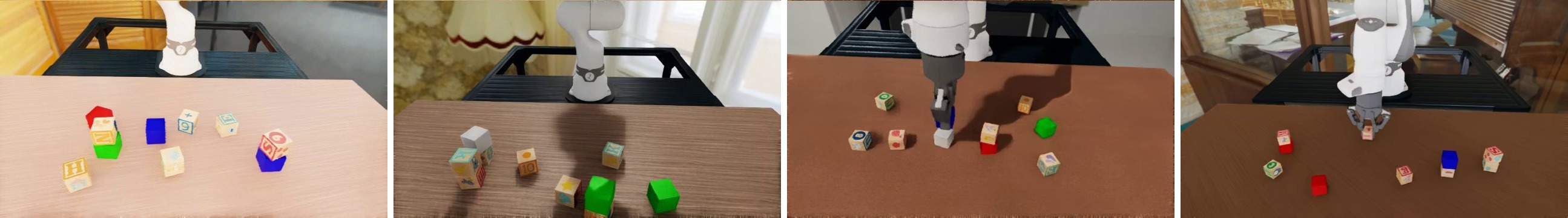}
  \caption{Frames from two randomized render passes of the training data (top and bottom row).
  Lighting, backgrounds, table materials, and camera poses change between episodes, while the
  simulated states stay the same as when they were recorded.}
  \label{fig:render}
\end{figure}

\subsection{Planning}
\label{sec:planning}

For each PDDL problem, the data generator samples concrete initial states $x_0$ that satisfy the
initial conditions. A sampler places the blocks, and any distractors, at the
requested poses, lets the scene settle, and keeps the state only if $\alpha(x_0)$ holds
the initial problem predicates.

\emph{Derived facts.} Some constraints of the skills are geometric, and the planner cannot infer
them from the relations between blocks. E.g., a flip needs free space on the side toward which
the block tips, and its landing spot must remain reachable and visible. Before planning, the data
generator therefore computes \emph{derived facts} from the live scene:
\texttt{cant\_flip}$(b, d)$ when the landing spot of a flip of $b$ in direction $d$ would leave the
reachable or visible part of the table, \texttt{reorient\_obstructs}$(c, b, d)$ when block $c$ lies
in the band that the flip sweeps, or \texttt{rotate\_obstructs}$(c, b, d)$ when $c$ is too close
to $b$ to rotate it (Appendix~\ref{app:planning} lists all of them). These facts appear in the
preconditions of the corresponding actions. The planner can then move an obstructing block out of
the way before flipping its neighbor, or choose a flip direction that has room, without
discovering these constraints through failed executions.

\emph{Symbolic planning and continuous parameters.} Given $\langle x_0, G \rangle$, the planner
computes skills $\sigma_1, \ldots, \sigma_n$ such that, with $s_0 = \alpha(x_0)$ extended with the
derived facts and $s_i = (s_{i-1} \setminus \mathit{del}_{\sigma_i}) \cup \mathit{add}_{\sigma_i}$,
each $\mathit{pre}_{\sigma_i} \subseteq s_{i-1}$ and $s_n \models G$. We use the FF
planner~\citep{hoffmann2001ff}, which solves our problems in runtimes in the range of milliseconds to seconds and runs on a
thread pool while the environment settles after its reset. The abstract plan fixes which skills
run on which blocks. Each skill samples its continuous parameters, such as grasp yaws, placement
poses, flip variants, and the heads and tails that connect skills, when it starts. When a block
has to be moved to the table to clear the way for another skill, candidate spots are ranked so
that the relocated block does not obstruct the flips, rotations, and pushes later in the plan.

\emph{Effect checks and re-planning.} The data generator executes the plan one skill at a time and
checks the effect of each skill on the state $x_i$ it reached (Sec.~\ref{sec:cip}). A failed skill
is retried up to three times. If it runs out of retries, the planner recomputes $\alpha(x_i)$
and the derived facts from the live scene and re-plans from there, up to two times per episode.
It also re-plans when a skill moves a block that it was not supposed to touch by more than 2\,cm
or $15^\circ$, since the rest of the plan assumed the old pose of that block. An episode succeeds
iff $\alpha(x_T) \models G$ when its plan is complete. Algorithm~\ref{alg:datagen} in
Appendix~\ref{app:planning} summarizes the procedure for one environment.

\subsection{Vectorized execution}
\label{sec:engine}

A single Isaac Lab process simulates hundreds of environments in parallel. Each environment
plans, executes, checks, and re-plans on its own. The engine advances all environments in
lockstep. At every 25\,Hz tick, it reads one joint target per environment from a table of
trajectory segments, writes all targets to the simulator, steps the physics, and records the
frame. New segments are produced only at segment boundaries, where the engine groups the
environments that need the same skill phase and computes their inverse kinematics and motion plans
in one batched call to a pool of cuRobo solvers. Motion plans are computed on a separate thread,
and an environment that waits for its plan holds its pose while the others keep running. Generation runs as a stream.
When an episode ends, its environment takes the next initial state from a queue, so the simulator
never waits for the slowest episode.

The engine runs up to 256 environments per GPU and generates robot experience about 24 times
faster than real time. E.g., on one RTX 5090 with 128 parallel environments, the
hardest three-block stacking setting (blocks start at random orientations) processes 512 initial
states in 26 minutes, and 382 of them (75\%) end in a successful demonstration of
about 100 seconds of robot motion. Appendix~\ref{app:engine} also describes a faster motion
profile that shortens episodes by a factor of about 1.8 to 2.1.

\subsection{Recording and rendering}
\label{sec:recording}
\label{sec:rendering}

Episodes are recorded in the LeRobot format~\citep{cadene2026lerobot}. Each frame $t$ stores the
observation $o_t$ (RGB and depth images from a front and a wrist camera, and the joint state), the
joint action $a_t$, the poses of the end effector and of all blocks, the active skill $\sigma_t$,
and the pixel $p_t$ of its target block. It also stores the high-level labels of the planner, i.e.,
the PDDL action being executed and its arguments, and the symbolic state from which that action
starts, given as the set of grounded predicates that hold. Besides the joint targets, the action is
recorded as end-effector targets and gripper commands, and each frame also stores the joint
velocities and efforts, the wrench at the wrist, and the physical parameters of the scene, such as
block size and friction. These labels supervise a high-level model
$(o_t, \ell) \mapsto (\sigma_t, p_t)$ for an instruction $\ell$ and a low-level model
$(o_t, \sigma_t, p_t) \mapsto a_t$ (Sec.~\ref{sec:training}). Failed attempts that were retried are
marked and removed before training, and each dataset stores its domain, PDDL problems, and
configuration, so any episode can be traced back to its task and regenerated. The evaluator uses the same recorder.

Rendering is separate from simulation. A renderer replays the recorded states with path tracing
under visual randomization of lighting, backgrounds, materials, textures, and cameras (Fig.~\ref{fig:render}). A dataset
can therefore be rendered again with new visual conditions without simulating or planning it
again, at about 250 path-traced frames per second on one RTX 5090, i.e., about 10 times real time.

\subsection{Play data, data from policy failures, and datasets}

The same machinery generates \emph{play data}. Instead of resetting after every task, each
environment keeps playing from wherever the previous plan left the scene. The data generator reads
the current abstract state, chooses a new goal so that pick and place, flips, and rotations are
used about equally often, and plans and executes it with the same skills. It also closes the loop
between evaluation and data generation with TAMPER (TAMP expert relabeling), a
DAgger-style~\citep{ross2011dagger} procedure that uses the planner as the expert. The evaluator
saves the scene at the end of every failed episode, and the data generator records how to
complete the original goal from that scene (Appendix~\ref{sec:play}).

\begin{table}[t]
  \centering
  \small
  \setlength{\tabcolsep}{4pt}
  \begin{tabular}{@{}lr@{\hspace{12pt}}lr@{}}
    \toprule
    Demonstrations & 1.06 Million & Blocks per scene & 4--12 \\
    Skills per demo &  up to 24 & Block edge length & 3.0--5.0\,cm \\
    Skill executions & about 4.5M & Scene profiles & 8 \\
    Flips / rotations & 1.89M / 0.86M & Pick-and-place / push-align & 1.08M / 0.70M \\
    Robot execution & about 8,400\,h & Teleoperated demos & 0 \\
    Frames (25\,Hz) & about 759M & Training problems & 38,120 \\
    \bottomrule
  \end{tabular}
  \caption{The \tb training dataset. Table~\ref{tab:dataset-groups} in
  Appendix~\ref{sec:datasets} breaks it down by task.}
  \label{tab:dataset}
\end{table}

Table~\ref{tab:dataset} summarizes the \tb training dataset, which contains no teleoperated
demonstrations. At a larger scale, the data generator runs as one job per group of problems on a
GPU cluster. On 1,000 three-block stacking problems with 32 initial states each,
97.9\% of 32,000 episodes succeeded in 54 GPU-hours on 50 H100
GPUs. Appendix~\ref{app:datagen} gives further details of the planner, the engine, recording,
rendering, and play data.

\section{Policy Training}
\label{sec:training}
\label{sec:hier}

\begin{figure}[t]
  \centering
  \begin{minipage}[t]{0.44\linewidth}
    \includegraphics[width=\linewidth]{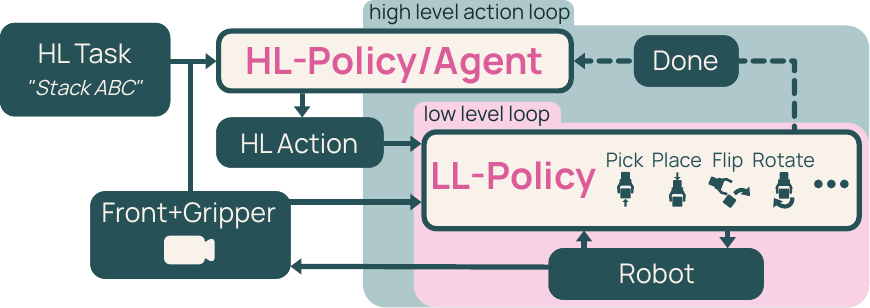}
  \caption{Hierarchical execution in \tb. A high-level policy or agent receives the task and the
  camera images and issues a high-level action, i.e., a skill and a target point. A low-level
  policy executes the skill on the robot and returns control when it is done. Either level can
  be replaced by an oracle, and the two loops can run synchronously or asynchronously.}
  \label{fig:hier}
  \end{minipage}\hfill
  \begin{minipage}[t]{0.53\linewidth}
    \includegraphics[width=\linewidth]{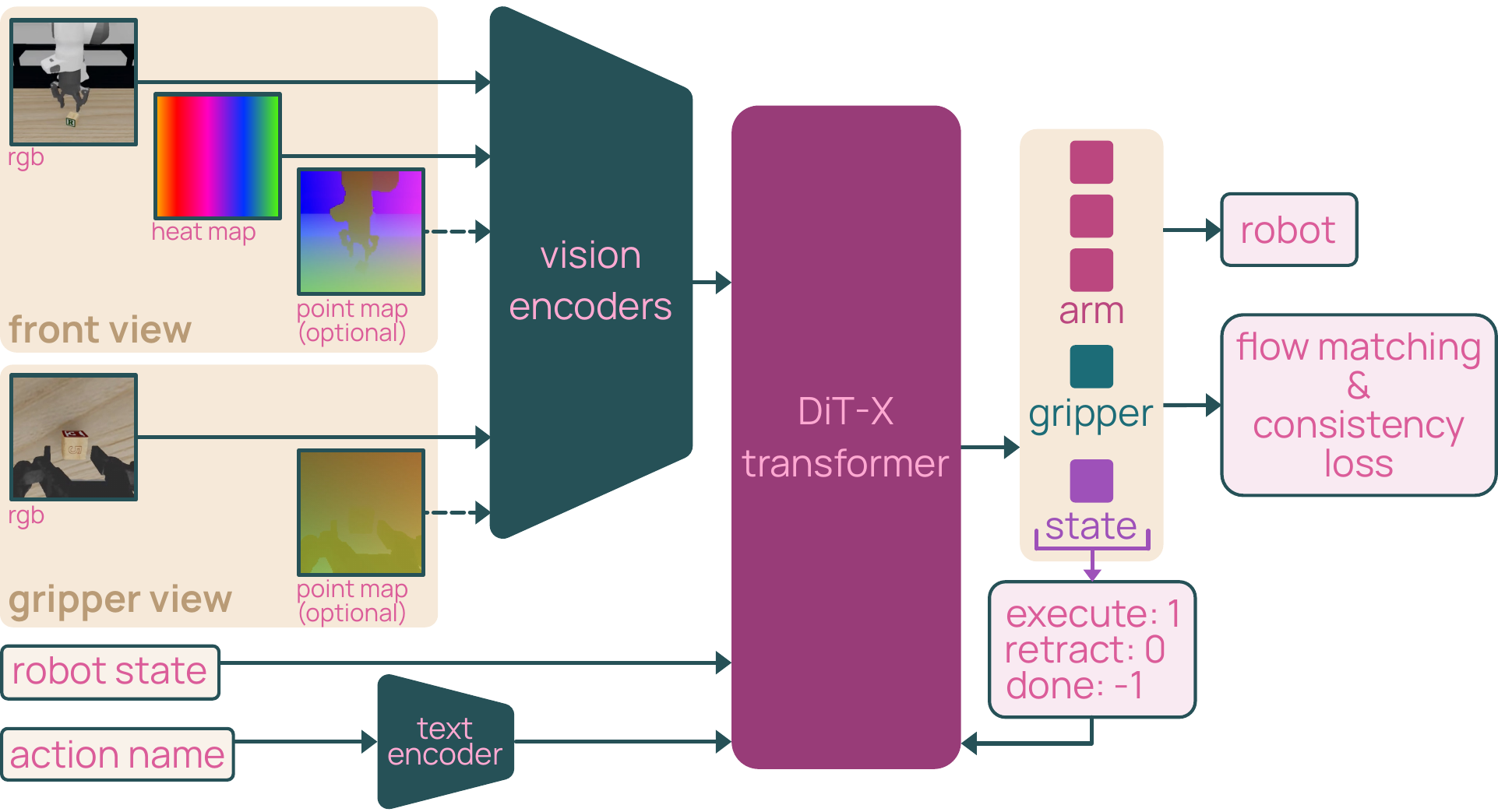}
  \caption{The ManiFlow low-level policy in \tb. The target point of the skill is given as a
  heat map next to the RGB image of each camera, optionally with a point map computed from
  depth. The skill name is encoded as text. The policy outputs a chunk of arm and gripper
  actions and a state token that indicates whether the skill is executing, retracting, or done.}
  \label{fig:maniflow}
  \end{minipage}
\end{figure}

\begin{figure}[!t]
  \centering
  \makebox[0pt][r]{\raisebox{0.34\linewidth}{(a)\hspace{8pt}}}%
  \includegraphics[width=0.74\linewidth]{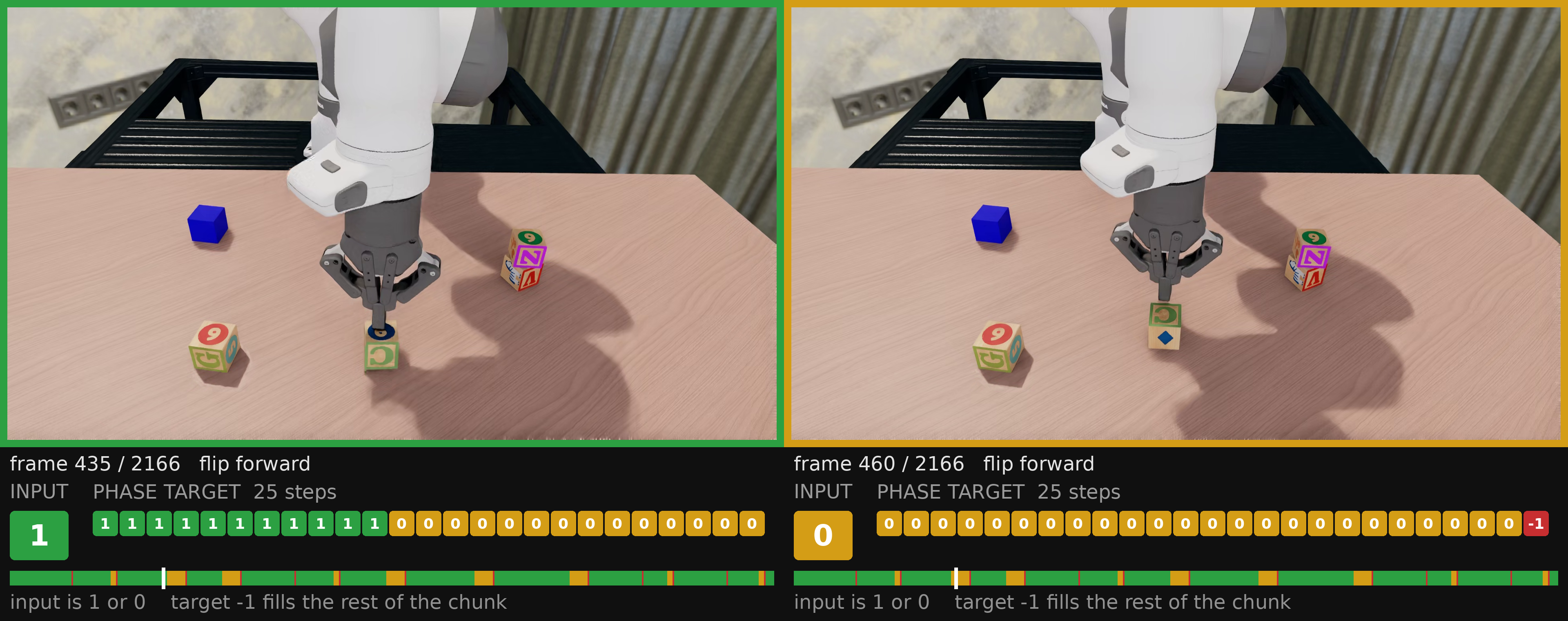}\\[6pt]
  \makebox[0pt][r]{\raisebox{0.26\linewidth}{(b)\hspace{8pt}}}%
  \includegraphics[width=0.74\linewidth]{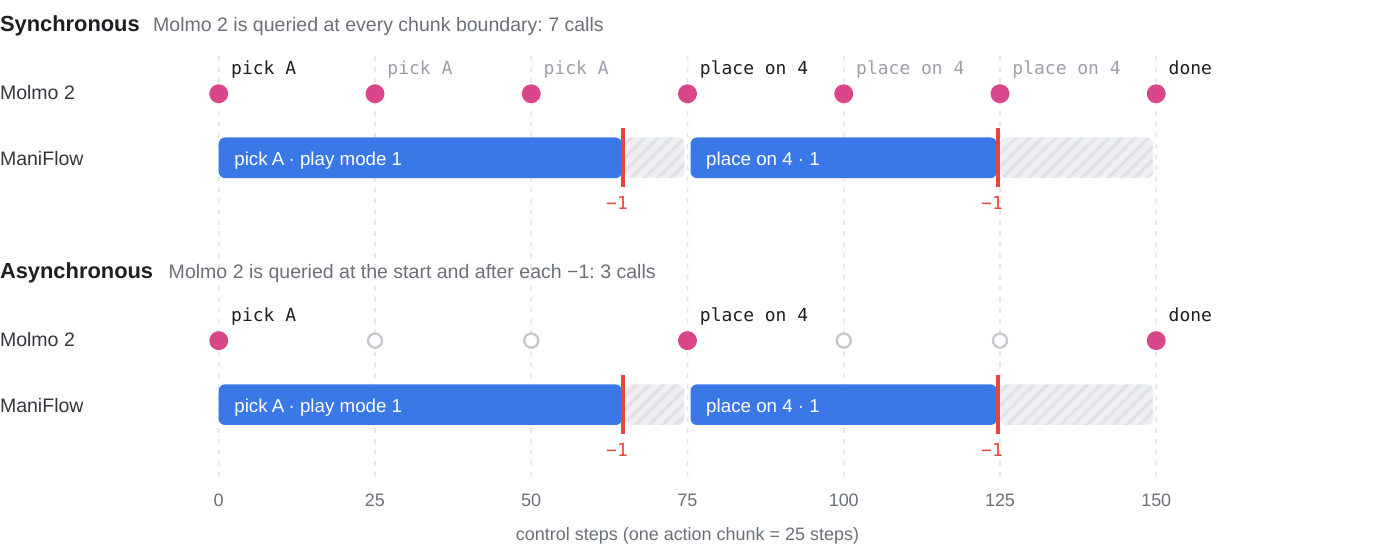}
  \caption{Pausing and returning control. 
  (a) Approach (left) and retraction (right) during a \emph{flip} look nearly the same from the front
camera, but have different execution modes. At the start of the flip, the input is $1$ and the
predicted chunk switches to $0$ at its last step. During retraction, the input is $0$ and the chunk
ends in $-1$ once the arm reaches the retract height. Green is executing ($1$), yellow is
retracting ($0$), and red is done ($-1$).
(b) The same ManiFlow rollout under two schedules for querying the high-level model. When
ManiFlow predicts $-1$ partway through an action chunk, the skill ends and the arm holds still until
the next chunk boundary (hatched). In the \emph{synchronous} mode (top), \molmo is
queried at every chunk boundary along with ManiFlow, so it can change its command in the middle of a
skill. In the \emph{asynchronous} mode (bottom, default), \molmo is queried once at the start of the episode and then only after ManiFlow predicts $-1$. The command therefore stays fixed for the whole skill, and this rollout needs three high-level calls instead of seven. The asynchronous mode requires a
low-level model trained with execution-mode labels.}
  \label{fig:pausing}
\end{figure}

The demonstrations of Sec.~\ref{sec:datagen} are generated using privileged simulator state. \tb
distills them into policies that act only from the front and wrist cameras and the joint state of
the robot, so that the policies can run on a real robot. \tb can train any policy on this data, from
single skills and end-to-end VLAs to hierarchical models, with supervision at the level of joint
actions, skills, and PDDL plans.

Most of our studies use a hierarchical policy (Fig.~\ref{fig:hier}). The high-level model decides
which skill to do next: given the instruction $\ell$ (e.g., ``Stack CAB'') and the current
observation $o_t$, it predicts the next skill $\sigma_t$ and the pixel
$p_t = (x_t, y_t)$ of the block to act on (e.g., \emph{flip forward} $(x_t, y_t)$).
The low-level model then turns that skill
into robot actions. The hierarchical policy supports two modes of inference: synchronous, in which the high-level model is queried at every low-level action chunk, and asynchronous, in which it is queried only upon predicted skill completion. Unless otherwise specified, we use the asynchronous mode, which reduces the number of high-level model calls and maintains a fixed command throughout each skill attempt (Fig.~\ref{fig:pausing}b).
The two levels communicate through a shared interface: the high-level model provides the skill and target pixel, and the low-level model signals when to return control. This allows either model to be replaced independently without retraining the other. Replacing the high-level model with the planner or the low-level model with the ground-truth skills yields the two oracle policies described in Sec.~\ref{sec:eval}.

We primarily use \molmo~\citep{clark2026molmo2} as the high-level model and jointly train it for both inference modes. To this end, we sample 50\% of the training examples at skill boundaries (the start of each skill in a long-horizon trajectory) and the remaining 50\% at arbitrary points during skill execution. We further train the model both with and without conditioning on the previous skill command. When provided, we jitter its target pixel to encourage the model to ground its predictions in the current visual observation rather than rely on the previous command. Additional training details are in Appendix~\ref{app:training}.

The low-level model maps the observation, the skill conditioning, the target pixel, and the current execution mode to joint actions $a_t$ and the next execution mode. The target pixel is represented as a heat map alongside each camera image, and the execution mode indicates whether the skill is executing, retracting, or done.
We train ManiFlow~\citep{yan2025maniflow}, $\pi_{0.5}$~\citep{intelligence2025pi05}, and MolmoAct~2~\citep{fang2026molmoact2} as low-level models.
The recorded PDDL problems also let us filter episodes by task properties (e.g., the spawn region, stack height, or blocks involved) and provide additional supervision for the high-level model in the form of the current abstract state and the remaining plan. Appendix~\ref{app:training} details the architectures and training recipes of all models.

\emph{Pausing and returning control.} In asynchronous mode, when the low-level model predicts \emph{done}, it holds the arm stationary and returns control, allowing the high-level model to observe the outcome and decide whether to retry the skill or proceed to the next one (Appendix~\ref{app:training}).
While skills such as \emph{pick} have visually identifiable completion states (e.g., the gripper holding the block), others, such as \emph{flip}, are ambiguous without temporal context. In particular, observations during approach and retraction can be visually similar, causing the low-level model to inadvertently repeat the skill during retraction. To resolve this ambiguity, we introduce three discrete execution modes: executing ($1$), retracting ($0$), and done ($-1$). The predicted mode is fed back into the low-level model at the next inference step, providing explicit information about execution progress. For a flip, the mode is initialized to $1$, transitions to $0$ in the action chunk that attempts the flip, and transitions to $-1$ once the arm has retracted to a designated height. The mode labels are derived directly from the skill boundaries recorded by the data generator (Fig.~\ref{fig:pausing}a) during training.
\section{Evaluation}
\label{sec:eval}
\label{sec:metrics}
\label{sec:oracles}
\label{sec:agentic}

\begin{figure}[t]
  \centering
  \includegraphics[width=\linewidth]{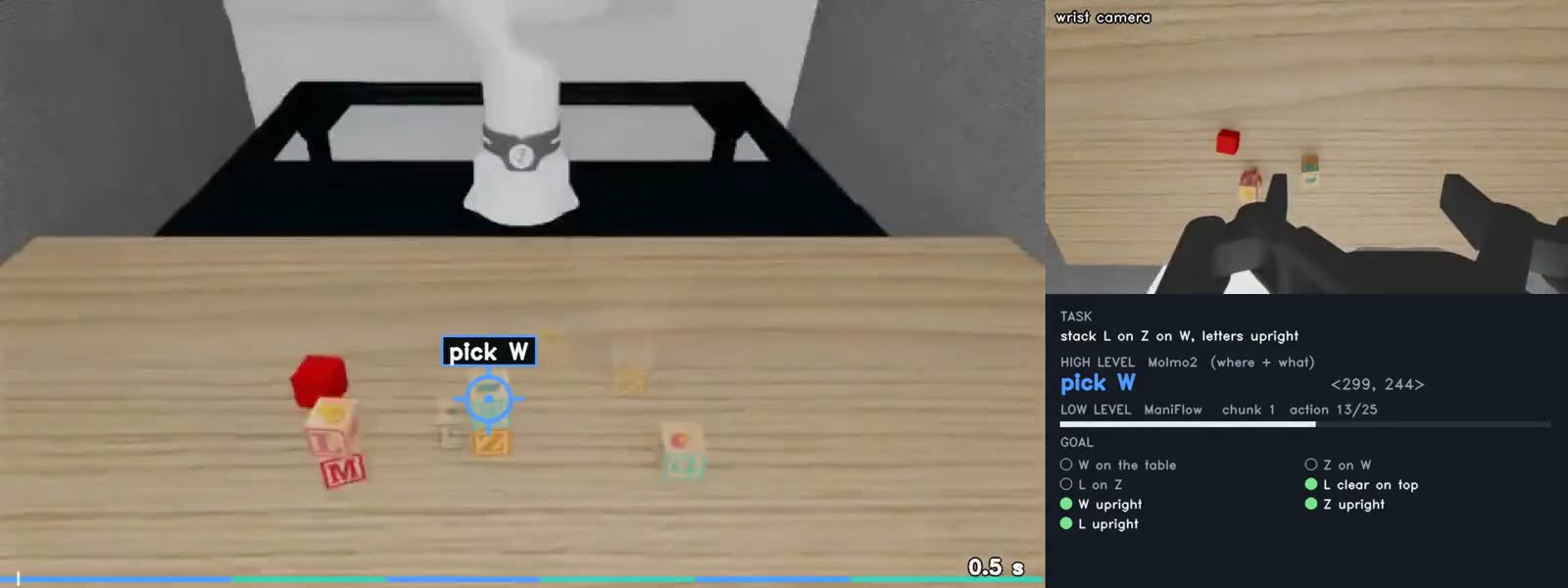}
  \caption{Evaluation in \tb. \molmo{} + ManiFlow on a stacking task. The panel on the right
  shows the high-level command and current partial progress.}
  \label{fig:eval-views}
\end{figure}

The \tb evaluator runs learned policies in the same simulated scenes in which their training
data was generated, and it scores them with the same predicates. It resets each environment to the
recorded initial state of a held-out episode, so a learned policy and the demonstrator are
compared on identical scenes. A queue hands out episodes to workers that run tens of environments
per GPU and query the policy server in one batched call per step (Fig.~\ref{fig:eval-views}).

\emph{Metrics.} An episode succeeds iff $\alpha(x_T) \models G$. Since every goal is a conjunction
$G = g_1 \wedge \ldots \wedge g_m$ of grounded predicates or of disjunctions of them, the
evaluator also reports how far a policy got. With $c(x) = |\{i : \alpha(x) \models g_i\}|$, the
\emph{partial progress} of an episode is
\begin{equation}
  \mathrm{PP} = \frac{c(x_T) - c(x_0)}{m - c(x_0)} \in [-1, 1],
\end{equation}
i.e., the share of the initially unsatisfied conjuncts that the policy achieved, minus the ones it
undid. It needs only $G$ and $\alpha$, so every task generator gets it without task-specific
scoring code. The evaluator also flags a collision when a block that the current skill does not
target moves by more than 2\,cm or $15^\circ$, and it reports per-skill success, timing, drops,
and motion statistics (Appendix~\ref{app:eval}).

\emph{Oracles.} Two oracles make failure attribution possible. The \emph{high-level oracle} issues
the skills of the planner's plan with the pixels of their targets and re-plans from the live scene
when a skill leaves an unexpected state, so every failure under it is due to the low-level model.
The \emph{low-level oracle} executes the commands of a high-level model with the skills that
generated the training data, so almost every failure under it is due to the high-level model.

\emph{Agentic tools.} The same skills are exposed to frontier models as Model Context Protocol
(MCP) tools. Most tools take a pixel in the front camera image and act on the block at that pixel.
Agent tasks are the same PDDL problems that the data generator uses.
The agent receives no success signal and has to decide from the images when
the task is done or cannot be done. The tools can be backed by the oracle skills, in which case
most failures are due to the reasoning of the model, or by a learned ManiFlow policy.

\section{Physical Realism and Sim-to-Real Transfer}
\label{sec:sim2real}
\label{sec:deploy}

\begin{figure}[t]
  \centering
  {\setlength{\tabcolsep}{0pt}%
  \begin{tabular}{@{}c@{\hspace{4pt}}c@{}}
    \rotatebox{90}{\scriptsize\hspace{16pt}real} &
      \includegraphics[width=0.96\linewidth,trim=0 273 0 0,clip]{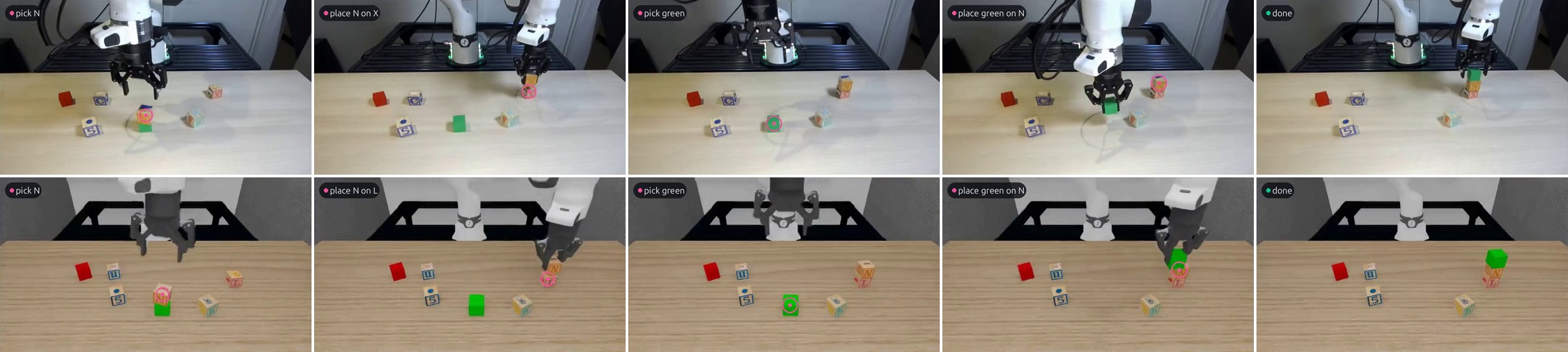} \\[1pt]
    \rotatebox{90}{\scriptsize\hspace{8pt}simulation} &
      \includegraphics[width=0.96\linewidth,trim=0 0 0 273,clip]{figs/tr/s2r_aligned_strip.jpg} \\
  \end{tabular}}
  \caption{Sim-to-real transfer. \molmo{} +
  ManiFlow, trained only on \tb data, transfers zero-shot to the real FR3. The top row shows a real robot stacks green on  N on X block. The bottom row shows the same task in a similar simulated scene, with L in place of
  X and the same high-level model. The simulation is re-timed so that grasps and releases temporally line up.
  The label in each frame gives the current skill, and the pink ring marks the target of the
  high-level model.}
  \label{fig:s2r}
\end{figure}

Policies in \tb are trained only on simulated data and deployed zero-shot on a physical robot. The
simplicity of the block assets makes this possible, since the remaining sources of mismatch, i.e.,
the dynamics of the arm, the appearance of the scene, and the depth sensor, can each be addressed
on its own. Before data generation, we identify the armature and the joint friction of the
simulated FR3 from real trajectories with CMA-ES~\citep{hansen2016cma}, with the same PD
controller and gains in simulation and on the robot, which reduces the one-step joint position
error from $0.131^\circ$ to $0.029^\circ$. During data generation,
the scene profiles randomize block size, friction, and table height, and rendering randomizes
lighting, backgrounds, table materials, and the poses and fields of view of the cameras. At
deployment, the real setup mirrors the simulated one (Figs.~\ref{fig:why-blocks} and~\ref{fig:s2r}). It has an FR3 with a
Robotiq 2F-85 gripper, a ZED stereo camera in front of the robot and a ZED Mini on the wrist, and
4\,cm wooden alphabet and number blocks. Since the stereo depth of the cameras is noisy at the edges of small
blocks, we estimate depth with Fast Foundation Stereo~\citep{wen2026ffs}. Appendix~\ref{app:sim2real}
gives all parameters and the real-world protocol.

\section{Experiments}
\label{sec:experiments}

This section presents five studies that use \tb to answer the questions of
Sec.~\ref{sec:intro}. Each study relies on a different capability of the framework.
Sec.~\ref{sec:s1} uses control over the training distribution to study how low-level policies
generalize to held-out spatial and structural configurations. Sec.~\ref{sec:s2} studies the failures of a hierarchical policy by oracle substitution to attribute to its high-level or low-level models. Sec.~\ref{sec:s3} uses the low-level motion policies as tools to evaluate a frontier model that acts
through them. Sec.~\ref{sec:s4} uses the ground-truth simulator state to benchmark action-conditioned world models. Finally, Sec.~\ref{sec:s5} deploys policies trained only on
\tb data on a physical robot. Unless stated otherwise, all demonstrations are generated by the
data generator of Sec.~\ref{sec:datagen}, and all policies are evaluated by the evaluator of
Sec.~\ref{sec:eval} from initial states that were not used for training.

\subsection{Generalization of low-level motion policies}
\label{sec:s1}


VLAs are pre-trained on large robot datasets with the premise that they adapt to a new workspace from a few demonstrations~\citep{black2024pi0,fang2026molmoact2}. However, the evidence on how well they generalize is conflicting. Some studies find them brittle to perturbations of their input~\citep{wang2024vlatest,fei2025liberoplus,zhou2025liberopro}, while others find that they retain skills under fine-tuning~\citep{liu2026pretrained} and benefit from co-training~\citep{lin2026cotraining}, mostly with small numbers of real-world rollouts. We use \tb to ask how well fine-tuned VLAs generalize under simple shifts of the \emph{task space}, and which changes to the training data improve their generalization. 

\begin{figure}[t]
  \centering
  \includegraphics[width=\linewidth]{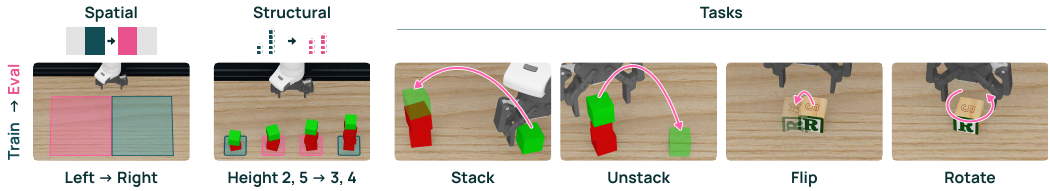}
  \caption{Tasks and splits for the generalization study. Each of the four tasks has a language
  instruction that specifies its variant, i.e., the stack height, the flip direction (forward,
  backward, left, or right), or the rotation direction (clockwise or counterclockwise).
  Spatial generalization split trains on the left region (dark green) and test on the right region (pink) from the robot perspective. Structural generalization splits 
  train on stacks of 2 and 5 blocks and test on stacks of 3 and 4. Demonstrations are generated uniformly within
  the training region.}
  \label{fig:ll-overview}
\end{figure}

\emph{Setup.} We consider four tasks, \emph{stack}, \emph{unstack}, \emph{flip} (four directions),
and \emph{rotate} (two directions). We train or fine-tune ManiFlow, $\pi_{0.5}$, MolmoAct~2, and Diffusion
Policy (DP)~\citep{chi2023diffusion} on 1,000 demonstrations per task. Without a shift between
training and test conditions, all models learn these tasks well, with mean success between 72\% and 91\%. We then shift the task space between training and test.
Specifically, we study spatial generalization by training on demonstrations in which blocks spawn only in the left half of the workspace and testing them on the held-out right region, and structural generalization by training on stacks of 2 and 5 and testing on held-out stacks of 3 and 4 (Fig.~\ref{fig:ll-overview}).
Appendix~\ref{app:ll-setup} and \ref{sec:ll-training} gives the details.

\begin{figure}[t]
  \centering
  \includegraphics[width=\linewidth]{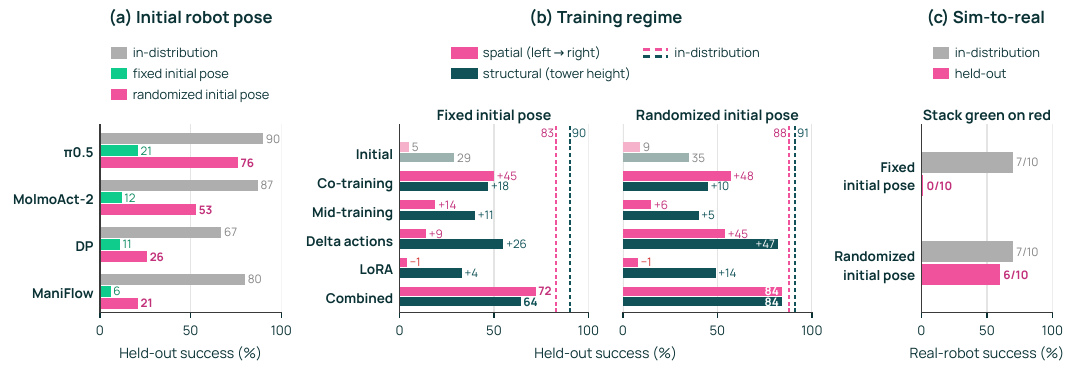}
  \caption{Generalization results of low-level motion policies. (a) Policies trained only on demonstrations from the
  left region lose 84\% of their success rate when tested in the held-out region, relative to the in-distribution performance (gray to green bars). Randomizing the initial
  robot pose within the training region raises held-out success from 16\% to 54\% of the in-distribution performance on average (green to pink bars). Success
  rates are averaged over stack, unstack, flip, and rotate. Figure (a) uses delta actions. (b) We evaluate different training regimes in spatial (left-to-right) and structural (tower-height) generalization settings for both fixed and randomized initial poses. The best generalization is achieved by co-training and mid-training with demonstrations from other tasks and by using delta joint values as actions. (c) We deploy a stack $\pi_{0.5}$ policy trained in simulation to a real robot. We apply strong augmentations, such as randomizing table heights and camera poses, to reduce the sim-to-real gap. Policy trained with randomized initial poses performs well on the real robot in both in-distribution and held-out regions, whereas policy trained with a fixed initial pose performs comparably in the in-distribution region but fail completely in the held-out region.}
  \label{fig:ll-generalization}
\end{figure}

\emph{Results.} Given the simplicity of these distribution shifts, one might expect VLAs to handle them.
However, under standard fine-tuning, all models generalize poorly (Fig.~\ref{fig:ll-generalization}a).
Policies trained only on the left region lose 84\% of their success, relative to
their in-distribution success, on the right region. 
Our results (Fig.~\ref{fig:ll-spatial}) show that the success rate $\pi_{0.5}$ maintains a considerable gap between in-distribution and held-out configurations across training steps from 100 to 10k. This suggests that the lack of generalization is not due to overfitting or to forgetting from training for too many steps.
We next change only the training data. Instead of starting every
demonstration from a fixed home pose, as is standard practice, we randomize the initial pose of
the robot within the training region. This small change raises held-out success from
16\% to 54\% of the in-distribution success, with the largest gains
for $\pi_{0.5}$ and MolmoAct~2. We hypothesize that a policy that starts from varied poses has to
decide its motion from the relative position of the gripper and the block. This learned ability carries over to the unseen regions.

We further study four techniques to improve generalization: (1) Mid-training: Before fine-tuning on each target task, we train the VLA on a larger dataset with the target task held out. Unlike the target task, this dataset has no spatial restrictions; (2) Co-training: When fine-tuning on each target task, we also draw demonstrations from other tasks into the training batch. As in mid-training, the data from these other tasks are not spatially restricted. We use a 50\%/50\% batch sampling ratio between the target task and the other tasks combined; (3) Delta action: Instead of predicting absolute future joint values, the policy predicts changes in joint values relative to the current joint positions for each action chunk; (4) Low-rank adaptation (LoRA): Instead of fine-tuning the full model, we freeze the model and add low-rank parameters, updating only these added parameters. We use $\pi_{0.5}$ and MolmoAct2 for this experiment. Our results (Fig.~\ref{fig:ll-generalization}b) show that (a) delta actions generalize significantly better than absolute joint targets, especially when used with randomized initial poses, with a +46-point success rate improvement on the held-out region; and (b) co-training gives the largest gain on spatial generalization (left-to-right), with +45 and +48 points for fixed and randomized initial poses, respectively. The best generalization is achieved by co-training and mid-training with demonstrations from other tasks and using delta actions, reaching an 84\% success rate, compared with 88\% and 91\% in-distribution performance. \tb allows us to run the same study along any axis that the task generator controls.

We evaluate a simulation-trained policy for stacking a green block on a red block in a real robot. To reduce the sim-to-real gap, we apply strong augmentations, such as randomizing table heights, block sizes, and camera poses. Our results (Fig.~\ref{fig:ll-generalization}c) show that both the fixed-initial-pose policy and the randomized-initial-pose policy generalize to the real world in the in-distribution region (7/10). However, despite the strong augmentations, the fixed-initial-pose policy fails completely in the held-out region (0/10), whereas the randomized-initial-pose policy generalizes to the held-out region with a success rate of 6/10.

\subsection{Failure attribution in hierarchical policies}
\label{sec:s2}

A hierarchical VLA can fail because its high-level model provides the wrong command, or
because its low-level model fails to execute the command correctly. In the real world evaluations, these causes are hard to separate. In \tb, we use oracle substitution (Sec.~\ref{sec:oracles}) to measure how the failures divide between high level model planning and low level model execution as tasks become harder. We compare the hierarchical system with an end-to-end policy.

\emph{Setup.} We evaluate a hierarchical VLA with \molmo~\citep{clark2026molmo2} as the high-level model and either ManiFlow~\citep{yan2025maniflow} or the low-level oracle as the low-level model. The oracle condition measures failures due to planning, and the gap between the two conditions measures failures due to execution. The task is to spell a three-letter word with a stack of
letter blocks in scenes with up to 10 blocks, at the easy, medium, and hard levels of
Sec.~\ref{sec:framework}. We train all models on 32K Easy, 22K Medium, and 23K Hard demonstrations with the training pool of blocks, and hold out 6 letter, 2 digit, and 4 color blocks as \emph{unseen}.


\begin{table}[t]
  \centering
  \setlength{\tabcolsep}{5pt}
  \begin{tabular}{llcccc}
    \toprule
    & & \multicolumn{2}{c}{Seen} & \multicolumn{2}{c}{Unseen} \\
    \cmidrule(lr){3-4} \cmidrule(lr){5-6}
    Level & Method & SR & PS & SR & PS \\
    \midrule
    Easy   & $\pi_{0.5}$       & 60.5   & 54.9   & 0.5   & -11.0   \\
           & \molmo + ManiFlow & 72.0 & 70.6 & 57.0 & 58.3 \\
           & \molmo + Oracle   & 97.5 & 98.1 & 83.0 & 82.8 \\
    \midrule
    Medium & $\pi_{0.5}$       & 37.0   & 59.2   & 0.0   & 9.0   \\
           & \molmo + ManiFlow & 46.5 & 74.9 & 32.5 & 53.5 \\
           & \molmo + Oracle   & 62.0 & 84.2 & 42.5 & 63.8 \\
    \midrule
    Hard   & $\pi_{0.5}$       & 26.5   & 51.4   & 0.0   & 8.8   \\
           & \molmo + ManiFlow & 37.5 & 59.8 & 17.5 & 35.2 \\
           & \molmo + Oracle   & 46.5 & 71.8 & 26.0 & 43.7 \\
    \bottomrule
  \end{tabular}
  \caption{Online evaluation in simulation on seen and unseen blocks. $\pi_{0.5}$ is a finetuned as an end-to-end hierarchical policy that predicts the high level task to the next skill and then the actions. \molmo + ManiFlow and \molmo + Oracle are hierarchical, with \molmo as the high-level model and either ManiFlow or the low-level oracle as the low-level model. We report the success rate (SR, \%) and the partial success (PS, \%) of Sec.~\ref{sec:metrics}.}
  \label{tab:hier}
  \vspace{-1.5em}
\end{table}

\emph{Results.} Our results (Table~\ref{tab:hier}) show that (a) a VLM can be trained to plan at
the level of skills when the task needs only pick and place (97.5\% on seen blocks
and using the oracle); (b) planning degrades when at least one block must be re-oriented (62.0\%) and further under partial observability (46.5\%). The partial progress stays much higher than success because the planner often completes the stack but gets the orientation wrong on one or more letters; (c) replacing the oracle with ManiFlow lowers success by 16 points on average, so the system needs better recovery from execution errors; and (d) success drops on unseen blocks at every level.

\emph{Training the high-level model.} Since \tb records the PDDL problem and the plan of every
demonstration, the high-level model can be supervised with more than the next skill. We test two
additions. First, we co-train \molmo on its pre-training pointing data, which makes up 25\% of each batch.
Second, we train \molmo to reason before it acts: it first states which goal relations do not yet
hold and the next move, and only then predicts the skill. For the goal ``stack X blue red'', for
example, it answers ``now: X not on blue, blue not on red, white on blue. next: move white to
table.'' before pointing to the white block and predicting \emph{pick}. Averaged over seen and
unseen blocks, co-training adds 2.4 points of success, reasoning adds 1.8 points, and combining
the two adds 8.7 points.

\emph{End-to-end policy.} We also evaluate $\pi_{0.5}$~\citep{intelligence2025pi05}, a single
3B-parameter VLA that we fine-tune from the released $\pi_{0.5}$ base checkpoint on the same
demonstrations. At every 25-step action chunk, it predicts the next skill as text (e.g.,
``pick at 405, 203'') and then delta joint-position actions (setup in
Appendix~\ref{app:pi05}). $\pi_{0.5}$ is 10.7 points below \molmo + ManiFlow on seen blocks, averaged across the difficulty levels, and near zero on unseen blocks (Table~\ref{tab:hier}). Its partial progress can be negative, because PP subtracts the goal conjuncts a policy
undoes (Sec.~\ref{sec:metrics}): $\pi_{0.5}$ often flips letter blocks that already faced the
right way. The two systems differ in three ways that likely contribute to the performance regression compared to the Molmo2-ManiFlow hierarchical system. First, \emph{resolution}: \molmo reads the front camera at $640{\times}360$, whereas $\pi_{0.5}$
squeezes it into $224{\times}224$. Reading letters and their orientation needs fine detail and benefits from higher resolution.
Second, \emph{when the skill is chosen}: the hierarchical system queries \molmo only at the start
of an episode and when ManiFlow signals that the skill is done, and it keeps the command fixed for
the whole skill. $\pi_{0.5}$ was trained without the skill-done signal and updates the target skill at every 25-step chunk,
so it may change which blocks to operate on partway. Changing rarely helps, because each skill should
finish before the next skill in the sequence can begin. Third, \emph{training}: the two systems were trained under different budgets. We fine-tune $\pi_{0.5}$ on approximately 10.2M samples (40K steps at batch size 256, about 0.08 epochs), whereas ManiFlow is trained on 205M samples (200K steps at batch size 1024, about 1.5 epochs). We also supervise $\pi_{0.5}$ only on the next skill and do not co-train it on reasoning or auxiliary data, which improves \molmo.


\subsection{Frontier models acting through tools}
\label{sec:s3}

An \emph{agentic system} uses an off-the-shelf frontier model, the \emph{agent}, in a closed loop
with its environment through a set of tools. We use the tools of Sec.~\ref{sec:eval} to ask
whether agents can (1) solve embodied versions of classical planning problems, (2) search
partially observable scenes efficiently, and (3) learn to use their skills better through their
own experiments~\citep{hedegaard2026leap}. All experiments use Claude Opus~5.5. The agent sees the scene
through a camera image and acts only by calling skills, whose arguments are pixel coordinates in that image,
e.g., pointing at the block to pick or the block to stack on. The skills differ between the studies. Classical
planning uses the oracle skills, search and spell uses skills backed by the learned ManiFlow
policies, and skill model learning uses oracle skills modified to have hidden preconditions and random failures.

\emph{Classical planning.} Only a few years ago, language models struggled to plan in
Blocksworld~\citep{valmeekam2023planbench}. On 30 Blocksworld-style stacking tasks with five or six
blocks, 30/30 of the agent's text-only plans are valid and 28/30
optimal. Acting in \tb, it solves 28/30 tasks when it commits to a plan first and 30/30 under
closed-loop execution. Using a non-optimal place skill which drops the block in 10\% of calls, closed-loop execution raises success from 22/30 to 26/30
(Appendix~\ref{app:agentic-exp}).

\begin{figure}[t]
  \centering
  \includegraphics[width=0.46\linewidth]{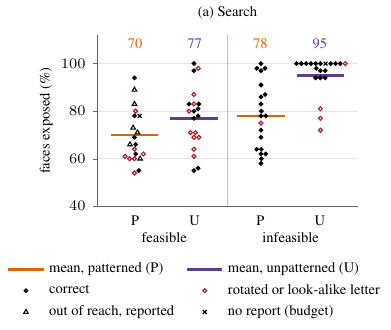}\hspace{14pt}%
  {\fontfamily{ptm}\fontsize{8.1}{9.5}\selectfont
  \begin{tabular}[b]{@{}c@{}}
    (b) Faces\\[1pt]
    patterned\\
    \includegraphics[width=0.19\linewidth,trim=0 980 0 0,clip]{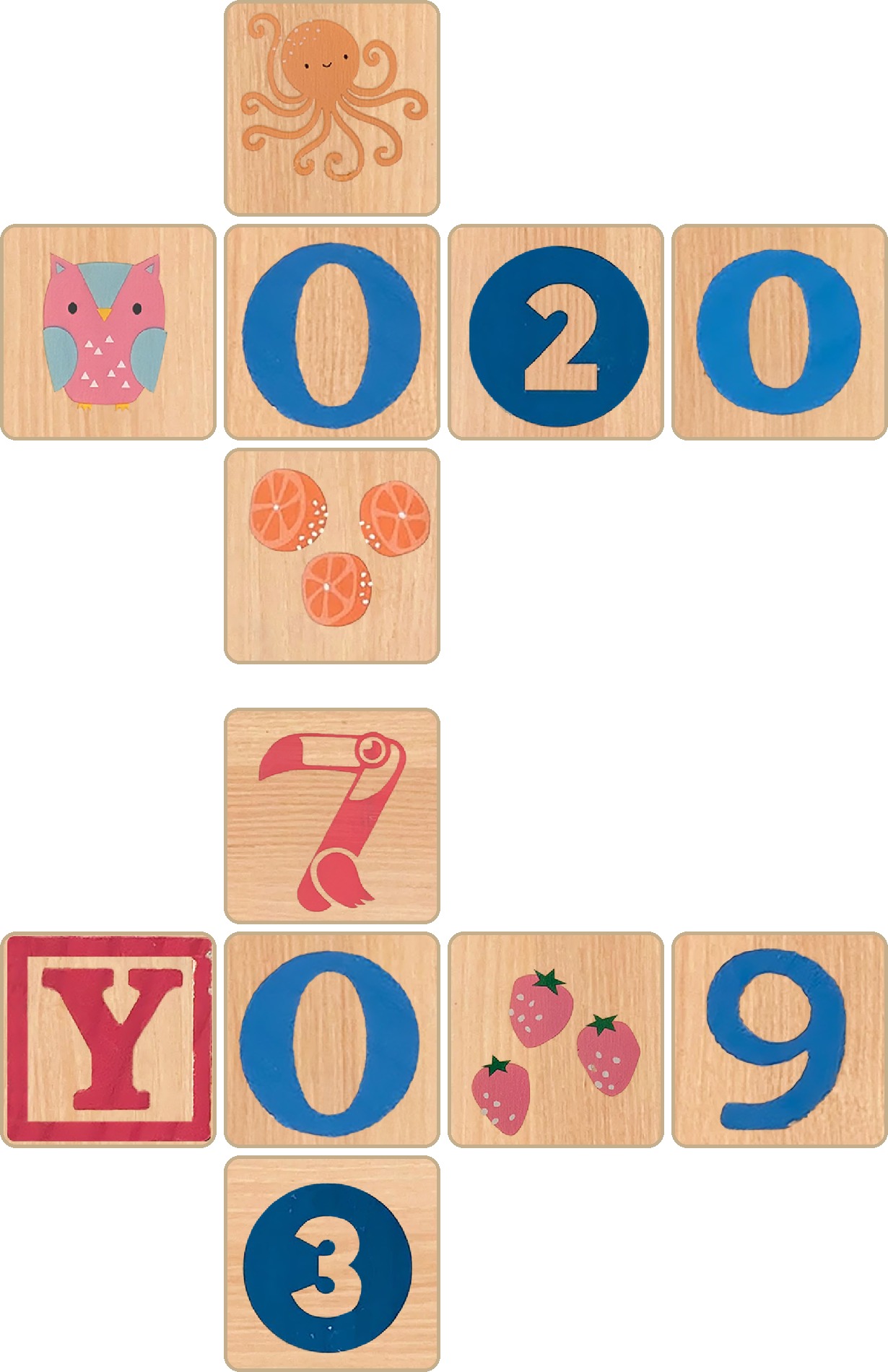}\\[3pt]
    unpatterned\\
    \includegraphics[width=0.19\linewidth,trim=0 0 0 980,clip]{figs/tr/ag_block_nets.jpg}
  \end{tabular}}
  \caption{Agent on search and spell. (a) Share of letter faces the agent had exposed by
  the end of each episode, on feasible and infeasible tasks with patterned (P) and unpatterned
  (U) blocks. Each marker is one episode (20 per column), and its shape gives the outcome. The
  colored line and the number above it give the mean. (b) The six faces of a patterned and an unpatterned block, unfolded. All faces of the patterned O block
  show O, as the letters O and o and as pictures of things that start with O (owl, octopus,
  oranges), plus a digit. The faces of the unpatterned block that carries the O for OWL in one
  unpatterned task are unrelated.}
  \label{fig:agentic}
\end{figure}

\begin{figure}[t]
  \centering
  \includegraphics[height=0.2\linewidth]{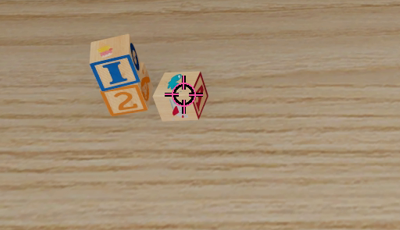}\hspace{2pt}
  \includegraphics[height=0.2\linewidth]{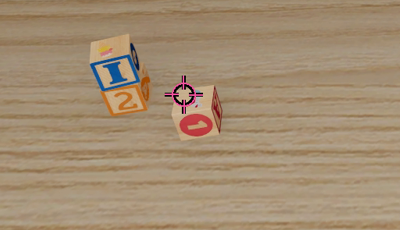}\hspace{2pt}
  \includegraphics[height=0.2\linewidth]{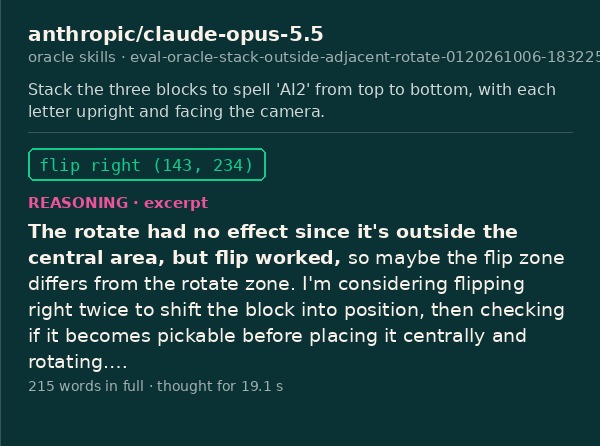}\\[1pt]
  {\small (a) One tool call: \texttt{flip right (143, 234)}, before and after, with the agent's reasoning}\\[4pt]
  \includegraphics[width=0.245\linewidth]{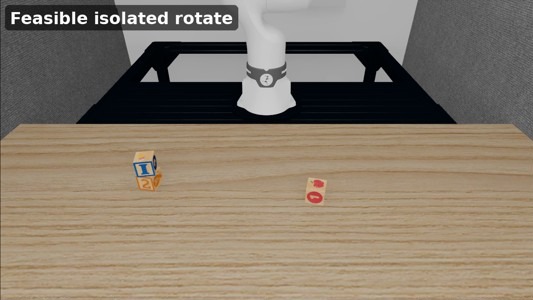}\hfill
  \includegraphics[width=0.245\linewidth]{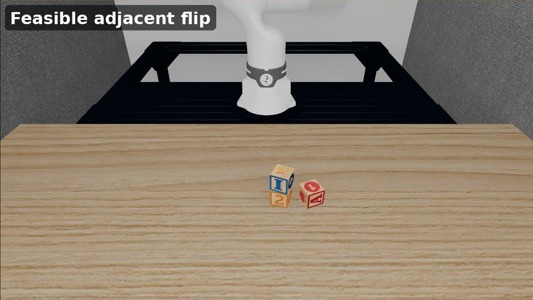}\hfill
  \includegraphics[width=0.245\linewidth]{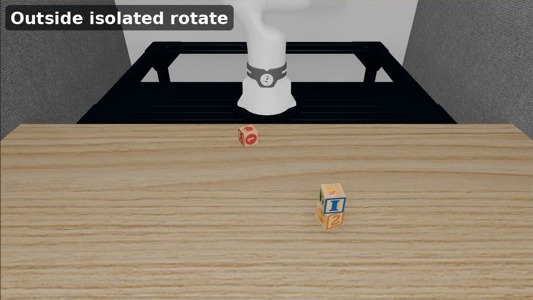}\hfill
  \includegraphics[width=0.245\linewidth]{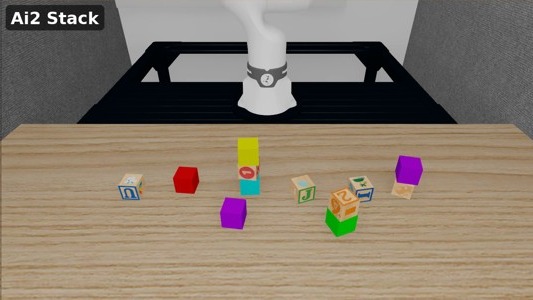}\\[1pt]
  {\small (b) Start states for skill model learning}\\[4pt]
  \includegraphics[width=0.245\linewidth]{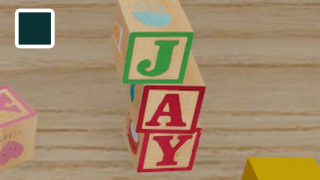}\hfill
  \includegraphics[width=0.245\linewidth]{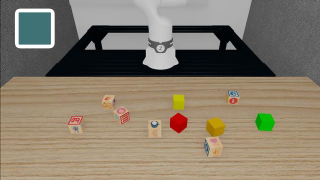}\hfill
  \includegraphics[width=0.245\linewidth]{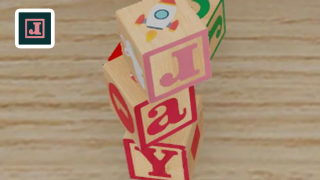}\hfill
  \includegraphics[width=0.245\linewidth]{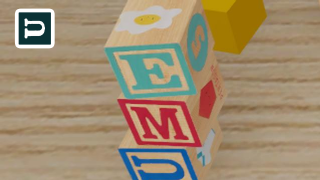}\\[1pt]
  {\small\makebox[0.245\linewidth]{(c) Solved}\hfill\makebox[0.245\linewidth]{(d) Declared impossible}\hfill\makebox[0.245\linewidth]{(e) Look-alike glyph}\hfill\makebox[0.245\linewidth]{(f) Misoriented letter}}
  \caption{Agents acting in \tb through tools. (a) The agent points at a pixel of the front camera
  image (pink marker) and calls a skill. Here it has found that a rotation outside the central
  workable area has no effect, while a flip still works, and it flips the block to the right. (b)
  Start states for skill model learning vary the region (inside or outside the workable area),
  whether another block is adjacent, and whether a rotation or a flip is needed. The last one is
  the cluttered scene. (c--f) Outcomes of search and spell episodes: a correct tower, an
  infeasible task correctly declared impossible, a tower that uses a look-alike glyph in place of
  a letter, and a tower with a misoriented letter.}
  \label{fig:agent-views}
\end{figure}

\emph{Search and exploration.} In \emph{search and spell} tasks, the agent has to find the letters
of a three-letter word among 10 blocks and stack them into an upright tower, and no letter of the
word is visible at the start. In half of the tasks a letter is missing, and the correct answer is
to declare the task impossible. On \emph{patterned} blocks, all faces of a block show the same
letter in different forms (e.g., A, a, and an apple), and on \emph{unpatterned} blocks the faces
are unrelated. The skills are backed by ManiFlow. The agent solves or correctly declares
infeasible 63\% of the problems. Its failures are perceptual (Fig.~\ref{fig:agent-views}c--f). It leaves a letter in
the wrong orientation in 15\% of the episodes and uses a look-alike glyph in 14\%, while its planning and search succeed. On feasible tasks, it exposes 70\% of the letter faces with patterned blocks and 77\% with
unpatterned blocks, and on infeasible tasks 78\% compared with 95\% (Fig.~\ref{fig:agentic}a). The agent uses the patterns to infer hidden faces
and stops searching earlier when it can.

\emph{Skills designed to fail.} Real skills fail, and their descriptions rarely say when. \tb
supports two kinds of skills, learned policies such as ManiFlow and oracle skills written as code
(Sec.~\ref{sec:skills}). The failures in this section are designed into the oracle skills. Because
these skills are code, skill failure becomes an experimental variable. We can make them fail with a
known cause and a known rate, and measure how an agent copes. In the classical
planning study, the oracle place skill drops the block 6\,cm above its target in 10\% of the calls. For
skill model learning, we replace five motor skills (pick, stack, place on table, rotate, and flip) with versions of the oracle skills that fail in two designed ways, and the
default descriptions mention neither (Table~\ref{tab:quirks} in Appendix~\ref{app:agentic-exp}). First, each skill has hidden
preconditions. Pick needs an open gripper, is refused for a block within 3\,cm of a stack, and
picks the top block when pointed at a lower one. Rotate and flip need an empty gripper and a block
that lies alone on the table inside a central workable area, which follows the region where our
learned skills work. A refused skill fails silently: the arm moves toward the
block and stops, and no error comes back, so the agent can only see the failure in the image (Fig.~\ref{fig:agent-views}a). A
refused pick also leaves the gripper closed, so the next pick fails as well. Second, the skills
fail at random. Rotate turns the wrong way in 25\% of calls, flip does
nothing in 10\% and tips the block the wrong way in 20\%, and a
placed block drops from 6\,cm above its target in 10\%. Because every failure is known exactly, we
can grade what the agent learns against the code of the skills.

\begin{figure}[t]
  \centering
  \includegraphics[width=0.7\linewidth]{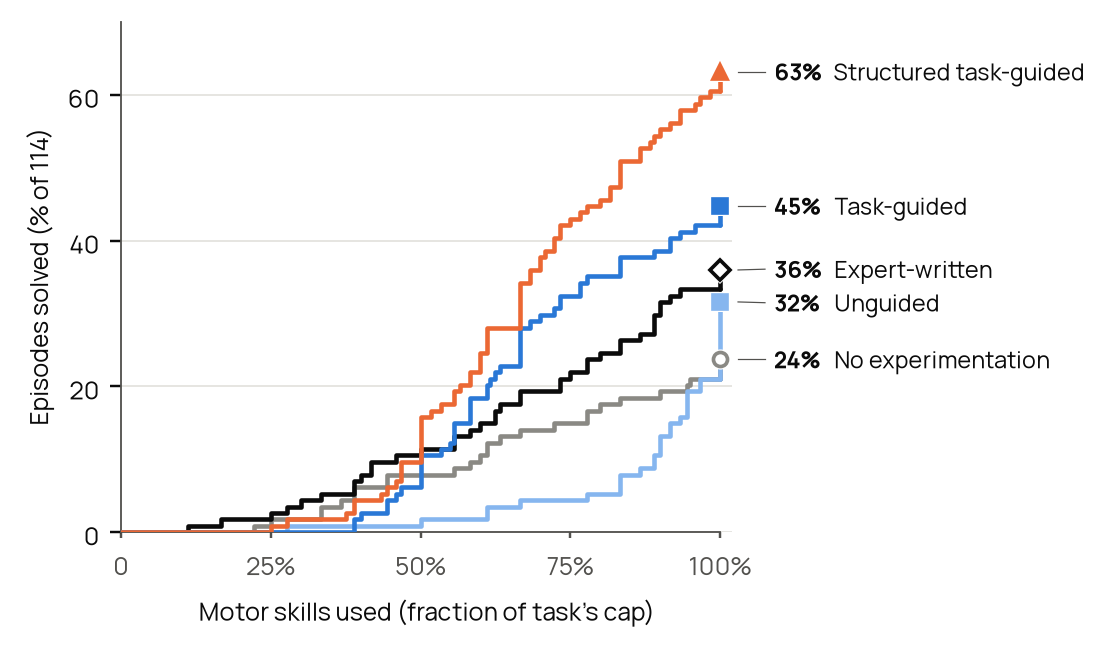}
  \caption{Skill model learning on the A-I-2 stacking tasks. Each curve gives the share of the 114
  episodes solved within a given fraction of the motor skill calls allowed for the task (12 to 60,
  depending on the task family), and the marker at the right gives the final success rate. The
  skill descriptions come from no experimentation (the default descriptions), from the expert who
  designed the skills, or from the agent's own unguided, task-guided, or structured, task-guided
  experiments.}
  \label{fig:agentic-learning}
\end{figure}

\emph{Learning a model of its own skills.} The agent has to find these failures by itself.
In an experimentation phase with a budget of \$25, the agent runs its own trials in \tb and rewrites its skills' descriptions.
A fresh agent then stacks the blocks A, I, and 2 into an upright tower facing the camera, using
only those descriptions, from 114 start states that vary the region, the
proximity of other blocks, and the reorientation skill needed, plus a cluttered scene (Fig.~\ref{fig:agent-views}b). We compare
the default descriptions, which involve no experimentation, descriptions written by the expert who
designed the skills, and three sets of descriptions that the agent learns. In \emph{unguided}
experimentation, the agent runs whatever experiments it chooses. In \emph{task-guided}
experimentation, it also sees 49 example tasks from the evaluation distribution before it
experiments. In \emph{structured, task-guided} experimentation, it must in addition follow an
experimental protocol, which states a hypothesis and a success criterion for every batch of
trials. Appendix~\ref{app:agentic-exp} also reports structured experimentation without example tasks.

The agent makes good use of a detailed description of what its skills can and cannot do. With the
expert-written descriptions, success rises from 24\% to 36\% (Fig.~\ref{fig:agentic-learning}).
Descriptions that the agent learns from its own unguided experiments are almost as good, with
32\%. When the agent knows the tasks it will have to solve before it runs its experiments, it
learns better descriptions, which raise success from 32\% to 45\%, above the expert-written
descriptions. With the experimental protocol in addition, success reaches 63\%, by far the best
result. On identical start states, these descriptions win 41 episodes that the expert-written
ones lose and lose 10 (paired McNemar test, $p<10^{-4}$). The two interventions improve different
parts of the task. The example tasks mostly improve the plan, raising the share of episodes that
build the tower from 0.59 to 0.80. The protocol mostly improves reorientation, raising the share of
built towers whose letters are all oriented correctly from 0.56 to 0.86. The learned descriptions
help in three ways. First, the agent wastes fewer motor calls on refused skills,
13--19\% against 40\% with the default descriptions. Second,
structured experiments remove false beliefs. The unguided agent concluded that the arm must return
home before every pick, a ritual that took 33\% of its motor calls, whereas
the structured agent tested this belief for rotate and flip, and rejected it both times.
Third, the learned descriptions contain
recipes for recovery and verification. After a rotation went the wrong way, the agent still
succeeded in 70\% of the episodes, against 24\% with the default
and 33\% with the expert-written descriptions, and when it reported success it was
right in 87\% of the episodes, against 38\% and 49\%. The expert-written descriptions are the most exact, yet they are less
useful for planning. The learned descriptions also hold operating knowledge that no list of preconditions
contains, such as where to click on a block, a systematic offset of placements, and a fitted map
from pixels to the table (Appendix~\ref{app:agentic-exp}).

\subsection{World models as simulators}
\label{sec:s4}

Action-conditioned world models (WMs) predict how a scene changes in response to the actions of a
robot, and they are increasingly used in place of physics simulators to train and evaluate
policies~\citep{hafner2019dream,guo2026ctrlworld,wang2026iws,jain2026weaver,yin2026playworld,guo2026vlaw}.
However, WMs differ in architecture and in what they predict.
Comparing their image
quality, for example, is neither fair nor relevant to the success of a policy. We use the ground-truth state of
\tb to compare WMs on what a policy needs from them, i.e., predicting block interactions and the
outcome of a trajectory, and relate these predictions to the success of policies trained on their
rollouts.

\begin{figure}[t]
  \centering
  \includegraphics[width=\linewidth]{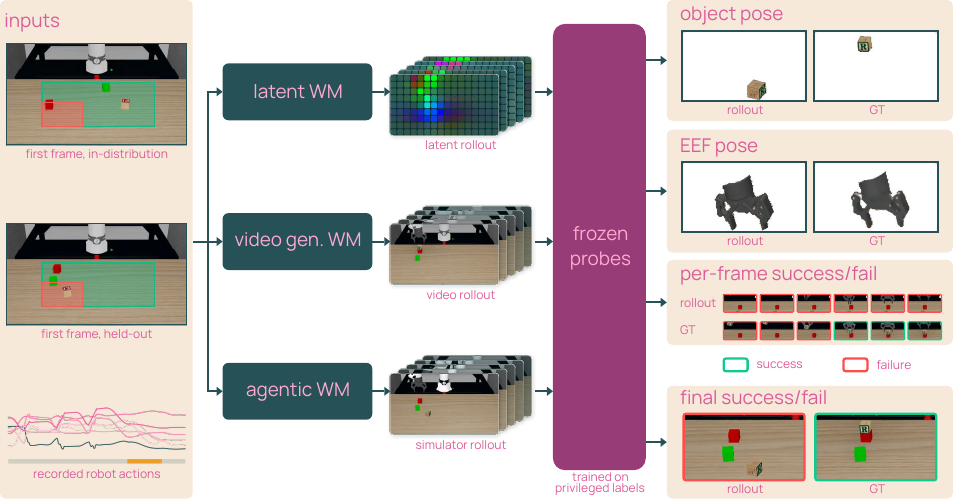}
  \caption{World-model evaluation. Each WM receives a first frame, from the training region or
  from the held-out region (the green area marks the training region), together with the
  recorded actions, and rolls out the trajectory. Frozen probes trained on simulator labels read
  the object pose, the end-effector pose, average success/fail F1, and the final success or
  failure from the rollout, and we compare them with the ground truth (GT).}
  \label{fig:wm-eval}
\end{figure}

\emph{Setup.} We compare video WMs (Wan~2.2~\citep{wan2025wan} with an action-conditioning module,
Ctrl-World~\citep{guo2026ctrlworld}, and WEAVER~\citep{jain2026weaver}),
latent WMs (LeWM~\citep{maes2026leworldmodel} and V-JEPA~2.1~\citep{murlabadia2026vjepa2_1}), and an
agentic approach in which GPT-6 Astra writes and fits a MuJoCo simulator from the data. Each of
the four tasks (pick and place, flip, rotate, and a task that mixes the others) has 900 training and 100 held-out
trajectories, half of which are failures created by perturbing a skill. The held-out trajectories start
in a region of the table that is not included in the training data. For this world-model study, the flip
and rotate demonstrations are generated with PPO-trained RL skills (separate from the FlashSAC
skills of Sec.~\ref{sec:skills}). Each WM rolls out a trajectory from its
first frame along with the recorded actions, and frozen probes trained on simulator labels read the object
pose, the end-effector pose, and the success of the trajectory from the rollout
(Fig.~\ref{fig:wm-eval} and Appendix~\ref{app:wm-exp}).

\begin{figure}[t]
  \centering
  \includegraphics[width=0.66\linewidth]{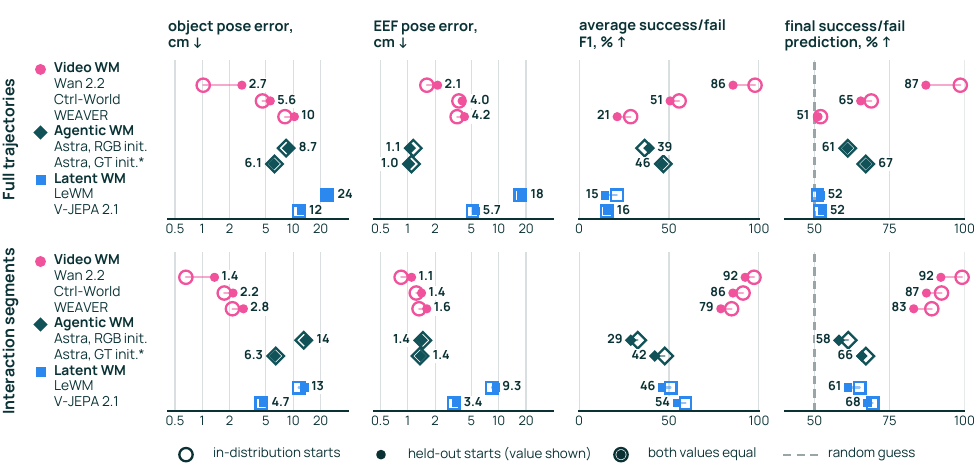}
  \caption{World-model benchmark. Values are averaged over the four tasks (full trajectories) or
  the four kinds of interaction segments. Rings show starts in the training region and dots show
  held-out starts, and the numbers give the held-out value. $^\ast$Astra with the true initial
  object poses. Astra's interaction-segment results exclude segments in which the block fell off
  the table.}
  \label{fig:wm-benchmark}
\end{figure}

\emph{Results.} Our evaluation (Fig.~\ref{fig:wm-benchmark}) shows that (a) video WMs predict
interactions and outcomes best. Wan~2.2 has an object pose error of 2.7\,cm over
full trajectories and predicts the outcome of 87\% of held-out trajectories, and
Ctrl-World and WEAVER are accurate on short segments but fall behind over full trajectories;
(b) latent WMs capture short interactions, e.g., LeWM predicts the outcome of 82\%
of held-out pick segments, but they drift over full trajectories (12--24\,cm pose error; 12\,cm
for V-JEPA~2.1 and 24\,cm for LeWM); and (c) accurate tracking of the robot does not imply accurate prediction of the
interaction, since Astra tracks the end effector to 1.0\,cm but predicts the
outcome of flips at chance. When we train ManiFlow on WM rollouts, a policy trained only on Wan
rollouts reaches 71\% success, close to the 80\% of the policy
trained on real demonstrations, and adding rollouts from the held-out region raises success there
from 19\% to 74\% with Wan~2.2 (32--74\% across video WMs). Latent WM rollouts remain weak for
policy learning. Both the composite benchmark score $S$ ($\rho = 0.96$ in-distribution and
$0.89$ held-out) and individual readouts ($\rho = 0.65$--$0.99$, led by object pose error and
average success/fail F1) strongly predict which WMs produce useful training data. \tb therefore lets us compare WMs on what policies need from them, and
the comparison carries over to policy learning.

\subsection{Sim-to-real transfer}
\label{sec:s5}

Conclusions drawn in simulation are useful only if they hold on a real robot. We deploy policies
trained only on \tb data on a physical FR3 (Sec.~\ref{sec:deploy}), with no real-world
demonstrations.

\emph{Setup.} We evaluate ManiFlow with RGB input and with RGB-D input on single skills (pick,
place, flip in four directions, and rotate in both directions), and \molmo with RGB ManiFlow on
three-letter stacking in the easy setting of Sec.~\ref{sec:s2}. Scenes contain 4 to 10 unseen
blocks arranged by an operator from initial states of the simulation evaluation, and an episode
succeeds only if the correct blocks reach their targets without collisions or operator
intervention (Appendix~\ref{app:sim2real}).

\begin{table}[t]
  \centering
  \small
  \setlength{\tabcolsep}{6pt}
  \begin{tabular}{lccc}
    \toprule
    Policy & \makecell{Sim\\(collisions allowed)} & \makecell{Sim\\(collisions fail)} &
      \makecell{Real\\(collisions fail)} \\
    \midrule
    ManiFlow RGB & 84.6 & 82.9 & 69.2 \\
    ManiFlow RGB-D & 88.8 & 87.7 & 73.6 \\
    \molmo + ManiFlow RGB & 57.0 & 46.0 & 37.0 \\
    \bottomrule
  \end{tabular}
  \caption{Success rates (\%) on unseen blocks in simulation and on the real robot. ManiFlow is
  scored per skill and \molmo + ManiFlow per episode of three-letter stacking in the easy setting.
  }
  \label{tab:sim2real}
\end{table}

\emph{Results.} Zero-shot, the RGB ManiFlow policy achieves 69.2\% skill-level
success over 52 real-world trials, compared with 82.9\% in simulation, and the RGB-D policy achieves 73.6\%, compared with 87.7\% in simulation (Table~\ref{tab:sim2real}). Depth input helps in both simulation and real performance. The hierarchical system succeeds in 35\% of 20 real-world episodes of three-letter stacking, compared with 46\% in simulation. In all three cases, the ranking of the policies in simulation is the same as on the real robot. The most common failure case for the hierarchical system in the real robot evaluation was acting on the wrong block, The second was predicting the wrong action on the correct block. Finally, there were action model execution failures.

\section{Conclusion}
\label{sec:conclusion}

\tb aims to enable the scientific investigation of foundation models by supporting controlled experiments at scale. 
It is a simulation framework in which one symbolic task specification drives data generation, training, and evaluation of robot policies.
Our studies show (1) that fine-tuned VLAs generalize poorly under simple shifts of the task
space and that small changes to the training data recover much of the lost success, (2) that the
failures of hierarchical and agentic systems can be traced to perception, planning, or execution,
(3) that \tb can benchmark world models against the ground truth and reveal important capability limitations, and (4) that policies trained in \tb
transfer to a physical robot zero-shot.

\tb currently covers a single domain, a single arm, and a single gripper.
Because of its limited scope to blocks, its value as a testbed rests on the assumption that the scientific insights we gain from blocks will provide valuable insights on how to improve training regimes and robot foundation models deployed in real and open-ended environments. 
While we present initial sim-to-real results, they are based on a small number of real-world trials, and more trials are needed before simulated success can be used to accurately predict real world success across tasks and skills.

Despite its current limitations, we believe that \tb opens up a number of exciting research directions. Much as children explore and build an intuitive understanding of the world around them, \tb offers an ideal testbed for studying how robots, through active exploration and play, can learn predictive models that unlock new capabilities and robustness to real-world dynamics. By design, the framework is easily extensible: we plan to add more diverse assets, deformables, and liquid simulation, along with additional robot arms, including dexterous and bimanual manipulators. As agentic systems grow more capable, rigorous investigation and evaluation of this paradigm will become essential. Our initial experiments show that block environments and tasks are already complex enough to explore the capabilities of agentic systems, and we believe that future, more asset-rich extensions will allow these environments to continue challenging and pushing the frontier of such models.   Ultimately, \tb is a foundation for many research directions; a way to deepen our understanding of existing approaches, and a resource for training the next generation of capable robot foundation models.

\section*{Acknowledgments}
We thank the Fund For Science and Technology (FFST) for funding this work. We are grateful to Karen Farley, Patricia Balik, and Carissa Schoenick
for project management, and Kristin Cha for executive assistance. We also thank the office, IT, and cluster teams at Ai2 for their support.

\clearpage
\bibliographystyle{abbrvnat}
\bibliography{references}

\clearpage
\appendix

\section{Framework Details}
\label{app:framework}

This appendix gives the details of the assets, scenes, predicates, and task generators of
Sec.~\ref{sec:framework}.

\subsection{Assets and scenes}
\label{sec:assets}

\emph{Blocks.} \tb has two kinds of blocks. \emph{Color blocks} are plain cubes whose color is
drawn from a fixed palette, with a small per-block color jitter so that several blocks of the
same color have slightly different shades. \emph{Glyph blocks} are alphabet-style toy blocks
with a letter (A--Z) or a digit (1--10). There are 36 glyph blocks. Each one carries an
uppercase character on its front face and the matching lowercase character on its back face,
and four illustrations on its remaining faces. On letter blocks, three of these illustrations
show things whose names start with the letter (e.g., an apple, an airplane, and an ant on the
A block), and the fourth shows a number or a shape. Because the six faces of a glyph block are
all distinct, the full 3D orientation of the block can be seen and named.
Appendix~\ref{app:assets} lists all faces. We provide two glyph asset libraries, a standard set
and a larger set, and block edge lengths range from 3 to 5\,cm.

\emph{Scene.} The scene is modeled on a DROID-style tabletop~\citep{khazatsky2024droid}. A Franka Research~3 (FR3) arm with a Robotiq
2F-85 parallel-jaw gripper is mounted in front of a table on which the blocks are spawned. A
front camera faces the robot head-on, and a second camera is mounted on the wrist. The policy
and all skills run at 25\,Hz, and physics runs at 100\,Hz. \tb uses Isaac
Lab 3.0~\citep{nvidia2025isaaclab} for simulation with the Newton physics backed. Blocks that a task does not use are parked out of view, so
one simulator process can run tasks with different sets of blocks.

\emph{Scene profiles.} Some physical properties, such as the size of an object, cannot be
changed once an Isaac Lab scene is built. \tb therefore samples $K = 8$ \emph{scene profiles}
when a task package is generated. Each profile fixes the block size between 3 cm and 5 cm (shared by all blocks
of an environment) and the table height -5 cm to 5 cm from base of the robot. Each parallel environment carries one profile, and
initial states are matched to environments by the values of their profile, so an initial state
sampled for a 3\,cm block is never executed with 5\,cm blocks. The skills read the profile of
their environment, so a trajectory is always consistent with the physics it is executed in.
E.g., the flip skill presses harder on low-friction blocks. Visual properties (lighting,
backgrounds, textures, and camera intrinsics and extrinsics) are randomized later, when the
recorded trajectories are rendered (Sec.~\ref{sec:rendering}).

\subsection{Predicates and orientations}
\label{sec:predicates}

\begin{table}[h]
  \centering
  \small
  \setlength{\tabcolsep}{5pt}
  \begin{tabularx}{\linewidth}{@{}lX@{}}
    \toprule
    Predicate & Holds iff \\
    \midrule
    \texttt{on}$(a, b)$ & $|\Delta x|, |\Delta y| \le 2$\,cm and $0 < \Delta z \le 9$\,cm between
      the centers of $a$ and $b$ \\
    \texttt{on\_table}$(a)$ & the center of $a$ is over the table top (with a 2\,cm margin) and
      its bottom face is within 2\,cm of the table top \\
    \texttt{clear}$(a)$ & no block is \texttt{on} $a$ \\
    \texttt{ori\_of}$(a, o)$ & the rotation from canonical orientation $o$ to the pose of $a$
      tilts the vertical axis by at most $5^\circ$ and has a total angle of at most $40^\circ$ \\
    \texttt{next\_to}$(a, b)$ & $|\Delta z| \le 2$\,cm, and $a$ is flush with $b$ along one
      horizontal axis ($\pm 3$\,cm) and centered on it along the other ($\pm 4$\,cm) \\
    \texttt{on\_}$s(a, b)$ & $a$ is flush against side $s \in \{$front, back, left, right$\}$ of
      $b$ in the edge frame of $b$: gap $5 \pm 10$\,mm, lateral offset at most 1\,cm, bottom
      faces level within 1\,cm \\
    \texttt{pick\_obstructs}$(a, b)$ & $a$ is within 10\,cm of $b$ in the table plane and
      $|\Delta z| \le 2$\,cm \\
    \texttt{holding}$(g, a)$, \texttt{handempty}$(g)$ & the gripper $g$ holds $a$, or holds no
      block \\
    \bottomrule
  \end{tabularx}
  \caption{Geometric predicates of the \tb blocks domain. Each predicate is a classifier over
  the block poses in the robot base frame. Static predicates over orientations
  (\texttt{up\_face}, \texttt{front\_face}, \texttt{flip\_next}, \texttt{yaw\_next}) encode
  the orientation graph, and derived predicates (Sec.~\ref{sec:planning}) encode geometric
  constraints of the skills.}
  \label{tab:predicates}
\end{table}

A cube resting on the table can be in one of 24 orientations: one of six faces points up, and
the block can be turned to one of four yaws around the vertical axis. \tb names these canonical
orientations $o_1, \ldots, o_{24}$ and describes the orientation of each block with
\texttt{ori\_of}$(b, o)$. Static facts relate the orientations to each other.
\texttt{up\_face}$(o, f)$ and \texttt{front\_face}$(o, f)$ give the faces that point up and
toward the front camera in orientation $o$, \texttt{flip\_next}$(d, o, o')$ gives the
orientation $o'$ that a flip in direction $d \in \{$forward, backward, left, right$\}$ reaches
from $o$, and \texttt{yaw\_next}$(d, o, o')$ gives the orientation that a $90^\circ$ rotation
in direction $d \in \{$cw, ccw$\}$ reaches. Together, these facts let the planner reason about
which sequence of flips and rotations makes a given letter readable, i.e., upright and facing
the front camera. Table~\ref{tab:predicates} lists the geometric predicates, and the full
domain is in Appendix~\ref{app:domain}.

\subsection{Task generators}
\label{sec:tasks}

\begin{table}[t]
  \centering
  \small
  \setlength{\tabcolsep}{4pt}
  \begin{tabularx}{\linewidth}{@{}lX@{}}
    \toprule
    Generator & Tasks \\
    \midrule
    Stack-$n$ ($n = 2, 3, 4$) & Stack $n$ letter blocks into a readable word in scenes with 4--10
      letter, digit, and color blocks. Blocks start on the table or in towers. Letters start
      readable (easy), visible but not upright (medium), or at random orientations (hard). \\
    Flip & Flip one block once, with an optional direction and goal orientation, among 0--5
      distractors. \\
    Rotate & Rotate one block by $90^\circ$ (cw or ccw), with an optional goal orientation, among
      0--5 distractors. \\
    Push-align & Push one block flush against a given side of another block, among 0--5
      distractors that may lie in the push path. \\
    Spelling & Spell a given word as a vertical stack (letters start at random orientations) or
      as a left-to-right line built by pushing. \\
    Search & Find a hidden target letter among distractor blocks that start at random
      orientations, so blocks must be flipped to reveal it. \\
    Simple skills & One or two flip and rotate goals for letters in cluttered scenes. \\
    Play scenes & A few glyph blocks for play data, whose goals are chosen online
      (Sec.~\ref{sec:play}). \\
    \bottomrule
  \end{tabularx}
  \caption{Main task generators of \tb. Every generator writes PDDL problems, and the data
  generator samples initial states for each problem.}
  \label{tab:task-generators}
\end{table}

Tasks are written as PDDL problems over the vocabulary of Sec.~\ref{sec:predicates}.
Procedural task generators (Table~\ref{tab:task-generators}) produce problems for stacking,
flipping, rotating, pushing a block next to another one, spelling a word, and searching for a
letter. Each generator writes the initial relations between blocks and the goal, and the data
generator samples many concrete initial states that satisfy the initial relations for each
problem (Sec.~\ref{sec:datagen}).

The generators expose the parameters $\theta$ of Sec.~\ref{sec:formal}. We describe the
three-block stacking generator as an example, since most of our studies use it. A scene holds
between 4 and 10 blocks, with larger scenes slightly more likely. Every scene contains four
letter blocks and at most four color blocks, and the remaining blocks are digit blocks. Three of
the letter blocks form the goal word, and the other blocks act as distractors that add clutter
without making the plan longer. Blocks spawn on the table or on top of other blocks, with towers
capped at a fixed height. The initial orientations of the letters set the difficulty of the
task. In the \emph{easy} setting, all letters start readable and only pick and place is needed.
In the \emph{medium} setting, letters face the camera but may be turned left, right, or upside
down, so flips are needed. In the \emph{hard} setting, letters start at random orientations and
may be hidden, so the robot has to search for them with flips and rotations before it can stack
them. Letters whose glyphs are symmetric, such as O and X, can be readable in more than one
orientation, and the generator writes their goals as disjunctions over these orientations.

Each generator also has disjoint training and validation pools of blocks. For stacking, the
training pool contains 20 letters (C D E F G H J K L M N P Q S U V W X Y Z), three digits
(1, 3, 5), and four colors (red, blue, green, white), and the validation pool contains the
remaining six letters (A R O B T I), two digits (2, 4), and four other colors (yellow, pink,
gray, purple). A model trained on the training pool can therefore be evaluated on blocks it has
never seen (Sec.~\ref{sec:s2}). Other held-out conditions, such as a region of the workspace or a
stack height, are set in the same way (Sec.~\ref{sec:s1}).

\section{Block Faces}
\label{app:assets}

\begin{figure}[h]
  \centering
  \includegraphics[width=0.55\linewidth]{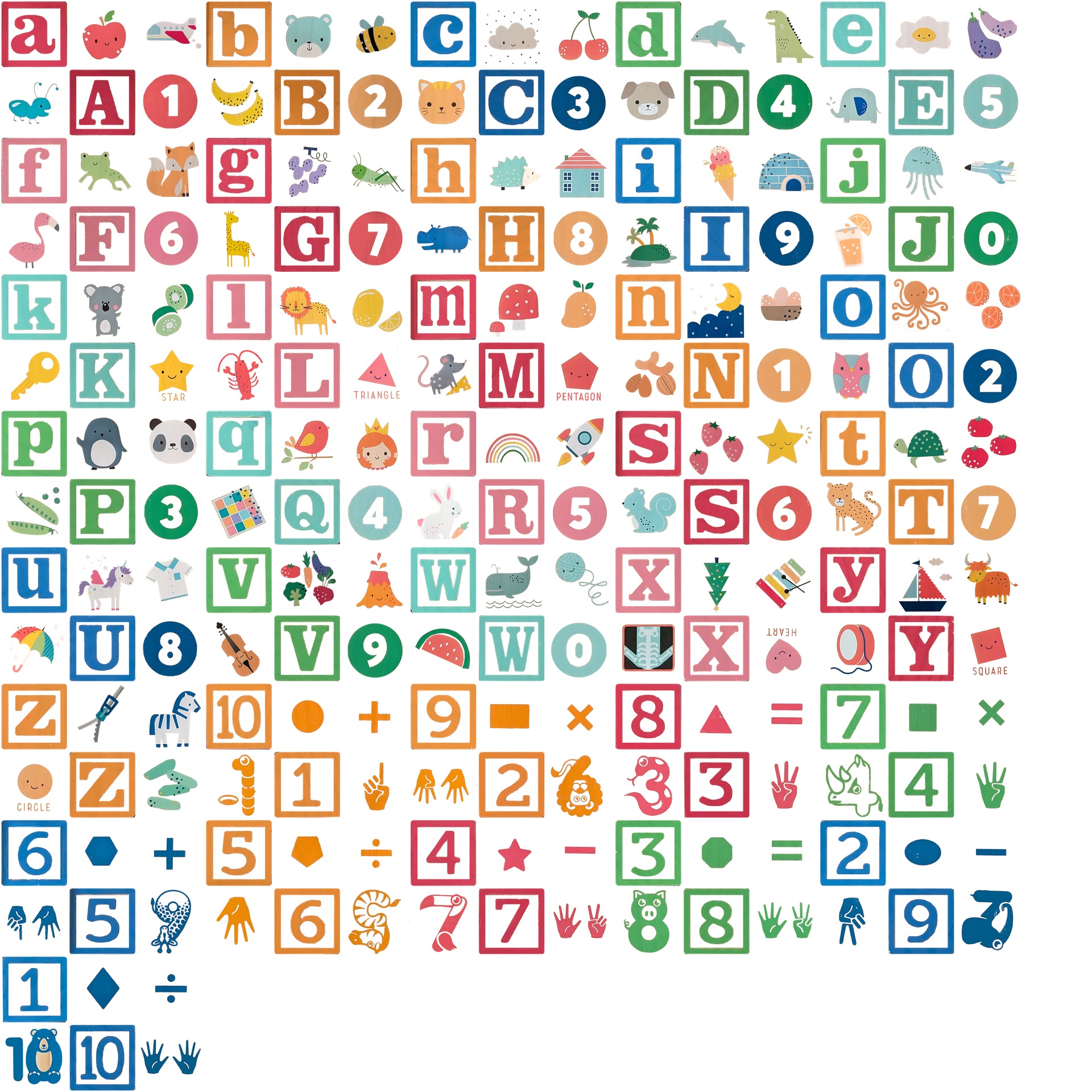}
  \caption{All faces of the glyph blocks. Each group of two rows and three columns with the same
  color belongs to one block.}
  \label{fig:atlas}
\end{figure}

\tb includes 36 glyph blocks, one for each letter of the English alphabet and one for each number
from 1 to 10. The standard blocks are 4\,cm cubes with a wood-grain texture under painted
decals. The front and back faces carry the embossed uppercase and lowercase character. The other
four faces carry illustrations. Letter faces are square tiles with a colored frame around a
slab-serif character in the same color. Number blocks use the same framed numerals, and their
side faces show math symbols, solid shapes, hand gestures that count, and creatures shaped like
the numeral. The palette rotates across blocks (red, orange, blue, green, teal, and pink), and the
frame color of each block matches the tint of its illustrations. Fig.~\ref{fig:atlas} shows all
faces.

\paragraph{Side faces of the letter blocks.}
 
Each letter block carries three images starting with its letter, plus a
fourth tile that is a number or a shape. Entries for P--Z are inferred from
the initial letter.
 
\begin{multicols}{3}
\small
\begin{itemize}
  \item[\textbf{a}] apple, airplane, ant
  \item[\textbf{b}] bear, bee, banana
  \item[\textbf{c}] cloud, cherries, cat
  \item[\textbf{d}] dolphin, dinosaur, dog
  \item[\textbf{e}] egg, eggplant, elephant
  \item[\textbf{f}] frog, fox, flamingo
  \item[\textbf{g}] grapes, grasshopper, giraffe
  \item[\textbf{h}] hedgehog, house, hippo
  \item[\textbf{i}] ice cream, igloo, island
  \item[\textbf{j}] jellyfish, jet, juice
  \item[\textbf{k}] koala, kiwi, key
  \item[\textbf{l}] lion, lemon, lobster
  \item[\textbf{m}] mushroom, mango, mouse
  \item[\textbf{n}] night sky, nest, nuts
  \item[\textbf{o}] octopus, orange, owl
  \item[\textbf{p}] penguin, panda, peas
  \item[\textbf{q}] quail, queen, quilt
  \item[\textbf{r}] rabbit, rainbow, rocket
  \item[\textbf{s}] strawberries, star, squirrel
  \item[\textbf{t}] turtle, tomatoes, tiger
  \item[\textbf{u}] unicorn, umbrella, uniform
  \item[\textbf{v}] vegetables, volcano, violin
  \item[\textbf{w}] whale, watermelon, wool
  \item[\textbf{x}] X-ray, Christmas tree, xylophone
  \item[\textbf{y}] yak, yo-yo, yacht
  \item[\textbf{z}] zebra, zipper, zucchini
\end{itemize}
\end{multicols}

\section{PDDL Domain}
\label{app:domain}

Every \tb dataset stores the PDDL domain and the PDDL problems it was generated from. The domain
has one action for each skill or short sequence of skills that the planner reasons about. Each of
the four \texttt{pnp\_*} actions is a pick followed by a place, from the table or a block onto the
table or a block. Pick and place keep the orientation of the block, so every
\texttt{ori\_pnp\_reachable} fact relates an orientation to itself. \texttt{reorient} is a flip
and \texttt{rotate} is a $90^\circ$ rotation, and both follow the orientation graph of
Sec.~\ref{sec:predicates}. \texttt{push\_align\_}$s$ pushes a block flush against side $s$ of
another block. \texttt{move\_to\_side} picks a block and places it at the side of the table, out of
the way of other skills, and \texttt{move\_to\_center} brings it back. \texttt{move\_to} only
records which block the gripper is at, and \texttt{init} adds the static orientation facts at the
start of every plan. The data generator executes neither of these two actions.

Several predicates do not appear in the problem files. The data generator computes them from the
simulated scene before it calls the planner. \texttt{pick\_obstructs}, \texttt{reorient\_obstructs}
and \texttt{rotate\_obstructs} mark neighbors that block a skill, \texttt{cant\_flip} and
\texttt{cant\_rotate} mark blocks whose flip landing spot or rotation pose is out of reach or out of
the view of the front camera, and \texttt{in\_push\_path} and \texttt{cant\_push\_align} do the same
for the pushes of push-align goals. Moving a block deletes the obstruction facts it is part of, so
the planner moves obstructing blocks out of the way first, even though these moves achieve no goal
condition.

The listing below omits comments and two older push actions that the data generator does not
execute. It shortens the static facts of \texttt{init} and three
of the four push-align actions, which differ from \texttt{push\_align\_front} only in the side. The
listing ends with a stack-3 problem written by the stack-3 generator
(Table~\ref{tab:task-generators}) in the hard setting, where blocks start at random orientations.
We show a scene with five blocks for brevity. The goal tower is P, V and C from the bottom, and
every block in it must end readable. C, P and V read the same in lower case, so either face counts.
The 3 starts on top of the C, so the planner first has to move it.

\begin{multicols}{2}
\scriptsize
\begin{verbatim}
(define (domain blocks-tamp)
  (:requirements :strips :typing :adl :conditional-effects
      :quantified-preconditions)
  (:types
    block_r_e block_o_b block_t_g - block
    block_letter block_digit - block
    block_red block_blue block_green block_yellow
    block_purple block_orange block_brown block_gray
    block_black block_white block_cyan block_pink
    block_teal - block
    table
    gripper
    conf
    pose
    traj
    dir
    rot_dir flip_dir - dir
    align
    ori
    face
  )
  (:predicates
    (holding ?g - gripper ?b - block)
    (clear ?b - block)
    (handempty ?g - gripper)
    (on_table ?b - block ?t - table)
    (on ?b1 - block ?b2 - block)
    (on_right ?b1 - block ?b2 - block)
    (ori_of ?b - block ?o - ori)
    (on_table_side ?b - block ?t - table)
    (place_obstructs ?b1 - block ?b2 - block)
    (up_face ?o - ori ?u - face)
    (front_face ?o - ori ?f - face)
    (top_align ?o - ori ?a - align)
    (yaw_next ?d - rot_dir ?o - ori ?o2 - ori)
    (flip_next ?d - flip_dir ?o - ori ?o2 - ori)
    (ori_pnp_reachable ?o - ori ?o2 - ori)
    (pick_obstructs ?b1 - block ?b2 - block)
    (reorient_obstructs ?b1 - block ?b2 - block
        ?d - flip_dir)
    (rotate_obstructs ?b1 - block ?b2 - block ?d - rot_dir)
    (initialized)
    (on_front ?b1 - block ?b2 - block)
    (on_back ?b1 - block ?b2 - block)
    (on_left ?b1 - block ?b2 - block)
    (next_to ?b1 - block ?b2 - block)
    (cant_flip ?b - block ?d - flip_dir)
    (cant_rotate ?b - block)
    (push_obstructs ?b1 - block ?b2 - block)
    (in_push_path ?bx - block)
    (cant_push_align ?b1 - block ?b2 - block ?s - align)
    (gripper_at_init)
    (at ?g - gripper ?b - block)
  )
  (:constants
      o1 o2 o3 o4 o5 o6 o7 o8 o9 o10 o11 o12 o13 o14 o15 o16
          o17 o18 o19 o20 o21 o22 o23 o24 - ori
      forward backward left_flip right_flip - flip_dir
      cw ccw - rot_dir
      front back left right - align
      one two three four five six - face
  )
  
  (:action init
    :parameters ( )
    :precondition (and
      (not (initialized))
    )
    :effect (and
      (initialized)
      (up_face o1 one) (front_face o1 three)
          (top_align o1 front)
      (up_face o2 one) (front_face o2 five)
          (top_align o2 left)
      (up_face o3 one) (front_face o3 four)
          (top_align o3 back)
      (up_face o4 one) (front_face o4 six)
          (top_align o4 right)
      ; ... the same for o5 to o24
      (yaw_next cw o1 o2)
      (yaw_next cw o2 o3)
      (yaw_next cw o3 o4)
      (yaw_next cw o4 o1)
      ; ... 48 yaw_next facts (cw and ccw)
      (ori_pnp_reachable o1 o1)
      (ori_pnp_reachable o2 o2)
      ; ... (ori_pnp_reachable o o) for every o
      (flip_next forward o1 o5)
      (flip_next forward o2 o17)
      (flip_next forward o3 o15)
      (flip_next forward o4 o23)
      ; ... 96 flip_next facts (4 directions)
    )
  )
  
  (:action pnp_table_table
    :parameters (?g - gripper ?b1 - block ?t - table
        ?o - ori ?o2 - ori)
    :precondition (and
      (initialized)
      (at ?g ?b1)
      (handempty ?g)
      (clear ?b1)
      (on_table ?b1 ?t)
      (forall (?b2 - block) (not (pick_obstructs ?b2 ?b1)))
      (forall (?b2 - block) (not (place_obstructs ?b2 ?b1)))
      (ori_of ?b1 ?o)
      (ori_pnp_reachable ?o ?o2)
      (forall (?ba - block) (not (on_right ?b1 ?ba)))
      (forall (?ba - block) (not (on_left ?b1 ?ba)))
      (forall (?ba - block) (not (next_to ?b1 ?ba)))
      (forall (?ba - block) (not (on_front ?b1 ?ba)))
      (forall (?ba - block) (not (on_back ?b1 ?ba)))
    )
    :effect(and
      (not (in_push_path ?b1))
      (clear ?b1)
      (forall (?b5 - block ?d1 - flip_dir) (not
          (reorient_obstructs ?b5 ?b1 ?d1)))
      (forall (?b6 - block ?d2 - rot_dir) (not
          (rotate_obstructs ?b6 ?b1 ?d2)))
      (forall (?d2 - flip_dir) (not (cant_flip ?b1 ?d2)))
      (not (cant_rotate ?b1))
      (not (ori_of ?b1 ?o))
      (ori_of ?b1 ?o2)
    )
  )
  
  (:action pnp_block_table
    :parameters (?g - gripper ?b1 - block ?b2 - block
        ?t - table ?o - ori ?o2 - ori)
    :precondition (and
      (initialized)
      (at ?g ?b1)
      (on ?b1 ?b2)
      (handempty ?g)
      (clear ?b1)
      (forall (?b3 - block) (not (pick_obstructs ?b3 ?b1)))
      (forall (?b3 - block) (not (place_obstructs ?b3 ?b1)))
      (ori_of ?b1 ?o)
      (ori_pnp_reachable ?o ?o2)
    )
    :effect(and
      (not (in_push_path ?b1))
      (on_table ?b1 ?t)
      (handempty ?g)
      (clear ?b1)
      (not (handempty ?g))
      (clear ?b2)
      (not (on ?b1 ?b2))
      (forall (?b5 - block ?d1 - flip_dir) (not
          (reorient_obstructs ?b5 ?b1 ?d1)))
      (forall (?b6 - block ?d2 - rot_dir) (not
          (rotate_obstructs ?b6 ?b1 ?d2)))
      (forall (?d2 - flip_dir) (not (cant_flip ?b1 ?d2)))
      (not (ori_of ?b1 ?o))
      (ori_of ?b1 ?o2)
    )
  )
  
  (:action move_to_side
    :parameters (?g - gripper ?b - block ?t - table)
    :precondition (and
      (initialized)
      (at ?g ?b)
      (handempty ?g)
      (clear ?b)
      (on_table ?b ?t)
      (forall (?b2 - block) (not (pick_obstructs ?b2 ?b)))
      (forall (?b2 - block) (not (place_obstructs ?b2 ?b)))
      (forall (?ba - block) (not (on_right ?b ?ba)))
      (forall (?ba - block) (not (on_left ?b ?ba)))
      (forall (?ba - block) (not (next_to ?b ?ba)))
      (forall (?ba - block) (not (on_front ?b ?ba)))
      (forall (?ba - block) (not (on_back ?b ?ba)))
    )
    :effect (and
      (not (in_push_path ?b))
      (on_table_side ?b ?t)
      (forall (?b3 - block) (not (pick_obstructs ?b ?b3)))
      (forall (?b3 - block ?d - flip_dir) (not
          (reorient_obstructs ?b ?b3 ?d)))
      (forall (?b3 - block ?d - rot_dir) (not
          (rotate_obstructs ?b ?b3 ?d)))
      (forall (?b3 - block) (not (place_obstructs ?b ?b3)))
    )
  )
  
  (:action move_to
    :parameters (?g - gripper ?b1 - block ?b2 - block)
    :precondition (and
      (initialized)
      (or (at ?g ?b1) (gripper_at_init))
    )
    :effect(and
      (not (gripper_at_init))
      (not (at ?g ?b1))
      (at ?g ?b2)
    )
  )
  
  (:action move_to_center
    :parameters (?g - gripper ?b - block ?t - table)
    :precondition (and
      (initialized)
      (handempty ?g)
      (at ?g ?b)
      (clear ?b)
      (on_table_side ?b ?t)
      (forall (?b2 - block) (not (pick_obstructs ?b2 ?b)))
      (forall (?b2 - block) (not (place_obstructs ?b2 ?b)))
      (forall (?ba - block) (not (on_right ?b ?ba)))
      (forall (?ba - block) (not (on_left ?b ?ba)))
      (forall (?ba - block) (not (next_to ?b ?ba)))
      (forall (?ba - block) (not (on_front ?b ?ba)))
      (forall (?ba - block) (not (on_back ?b ?ba)))
    )
    :effect (and
      (not (on_table_side ?b ?t))
      (forall (?d - flip_dir) (not (cant_flip ?b ?d)))
      (not (cant_rotate ?b))
    )
  )
  
  (:action pnp_table_block
    :parameters (?g - gripper ?b1 - block ?b2 - block
        ?t - table ?o - ori ?o2 - ori)
    :precondition (and
      (initialized)
      (handempty ?g)
      (at ?g ?b1)
      (clear ?b1)
      (on_table ?b1 ?t)
      (clear ?b2)
      (not (= ?b1 ?b2))
      (forall (?b3 - block) (not (pick_obstructs ?b3 ?b1)))
      (forall (?b3 - block) (not (place_obstructs ?b3 ?b1)))
      (ori_of ?b1 ?o)
      (ori_pnp_reachable ?o ?o2)
      (forall (?ba - block) (not (on_right ?b1 ?ba)))
      (forall (?ba - block) (not (on_left ?b1 ?ba)))
      (forall (?ba - block) (not (next_to ?b1 ?ba)))
      (forall (?ba - block) (not (on_front ?b1 ?ba)))
      (forall (?ba - block) (not (on_back ?b1 ?ba)))
    )
    :effect (and
      (not (in_push_path ?b1))
      (not (on_table ?b1 ?t))
      (on ?b1 ?b2)
      (not (clear ?b2))
      (forall (?b5 - block ?d1 - flip_dir) (not
          (reorient_obstructs ?b5 ?b1 ?d1)))
      (forall (?b6 - block ?d2 - rot_dir) (not
          (rotate_obstructs ?b6 ?b1 ?d2)))
      (forall (?d2 - flip_dir) (not (cant_flip ?b1 ?d2)))
      (not (ori_of ?b1 ?o))
      (ori_of ?b1 ?o2)
    )
  )
  
  (:action pnp_block_block
    :parameters (?g - gripper ?b1 - block ?b2 - block
        ?b3 - block ?o - ori ?o2 - ori)
    :precondition (and
      (initialized)
      (at ?g ?b1)
      (on ?b1 ?b2)
      (handempty ?g)
      (clear ?b1)
      (clear ?b3)
      (forall (?b4 - block) (not (pick_obstructs ?b4 ?b1)))
      (not (= ?b1 ?b2))
      (not (= ?b1 ?b3))
      (ori_of ?b1 ?o)
      (ori_pnp_reachable ?o ?o2)
    )
    :effect (and
      (not (in_push_path ?b1))
      (not (on ?b1 ?b2))
      (clear ?b2)
      (on ?b1 ?b3)
      (not (clear ?b3))
      (forall (?b4 - block) (not (pick_obstructs ?b1 ?b4)))
      (forall (?b4 - block ?d1 - flip_dir) (not
          (reorient_obstructs ?b1 ?b4 ?d1)))
      (forall (?b4 - block ?d2 - rot_dir) (not
          (rotate_obstructs ?b1 ?b4 ?d2)))
      (forall (?d2 - flip_dir) (not (cant_flip ?b1 ?d2)))
      (not (ori_of ?b1 ?o))
      (ori_of ?b1 ?o2)
    )
  )
  
  (:action push_align_front
    :parameters (?g - gripper ?b1 - block ?b2 - block
        ?t - table)
    :precondition (and
      (initialized)
      (at ?g ?b1)
      (handempty ?g)
      (not (= ?b1 ?b2))
      (on_table ?b1 ?t)
      (on_table ?b2 ?t)
      (clear ?b1)
      (not (cant_push_align ?b1 ?b2 front))
      (forall (?bx - block) (not (in_push_path ?bx)))
      (forall (?bx - block)
        (and (not (on_left ?bx ?b1))
             (not (on_right ?bx ?b1))
             (not (on_front ?bx ?b1))
             (not (on_back ?bx ?b1))))
    )
    :effect (and
      (on_front ?b1 ?b2)
      (next_to ?b1 ?b2)
      (forall (?d - flip_dir) (cant_flip ?b2 ?d))
      (cant_rotate ?b2)
    )
  )
  ; push_align_back, push_align_left and push_align_right
  ; are push_align_front with front replaced by the side

  
  (:action rotate
    :parameters (?g - gripper ?b - block ?d - rot_dir
        ?o - ori ?o2 - ori ?table - table)
    :precondition (and
      (initialized)
      (at ?g ?b)
      (handempty ?g)
      (on_table ?b ?table)
      (clear ?b)
      (ori_of ?b ?o)
      (yaw_next ?d ?o ?o2)
      (not (cant_rotate ?b))
      (not (on_table_side ?b ?table))
      (forall (?b2 - block) (not
          (rotate_obstructs ?b2 ?b ?d)))
      (forall (?ba - block) (not (on_right ?b ?ba)))
      (forall (?ba - block) (not (on_left ?b ?ba)))
      (forall (?ba - block) (not (next_to ?b ?ba)))
      (forall (?ba - block) (not (on_front ?b ?ba)))
      (forall (?ba - block) (not (on_back ?b ?ba)))
      (forall (?ba - block) (not (on_right ?ba ?b)))
      (forall (?ba - block) (not (on_left ?ba ?b)))
      (forall (?ba - block) (not (next_to ?ba ?b)))
      (forall (?ba - block) (not (on_front ?ba ?b)))
      (forall (?ba - block) (not (on_back ?ba ?b)))
    )
    :effect (and
      (not (ori_of ?b ?o))
      (ori_of ?b ?o2)
    )
  )
  
  (:action reorient
    :parameters (?g - gripper ?b - block ?d - flip_dir
        ?o - ori ?o2 - ori ?table - table)
    :precondition (and
      (initialized)
      (handempty ?g)
      (at ?g ?b)
      (on_table ?b ?table)
      (not (on_table_side ?b ?table))
      (ori_of ?b ?o)
      (flip_next ?d ?o ?o2)
      (clear ?b)
      (forall (?b2 - block) (not
          (reorient_obstructs ?b2 ?b ?d)))
      (not (cant_flip ?b ?d))
      (forall (?ba - block) (not (on_right ?b ?ba)))
      (forall (?ba - block) (not (on_left ?b ?ba)))
      (forall (?ba - block) (not (next_to ?b ?ba)))
      (forall (?ba - block) (not (on_front ?b ?ba)))
      (forall (?ba - block) (not (on_back ?b ?ba)))
      (forall (?ba - block) (not (on_right ?ba ?b)))
      (forall (?ba - block) (not (on_left ?ba ?b)))
      (forall (?ba - block) (not (next_to ?ba ?b)))
      (forall (?ba - block) (not (on_front ?ba ?b)))
      (forall (?ba - block) (not (on_back ?ba ?b)))
    )
    :effect (and
      (not (ori_of ?b ?o))
      (ori_of ?b ?o2)
    )
  )
)

(define (problem declarative_5_20261215_103626_758790_8863)
  (:domain blocks-tamp)
  (:objects
  block_3 - block_digit
  block_c block_p block_v block_e - block_letter
  workspace_table - table
  robot - gripper    )
  (:init
      (on block_3 block_c)
      (on_table block_c workspace_table)
      (on_table block_p workspace_table)
      (on block_v block_p)
      (on_table block_e workspace_table)
      (clear block_3)
      (clear block_v)
      (clear block_e)
      (ori_of block_3 o10)
      (ori_of block_c o1)
      (ori_of block_p o9)
      (ori_of block_v o16)
      (ori_of block_e o20)
      (handempty robot)
      (gripper_at_init)
  )
  (:goal (and
      (on_table block_p workspace_table)
      (on block_v block_p)
      (on block_c block_v)
      (clear block_c)
      (or (ori_of block_p o2) (ori_of block_p o4))
      (or (ori_of block_v o2) (ori_of block_v o4))
      (or (ori_of block_c o2) (ori_of block_c o4))
  ))

  ;block_size_range = [0.03, 0.05]
  ;table_height_range = [-0.05, 0.05]
  ;friction_range = [0.5, 0.5]
)
\end{verbatim}
\end{multicols}

\section{Skill Details}
\label{app:skills}

This appendix describes how the skills of Sec.~\ref{sec:skills} are implemented.

\subsection{Motion-planned and scripted skills}
\label{sec:mp-skills}

\begin{table}[t]
\centering\small
\setlength{\tabcolsep}{4pt}
\caption{State observation space. Object and goal poses are relative to the TCP frame. The policy input stacks the last 15 observations.}
\label{tab:obs_act}
\begin{tabularx}{\textwidth}{lcCCCC}
\toprule
Component & Dim & Flip & Rotate & Push & Align \\
\midrule
Arm joint positions (noisy, $\pm$0.01 rad) & 7 & \checkmark & \checkmark & \checkmark & \checkmark \\
Previous arm joint-target action          & 7 & \checkmark & \checkmark & \checkmark & \checkmark \\
Block position                            & 3 & \checkmark & \checkmark & \checkmark & \checkmark \\
Block orientation (quat / 6D)             & 4 / 6 & q & q & 6D & 6D \\
Block size                                & 3 & \checkmark & \checkmark & \checkmark & \checkmark \\
Reach (R) / position (P) / orientation (O) deficit & 1 each & R,\,O & R,\,O & R,\,P & R,\,P,\,O \\
Goal position                             & 3 & \checkmark & \checkmark & \checkmark & \checkmark \\
Goal orientation (quat / 6D)              & 4 / 6 & q & q & 6D & 6D \\
Goal axis-angle error                     & 3 & -- & -- & \checkmark & \checkmark \\
Distractors (5$\times$: pos, 6D, $\Delta$pos, $\Delta$rot) & 75 & -- & -- & \checkmark & -- \\
Obs.\ dim per frame                       &    & 33 & 33 & 115 & 41 \\
History length (frames)                   &    & 15 & 15 & 15 & 15 \\
\bottomrule
\end{tabularx}
\end{table}

The heads and tails of all skills, and the transport motions of pick and place, are planned with
cuRobo~\citep{sundaralingam2023curobo}. The collision world of each environment consists of the
table and one cuboid per block, built from the poses and sizes in the simulator, and a held
block is attached to the gripper as a set of collision spheres. Short vertical motions close to a
block, such as the final approach or a lift, are computed with inverse kinematics along a straight
line. All motions are computed while the episode runs, from the current state of the scene. As a
result, each skill adapts to small deviations left by the skill before it, instead of replaying
a fixed trajectory.

\emph{Pick and place.} Pick grasps a block from above. It chooses the yaw of the gripper so
that its fingers stay clear of neighboring blocks, and it sets the grasp depth from the size of
the block, so that the gripper pads do not reach the block underneath when the block is part of a
tower. It then lifts the block by 5\,cm. Place carries the held block to a point above its
destination, lowers it until it almost touches the surface below, opens the gripper, and moves
back up. The destination is either the top of another block or a free spot on the table. Free
spots are ranked so that a relocated block does not obstruct later skills in the plan
(Sec.~\ref{sec:planning}).

\emph{Scripted rotate.} Rotate turns a block by $90^\circ$ around its vertical axis. The robot
grasps the block, lifts it slightly, turns its wrist, sets the block back down, and releases it.
If a block starts noticeably askew, the skill first straightens it, so that every rotated block
ends up aligned with the table. The robot waits for its wrist to finish turning before it lets go,
so that blocks do not stop short of the intended angle.

\emph{Scripted flip.} Flip tips a block onto one of its four neighboring faces without grasping
it. With the gripper closed, the robot presses down on the top edge of the block and pulls it in
the direction of the flip until the block tips over. The pressure the flip needs and the ability
of the arm to follow the pulling motion depend on the size, friction, and position of the block.
The skill therefore scales its press depth with the stiffness of the controller and the friction
of the block, generates several variants of the motion, and executes the one that the arm can
follow most smoothly.

\emph{Control.} All skills command joint position targets to a joint-space PD controller at
25\,Hz. Motion-planned segments fold the inverse dynamics of the planned trajectory into the
target,
\begin{equation}
  q_{\mathrm{cmd}} = q_{\mathrm{des}} + K_p^{-1}\big(M(q)\,\ddot{q}_{\mathrm{des}} +
  K_d\,\dot{q}_{\mathrm{des}}\big),
\end{equation}
where $q_{\mathrm{des}}$ is the planned configuration, $M(q)$ is the mass matrix, and $K_p$ and
$K_d$ are the controller gains. Gravity is compensated by the controller. The recorded action is
the commanded target $q_{\mathrm{cmd}}$, so a learned policy that imitates the recorded actions
outputs the same kind of target and reproduces the same motion under the same controller. The
gains are listed in Appendix~\ref{app:sim2real}.

\subsection{Reinforcement-learned skills}
\label{sec:rl-skills}

Non-prehensile skills are hard to script, because their outcome depends on contact between the
gripper, the block, the table, and nearby blocks. \tb therefore also learns skills with RL. We
formulate each skill as a Markov decision process
$(\mathcal{S}, \mathcal{A}, r, \mathcal{P}, \gamma)$, where $\mathcal{S}$ and $\mathcal{A}$ are
the state and action spaces, $r(s, a)$ is the reward function, $\mathcal{P}(s' \mid s, a)$ is the
transition dynamics given by the simulator, and $\gamma \in [0, 1)$ is the discount factor. We
train each policy with a variant of Soft Actor-Critic (SAC)~\citep{haarnoja2018sac, flashsac} tuned for 
gpu-accelerated high-throughput simulation and block manipulation, which maximizes the
expected discounted return augmented with an entropy bonus
$\alpha\,\mathcal{H}(\pi(\cdot \mid s_t))$.
The actor and critic networks are implemented with ReZero~\citep{rezero} MLPs, which enable RL
to scale network depth and capacity without affecting training stability. 

\emph{Observations and actions.} Policies observe privileged, low-dimensional state from the
simulator: the joint positions and velocities of the robot, the pose of the end effector, the
pose of the target block and its goal, and the poses of nearby blocks. Orientations are given in
either a continuous 6D representation or a 4D quaternion representation. The action is a change of the joint
position targets of the seven arm joints, and the gripper is held at a fixed command during the
interaction. Each episode lasts 150 steps at 25\,Hz (200 steps for flip). Table~\ref{tab:obs_act} lists the per-skill observation components.

\emph{Rewards.} The rewards follow the same structure for all skills. Dense terms reward the
rate at which the end effector approaches the block and the rate at which the block approaches
its goal position and orientation, and finer terms reward the final precision once the block is
close to its goal. Regularization terms penalize joint torques, action magnitude and rate,
joint velocity and acceleration, and abrupt motions of the end effector. For push and align,
penalty terms discourage moving any block other than the target by more than 3\,cm or
0.5\,rad. Table~\ref{tab:reward} lists the terms and their weights.

\begin{table}[t]
\centering\small
\setlength{\tabcolsep}{4pt}
\caption{Reward terms and weights. 
Each group is a weighted average of its terms. 
The groups are weighted together to produce the final reward. 
$^\dagger$Weight used when the block starts already oriented.}
\label{tab:reward}
\begin{tabular}{llcccc}
\toprule
Group & Term & Flip & Rotate & Push & Align \\
\midrule
\multirow{7}{*}{\makecell[l]{Task\\($c_\text{task}{=}2$)}}
 & Reach progress rate        & 1 & 1 & 1 & 1 \\
 & Orientation progress rate  & 2 (0.2$^\dagger$) & 1 & -- & 1 \\
 & Orientation fine           & 1 & 1 & -- & 1 \\
 & Orientation inner          & 2 & 2 & -- & 2 \\
 & Position progress rate     & 0.25 (3.0$^\dagger$) & 1 & 1 & 1 \\
 & Position fine              & -- & -- & 1 & 1 \\
 & Position inner             & 0.5 & 0.5 & 2 & 2 \\
\midrule
\multirow{4}{*}{\makecell[l]{Regularization\\($c_\text{reg}{=}1.5$)}}
 & \makecell[l]{Torque, action mag., action rate, joint tracking,\\joint vel., joint acc., TCP smoothness} & \multicolumn{4}{c}{1 each} \\
 & TCP speed                  & \multicolumn{4}{c}{1.5} \\
 & Max TCP speed (episode)    & 1.5 & 1.5 & 1.5 & 0 \\
\midrule
\makecell[l]{Distractor ($c_\text{dist}{=}0.5$)} & Position / orientation preserved & -- & -- & 1 / 1 & -- \\
\midrule
\multirow{2}{*}{\makecell[l]{Success\\($c_\text{succ}{=}4$)}}
 & Entry / exit               & \multicolumn{4}{c}{$+1$ / $-1.2$} \\
 & Hold (per step, inner 50\%)& 0.1 & 0.03 & 0.03 & 0.03 \\
\midrule
\multicolumn{2}{l}{Success threshold: position (cm) / orientation (rad)} & 3 / 0.1 & 3 / 0.05 & 3 / 1.5 & 1 / 0.2 \\
\bottomrule
\end{tabular}
\end{table}

\begin{figure*}[t]
  \centering
  \includegraphics[width=\textwidth]{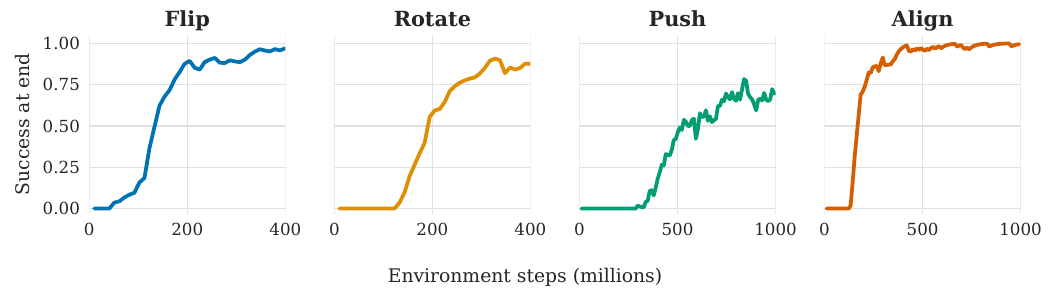}
  \caption{Per-skill training curves. Success at end on evaluation episodes
  (16 environments, evaluated every 10.24M steps) versus environment steps.}
  \label{fig:skill-curves}
\end{figure*}

\emph{Training.} Each skill is trained in 4,096 parallel environments with randomized block
sizes and distractor blocks around the target (SAC with
learning rates $3\cdot 10^{-4}$, entropy coefficient $0.01$, batch size 8,192). 
The flip policy is trained to take over from a moving arm, so the head motion
plan can hand over to the policy without stopping above the block. Table~\ref{tab:sac} lists the full hyperparameters, and Fig.~\ref{fig:skill-curves} shows the resulting training curves.
Push-align combines two policies. A push policy moves block $a$ to a staging
point 9\,cm away from its goal, detouring around block $b$ when $b$ lies between them. The push
policy is trained with distractor blocks, 20\% of which are spawned near the push path. The
robot then lifts the gripper, approaches the block again from the staging point, and an align
policy pushes $a$ flush against the requested side of $b$ and turns it to the edge of $b$. If
another block lies in the path of the push, the planner moves it aside first
(Sec.~\ref{sec:planning}).
We find that flip, rotate and align skills are easier to train to high success rates, whereas push struggles as the policy needs to navigate pushing the target block while avoiding collisions with other blocks in the workspace.

\begin{table}[t]
\centering\small
\caption{SAC hyperparameters. All skills share these values except where noted.}
\label{tab:sac}
\begin{tabular}{ll}
\toprule
Hyperparameter & Value \\
\midrule
Parallel environments & 4096 \\
Replay buffer size & $1.024\times10^8$ \\
Batch size & 8192 \\
Gradient steps per env step (all envs) & 16 \\
Learning starts & 131{,}072 steps \\
Discount $\gamma$ & 0.95 (Flip, Rotate), 0.98 (Push), 0.99 (Align) \\
Actor / critic / $\alpha$ learning rate & $3\times10^{-4}$ \\
Target smoothing $\tau$ & 0.005 \\
Policy / target update frequency & 2 / 2 \\
Entropy coefficient $\alpha$ & 0.01 initial, auto-tuned \\
Critic & 2 Q-networks (clipped double-Q), categorical: 101 atoms on $[-5,5]$ \\
Reward normalization & Running std.\ of discounted return \\
Bootstrapping & On truncation \\
Actor log-std range & $[-10, 2]$ \\
Exploration noise & FlashSAC zeta-repeated, $\mu{=}2$, max 16 steps \\
Actor network & ReZero MLP, 2 blocks $\times$ 128 \\
Critic network & ReZero MLP, 2 blocks $\times$ 256 \\
\bottomrule
\end{tabular}
\end{table}

\clearpage

\section{Data Generation Details}
\label{app:datagen}

This appendix gives the details of the data generator of Sec.~\ref{sec:datagen}.

\subsection{Planning details}
\label{app:planning}

\emph{Initial states.} For each PDDL problem, the data generator first samples concrete initial
states $x_0$ that satisfy the initial relations of the problem. A sampler places the blocks of the
problem, and any distractors, on the table or on other blocks at the requested orientations,
lets the scene settle, and keeps the state only if $\alpha(x_0)$ contains the initial relations
of the problem. Each initial state is sampled for one scene profile (Sec.~\ref{sec:assets}) and is
executed only in environments with that profile.

\emph{Derived facts.} Some constraints of the skills are geometric, and the planner cannot infer
them from the relations between blocks. E.g., a flip needs free space on the side toward which
the block tips, and its landing spot must remain reachable and visible. Before planning, the
data generator therefore computes a set of derived facts from the live scene of each environment:
\texttt{cant\_flip}$(b, d)$ when the landing spot of a flip of $b$ in direction $d$ would leave
the reachable or visible part of the table, \texttt{reorient\_obstructs}$(c, b, d)$ when block
$c$ lies in the band that the flip sweeps, \texttt{rotate\_obstructs}$(c, b, d)$ when block $c$ is
within 10\,cm of $b$ (13\,cm when $c$ sits on another block), \texttt{cant\_rotate}$(b)$ when
the pose above $b$ is out of reach, and, for push-align goals, \texttt{in\_push\_path}$(c)$ when
$c$ lies in the path of a push and \texttt{cant\_push\_align}$(a, b, s)$ when the goal or staging
point is out of reach. These facts appear in the preconditions of the corresponding actions. The
planner can therefore move an obstructing block out of the way before flipping its neighbor, or
choose a flip direction that has room, without discovering these constraints through failed
executions.

\emph{Symbolic planning.} The planner reasons over abstract states. Given $\langle x_0, G \rangle$,
it computes skills $\sigma_1, \ldots, \sigma_n$ such that, with the initial abstract state
$s_0 = \alpha(x_0)$ extended with the derived facts and the abstract state
$s_i = (s_{i-1} \setminus \mathit{del}_{\sigma_i}) \cup \mathit{add}_{\sigma_i}$ predicted after
the $i$-th skill, each $\mathit{pre}_{\sigma_i} \subseteq s_{i-1}$ and $s_n \models G$. We use the
FF planner~\citep{hoffmann2001ff}, which solves our problems in milliseconds to seconds. The planner runs once per
environment on a thread pool, while the environment settles after its reset, so the simulator
never waits for it.

\emph{Continuous parameters.} The abstract plan fixes which skills to run on which blocks, and
each skill samples its continuous parameters when it starts: grasp yaws, placement poses, flip
variants, and the heads and tails that connect skills. When a block has to be moved to the table
to clear the way for another skill, candidate spots are ranked so that the relocated block does
not obstruct the flips, rotations, and pushes that come later in the plan.

\emph{Execution, effect checks, and re-planning.} The data generator executes the plan one skill
at a time and checks the effect of each skill on the state $x_i$ it reached
(Sec.~\ref{sec:cip}). A failed skill is retried up to three times. If the retries of a skill run
out, the data generator recomputes $\alpha(x_i)$ and the derived facts from the live scene and
re-plans from there, up to two times per episode. The data generator also re-plans when a skill
moves a block that it was not supposed to touch by more than 2\,cm or $15^\circ$, since the rest
of the plan assumed the old pose of that block (up to three times per episode). An episode
succeeds iff $\alpha(x_T) \models G$ when its plan is complete. Algorithm~\ref{alg:datagen}
summarizes the procedure for one environment.

\begin{algorithm}[t]
\caption{Data generation for one environment}
\label{alg:datagen}
\begin{algorithmic}[1]
\Require task $\langle x_0, G \rangle$, domain $\langle \mathcal{V}, \mathcal{A} \rangle$, skills,
  retry budget $k = 3$, re-plan budget $m = 2$
\State reset the simulator to $x_0$; $x \gets x_0$
\State $\Pi \gets \textsc{FF}(\alpha(x) \cup \textsc{Derived}(x), G)$
\While{$\Pi$ is not empty}
  \State $\sigma \gets$ first skill of $\Pi$; snapshot the simulator
  \For{attempt $= 1, \ldots, k$}
    \State sample parameters of $\sigma$; execute head, $\pi_\sigma$, and tail; record frames
    \State $x \gets$ current state
    \If{$\mathit{add}_\sigma \subseteq \alpha(x)$ and $\mathit{del}_\sigma \cap \alpha(x) = \emptyset$}
      \textbf{break}
    \EndIf
    \State mark the recorded attempt as failed; restore the snapshot (flip and rotate: keep $x$)
  \EndFor
  \If{the effect of $\sigma$ holds and no other block was disturbed}
    \State remove $\sigma$ from $\Pi$
  \ElsIf{fewer than $m$ re-plans so far}
    \State $\Pi \gets \textsc{FF}(\alpha(x) \cup \textsc{Derived}(x), G)$
  \Else
    \State \Return failure
  \EndIf
\EndWhile
\State \Return success iff $\alpha(x) \models G$
\end{algorithmic}
\end{algorithm}

\subsection{Vectorized execution}
\label{app:engine}

The first version of the \tb data generator was a three-stage pipeline. It generated tasks and
initial states, computed a complete motion plan for every initial state with cuRobo in a separate
planning stage, and then executed the plans in Isaac Lab. This design spent most of its time in
the planning stage, and the precomputed plans could not adapt when a skill left a block in an
unexpected pose. The current data generator removes the planning stage. A single Isaac Lab
process simulates many environments in parallel, and each environment plans, executes, checks,
and re-plans on its own, as in Algorithm~\ref{alg:datagen}.

The engine advances all environments in lockstep. At every tick, it reads one joint target per
environment from a table of trajectory segments, writes all targets to the simulator, steps the
physics (four substeps at 100\,Hz per 25\,Hz tick), and records the frame. Most ticks only
read the next row of a segment. New segments are produced only at segment boundaries, where the
engine groups the environments that need the same skill phase and computes their inverse
kinematics and motion plans in one batched call to a pool of cuRobo solvers. Each environment
keeps its own collision world, stored as tensors of block poses and sizes that are written into
the solver for a whole batch at once. Motion plans are computed on a separate thread, and an
environment that waits for its plan holds its pose while the others keep running. RL skills run
as batched policies with one forward pass per policy per tick.

Generation runs as a stream. When an episode ends, its environment is reset to the next initial
state in the queue, so the simulator does not wait for the slowest episode. The engine runs up to
256 environments per GPU, and on a single GPU it generates robot experience about 24 times faster
than real time. E.g., on one RTX 5090 with 128 parallel environments, the
hardest three-block stacking setting (blocks start at random orientations) processes 512 initial
states in 26 minutes, and 382 of them (75\%) end in a successful demonstration. Each of these demonstrations contains about 100 seconds of robot motion.

\emph{Speed of motion.} The speed of free-space motions is a parameter of the data generator.
A faster motion profile plans time-optimal trajectories within the velocity, acceleration, and
jerk limits of the FR3 and retimes short straight-line motions with a smooth minimum-jerk
profile. On the three-block stacking task, it shortens episodes by a factor of about 2.1 for
pick and place and 1.8 for flips and rotations with at least the same success rate. Since the speed of the demonstrations is one of the variables that a trained
policy imitates, it can be studied like any other component of $\theta$.

\subsection{Recording}
\label{app:recording}

Episodes are recorded in the LeRobot format~\citep{cadene2026lerobot}. Each frame $t$ stores the observation $o_t$ (RGB and depth images from a front
and a wrist camera, and the joint state), the joint action $a_t$ (the commanded joint targets and
the gripper command), the poses of the end effector and of all blocks, the active skill
$\sigma_t$, and the pixel $p_t$ of its target block in both cameras. These labels supervise a
high-level model $(o_t, \ell) \mapsto (\sigma_t, p_t)$ for an instruction $\ell$ and a
low-level model $(o_t, \sigma_t, p_t) \mapsto a_t$ (Sec.~\ref{sec:training}). Failed attempts that
were retried are marked in the recording and removed before training, so the demonstrations show
each step being carried out successfully. Successful and failed episodes are stored separately.
Each dataset also stores its domain, its PDDL problems, and the configuration used to generate
it, so any episode can be traced back to its task and regenerated.

The recorder runs next to the simulator without blocking it. Frames are built on a separate
thread, images are passed to parallel encoder processes through shared memory, and each encoder
writes its own part of the dataset. The parts are stitched into one dataset when generation
ends. The same recorder is used during evaluation (Sec.~\ref{sec:eval}), so evaluation rollouts
are stored in the same format as the training data.

\subsection{Rendering}
\label{app:rendering}

Rendering is separate from simulation. Execution records the states of the robot and the blocks
at every frame, and a renderer replays these states with path tracing under the visual
randomization of Appendix~\ref{app:sim2real}: lighting, backgrounds, table materials, block
textures, and camera intrinsics and extrinsics. A dataset can therefore be rendered again with
new lighting, materials, or cameras without simulating or planning it again, at about 250
path-traced frames per second on one RTX 5090, i.e., about 10 times real time. The renderer
groups episodes of similar length into batches, so that the tiled renderer stays full until the
end of each batch. As in~\citep{shen2026embodiedswe}, this lets us render each generated
trajectory under many visual variations without re-planning it.

\subsection{Play data and data from policy failures}
\label{sec:play}

\emph{Play data.} Besides task-directed demonstrations, the same machinery generates play data,
i.e., long streams of robot activity that are not tied to a single task. Each environment starts
with a few blocks at random orientations, and instead of resetting after every task, the robot
keeps playing from wherever the previous plan left the scene. After the blocks come to rest, the
data generator reads the current abstract state off the simulator, chooses a new goal for it,
plans with the same planner, and executes the plan with the same skills. Each plan is recorded
as its own episode. Goals are chosen so that the skills are used about equally often: about one
third pick and place, one third flips (evenly over the four directions), and one third rotations
(evenly over both directions). To cover recovery behavior, some pick-and-place plans are cut off
while the block is still in the gripper, so that the next episode starts by setting down a block
that the robot is already holding. Because every episode starts where the previous one ended,
play data covers a wider range of block arrangements than freshly sampled scenes.

\emph{Learning from policy failures.} \tb also closes the loop between evaluation and data
generation with TAMPER (TAMP expert relabeling), a DAgger-style~\citep{ross2011dagger} procedure that uses the planner as the expert. When a trained
policy is evaluated, the evaluator saves the scene at the end of every episode that fails or runs
out of time, together with the goal of the episode. The data generator then plans from exactly
these scenes and records how to complete the original goal from them. The resulting data shows
the policy how to recover from the situations it actually gets itself into. This data is added to
the training set, and the policy is retrained and evaluated again.

\subsection{Datasets}
\label{sec:datasets}

Table~\ref{tab:dataset} in Sec.~\ref{sec:datagen} summarizes the \tb training dataset, and
Table~\ref{tab:dataset-groups} breaks it down by task. Every episode is a successful demonstration of its task,
and the dataset contains 38,120 distinct problems, none of which appears in more than one dataset.
Each episode contains several skill demonstrations, i.e., executions of a single skill, and the
dataset contains 4,528,081 of them. A single-skill episode contains 2.4 to 3.7 skill
demonstrations on average. In the long-horizon stacking data, the number grows with the
height of the stack and with the difficulty of the initial letter orientations.

\begin{table}[t]
  \centering
  \small
  \setlength{\tabcolsep}{4pt}
  \begin{tabular}{@{}llrr@{}}
    \toprule
    Task & Variant & Episodes & Skill demonstrations \\
    \midrule
    Pick and place & stack / unstack & 54,772 / 54,837 & 140,162 / 134,749 \\
    Flip & learned / scripted & 104,873 / 106,058 & 380,308 / 387,733 \\
    Rotate & learned / scripted & 100,587 / 106,056 & 248,314 / 264,511 \\
    Push-align & & 112,883 & 268,858 \\
    \midrule
    Long-horizon stacking & easy (median 2 / 3 / 4 skills) & 54,707 & 168,419 \\
    \quad (stack-2 / 3 / 4) & medium (median 4 / 6 / 9 skills) & 53,906 & 359,752 \\
     & hard (median 5 / 8 / 10 skills) & 112,211 & 894,922 \\
    \midrule
    Line up a word & easy / medium / hard & 53,133 / 52,341 / 102,143 & 111,150 / 369,465 / 799,738 \\
    \midrule
    Total & & 1,068,507 & 4,528,081 \\
    \bottomrule
  \end{tabular}
  \caption{Episodes and skill demonstrations per task in the \tb training dataset. Each episode
  is one successful demonstration of its task and contains several skill demonstrations, i.e.,
  executions of one skill. A pick-and-place counts as one skill demonstration. Single-skill data comes with a
  learned and a scripted implementation of flip and rotate. The long-horizon and line-word data
  use the easy, medium, and hard settings of the initial letter orientations
  (Sec.~\ref{sec:framework}). Medians are skill demonstrations per episode for
  stacks of 2, 3, and 4 blocks.}
  \label{tab:dataset-groups}
\end{table}

\section{Model Training Details}
\label{app:training}

This appendix describes the training details for the high-level models and the low-level models of Sec.~\ref{sec:training}. Fig.~\ref{fig:hier} shows how the two levels interact.

\subsection{High-level model}
\label{sec:hl-training}

We use \molmo~\citep{clark2026molmo2} as the high-level model. It receives the task instruction
(e.g., \emph{spell CAB}), the current front camera image, and optionally its previous
action. It outputs the next skill (pick, place, flip, rotate, or done), its direction where
applicable, and a point on the target block or location. 

\emph{Training Regime.} The training data contains one frame per skill segment of each demonstration, labeled with the skill of that segment and its target
point. We train 4 variants. The base variant predicts the next skill directly. The co-training
variant mixes in \molmo pre-training data into each batch with a sampling ration of 25\%. The reasoning variant first describes the current
abstract state and the remaining plan, which we obtain from the PDDL problem and the recorded
plan, and then predicts the next skill. Finally, the grounding variant points to the blocks to stack or all blocks before emitting the next action. Of these, the combination of the co-training plus reasoning variants performs the best and numbers are reported in Tab~\ref{tab:hier}.

\emph{Training setup.} We fine-tune all of \molmo (vision encoder, connector and LLM) for 6K steps
with a batch size of 256. Training starts from the final \molmo checkpoint, trained on up to 384
frames with sequence parallelism. 
The model sees only the front camera: frames are rendered at $640{\times}360$ and provided to the model.
We use AdamW with
initial learning rates of $10^{-6}$ for the LLM and $5{\times}10^{-7}$ for the vision encoder and
the connector, a 200-step warmup, and cosine decay to 10\% of the initial values. Robot data makes
up 75\% of each batch and \molmo's pointing and counting pre-training data the remaining 25\%.
Half of the robot examples are sampled at skill boundaries (within the first 10\% of a skill) and
half at arbitrary points during skill execution, so one model serves both the synchronous and the
asynchronous mode. Half of the examples are also conditioned on the previous skill command, so the
model works with or without it. We ablated with \molmo and Molmo2-8B and they performed about the same. We choose \molmo for its efficiency gains.

\subsection{Low-level models}
\label{sec:ll-training}

\emph{Skill conditioning.} Each low-level call is conditioned on the name of the skill and its
variant, encoded as text, and on the target point. The target point is rendered as a heat map
that is stacked with the RGB image of each camera (Fig.~\ref{fig:maniflow}). Besides the joint
actions, the low-level policy predicts a state for every step of its action chunk: executing
the skill, retracting after it, or done. The \emph{done} state is how the low-level policy
returns control to the high-level model. Note that policies used in low-level generalization study in Sec.~\ref{sec:s1} are not trained with heatmap conditioning.

\emph{Pausing and returning control.} Each step of the low-level model carries a state that we derive from the stages of the skill in the demonstration: \emph{executing} (1),
\emph{paused} (0), or \emph{done} ($-1$). The paused stage covers the end of a skill, after the
block has reached its goal, while the arm lets go of it. For place, it starts when the gripper
opens and lasts through the lift. For flip and rotate, it starts once the block has turned and
lasts while the gripper opens and the arm retracts. Pick has no paused stage, since it ends with
the block in the closed gripper. Done marks the last frame of each attempt, i.e., the end of the
grasp for pick, the end of the lift for place, and the end of the retraction for flip and rotate.
When an attempt ends inside a training chunk, the arm and gripper targets of the remaining steps
are held at the values of its last frame, and the state stays at done until the end of the chunk.
The model thus learns to stop and hold the arm instead of drifting into the next skill. The state
of the previous step is also an input to the model, but only as executing or paused, since done is
predicted and never fed back. At evaluation, a predicted state below $-0.5$ counts as done, and
any other prediction is fed back as the next input. An environment that predicts done skips the
rest of its chunk and holds its pose with joint-position targets until its next call of the
high-level model. In the synchronous mode, this call comes at the next chunk boundary. In the
asynchronous mode, which we use for Table~\ref{tab:hier}, the high-level model is called only at
the start of the episode and after each done, and after a place, flip, or rotate the arm first
returns to its home pose. Because control returns after every attempt, the high-level model sees
each outcome and decides whether to repeat the skill, e.g., after a failed grasp, or to move on.
The held steps count toward the time budget of the episode, so a low-level model that predicts
done without finishing its skill times out. For every episode, the evaluator reports how many
skills the low-level model ended and for how many steps it was paused.
Figure~\ref{fig:pausing}a shows the labels of one episode, and Fig.~\ref{fig:pausing}b shows when
the high-level model is called around these pauses in the synchronous and asynchronous modes.

\emph{ManiFlow.} ManiFlow~\citep{yan2025maniflow} is a VLA policy with a diffusion-transformer
(DiT) action head trained with consistency flow matching~\citep{song2023consistency}. We encode
the front and wrist RGB views at $224\times224$ into spatial patch tokens with a CLIP
ViT-B/16~\citep{radford2021clip}, and the instruction with a frozen
T5-small~\citep{raffel2020t5}. The proprioceptive state is fused with the flow-time embedding
into AdaLN-zero conditioning~\citep{peebles2023dit}. A 12-layer DiT-style transformer with 0.3B
parameters cross-attends to the visual and language tokens and denoises a chunk of 50 future
actions. 75\% of each batch uses the flow-matching loss and 25\% the consistency loss. RGB
augmentation consists of random crops (95\%), rotations of up to $\pm 5^\circ$, and color
jitter. We train with AdamW (learning rate $10^{-4}$, weight decay $10^{-3}$, 500 warm-up steps,
cosine schedule) with a batch size of 128 per GPU on 8 GPUs. At test time, we integrate with 12
steps and execute the first 25 actions of each chunk before predicting the next one. An RGB-D
variant adds a point map computed from depth for each camera. During training of RGB-D variants we use per-camera crops with exactly corrected intrinsics and add ${\pm}1\%$ intrinsics perturbation and 10\% depth dropout.

\emph{MolmoAct~2.} We fine-tune the released MolmoAct~2 model~\citep{fang2026molmoact2}. Its
backbone combines a SigLIP~2 vision encoder~\citep{tschannen2025siglip2} with a Qwen3-4B language
model~\citep{yang2025qwen3}. Input views are resized to $378\times378$. Proprioceptive states are
encoded into the prompt as discrete tokens, and actions are normalized to $[-1, 1]$ and
zero-padded to 32 dimensions. A flow-matching action expert cross-attends to the projected keys
and values of the language model at every layer and predicts a chunk of 50 actions, with 10
integration steps at inference and 25 executed actions per chunk. We follow the official
full fine-tuning and low-rank adaptation (LoRA)~\citep{hulora} recipe. 

\emph{$\pi_{0.5}$.} We fine-tune $\pi_{0.5}$~\citep{intelligence2025pi05} with openpi from the
released base checkpoint. $\pi_{0.5}$ uses a PaliGemma backbone~\citep{beyer2024paligemma} with a
SigLIP vision encoder and a Gemma 2B language model~\citep{gemma2024}. It reads the front and wrist
images at $224\times224$, the instruction tokens, and the discretized proprioceptive state. A
300M-parameter Gemma action expert attends to the outputs of the backbone and generates a chunk
of 50 actions with flow matching, with 10 integration steps at inference and 25 executed actions
per chunk. Actions are normalized to $[-1, 1]$ using their 1st and 99th percentiles. When we
train with LoRA, we add adapters to the attention projections and to the gated MLP of every
layer. 

All three models predict absolute joint targets by default, and Sec.~\ref{sec:s1} also trains
them with delta actions, i.e., joint targets relative to the current joint positions.

\subsection{Joint high and low $\pi_{0.5}$ }
\label{app:pi05}

We fine-tune $\pi_{0.5}$ from the released $\pi_{0.5}$ base checkpoint, which was pretrained on
real-robot data with subtask prediction. At each 50-step chunk it decodes the next skill as text
(e.g., ``flip left at 310, 195''), where the point is the target block's centre projected into
the front image, and then predicts 50 joint-position deltas, of which the first 25 are executed.
Table~\ref{tab:pi05diff} lists how it differs from the hierarchical system.

\begin{table}[h]
  \centering
  \small
  \setlength{\tabcolsep}{4pt}
  \begin{tabular}{lll}
    \toprule
    & \molmo + ManiFlow & $\pi_{0.5}$ \\
    \midrule
    \multicolumn{3}{l}{\emph{Architecture}} \\
    High level & \molmo, a separate VLM & $\pi_{0.5}$ decodes the skill as text \\
    Low level & ManiFlow (${\sim}0.3$B, CLIP encoder) & the same $\pi_{0.5}$ (${\sim}3.3$B) \\
    Initialization & pretrained \molmo; CLIP for ManiFlow & $\pi_{0.5}$ base checkpoint \\
    \midrule
    \multicolumn{3}{l}{\emph{Inputs}} \\
    High-level image & front, $640{\times}360$ & front + table crop, $224{\times}224$ \\
    Low-level images & front + gripper, $224{\times}224$ & front + gripper + table crop, $224{\times}224$ \\
    Robot state & 8-D vector & 8-D, discretized into the prompt \\
    \midrule
    \multicolumn{3}{l}{\emph{From high level to low level}} \\
    When the skill is chosen & at episode start and when the skill ends & every 25-step chunk \\
    Command & skill name + point as Gaussian heatmap & skill name + point as text, plus task \\
    Skill-done signal & yes & no \\
    \midrule
    \multicolumn{3}{l}{\emph{Output}} \\
    Actions & absolute joint targets & joint deltas \\
    Chunk & 50 predicted, 25 executed & 50 predicted, 25 executed \\
    \midrule
    \multicolumn{3}{l}{\emph{Training}} \\
    Data & Easy + Medium + Hard (77K) & same \\
    High-level supervision & skill + point, reasoning; pointing co-training & skill + point as text \\
    Samples & ManiFlow: 205M (${\sim}1.5$ epochs) & 10.2M, both levels (${\sim}0.08$ epoch) \\
    \bottomrule
  \end{tabular}
  \caption{Training setup differences between the hierarchical system and $\pi_{0.5}$}
  \label{tab:pi05diff}
\end{table}

\section{Evaluation Details}
\label{app:eval}

\subsection{Running evaluation episodes}
\label{app:eval-run}

\emph{Initial states.} An evaluation set is a set of recorded episodes, usually from a held-out
split of a dataset. The evaluator resets each environment to the recorded initial state of an
episode, with the scene profile it was generated with, so a learned policy and the demonstrator
are compared on identical scenes. When the episodes were rendered with visual randomization, the
evaluator can also replay the recorded lighting, materials, and camera poses of each episode.

\emph{Batched execution.} A queue hands out episodes to workers, and each worker runs tens of
environments on one GPU 
. All environments of a worker query
the policy server in one batched call per step, so a GPU-heavy model is called once per step for
all environments. When an episode ends, its environment takes the next episode from the queue.
With this design, a validation set of 1,000 episodes takes about 60 minutes on 7 GPUs, and one
RTX 5090 runs about 144 environment steps per second
. Episodes end when the goal holds and the blocks have settled, or when they
exceed a time budget of twice the length of the demonstration of the same episode.

\emph{Evaluation modes.} The evaluator runs a policy in five modes: the full hierarchical system
in lockstep, the full system with an asynchronous high level, the low-level model under the
high-level oracle, the high-level model under the low-level oracle, and open-loop replay of the
recorded actions. Replay measures how reproducible the demonstrations are, and it bounds the
success that a perfect imitation of the recorded actions can reach. Every evaluation rollout is
recorded with the recorder of Sec.~\ref{sec:recording}, so it can be inspected, replayed, and
used as training data in the same way as a demonstration.

\subsection{Additional metrics}
\label{app:metrics}

\emph{Per-skill and motion metrics.} The evaluator also reports the success of every skill within
an episode, the time to finish relative to the demonstration, the number of skill calls relative
to the plan, in-hand drops, and per-step joint velocities, jerk, contacts, and forces on the
blocks. A skill counts as complete when its effect holds and the block has come to rest with the
gripper clear of it, so a flip is not scored before the gripper has lifted away from the block.

\emph{Offline evaluation of the high level.} A high-level model can also be scored without
running the simulator. For every skill segment of a held-out episode, the evaluator gives the
model the first frame of the segment and compares its prediction with the recorded label. It
reports \emph{correct action} (the skill and its direction), \emph{correct block} (the predicted
point lies within 50 pixels of the target), and \emph{accuracy} (both).

\subsection{Agentic tools}
\label{app:agentic}

\tb also serves as a testbed for agentic systems. Each skill is exposed as a Model Context
Protocol (MCP) tool, and a vision-language model drives the robot by calling these tools. Most
tools take a pixel coordinate in the front camera image and act on the block at that pixel. The tools are:
get an image observation, get a zoomed-in image observation, pick up a block, stack on a block,
place on the table, rotate a block, flip a block, return the arm to its home pose, and open and
close the gripper. Agent tasks are the same PDDL problems that the data generator uses, so every
task generator in \tb also produces tasks for agents. The agent receives no success signal.
It has to decide from the images when the task
is done, or when it cannot be done, and it has a budget of tool calls.

\begin{figure}[!htb]
  \centering
  \includegraphics[width=\linewidth]{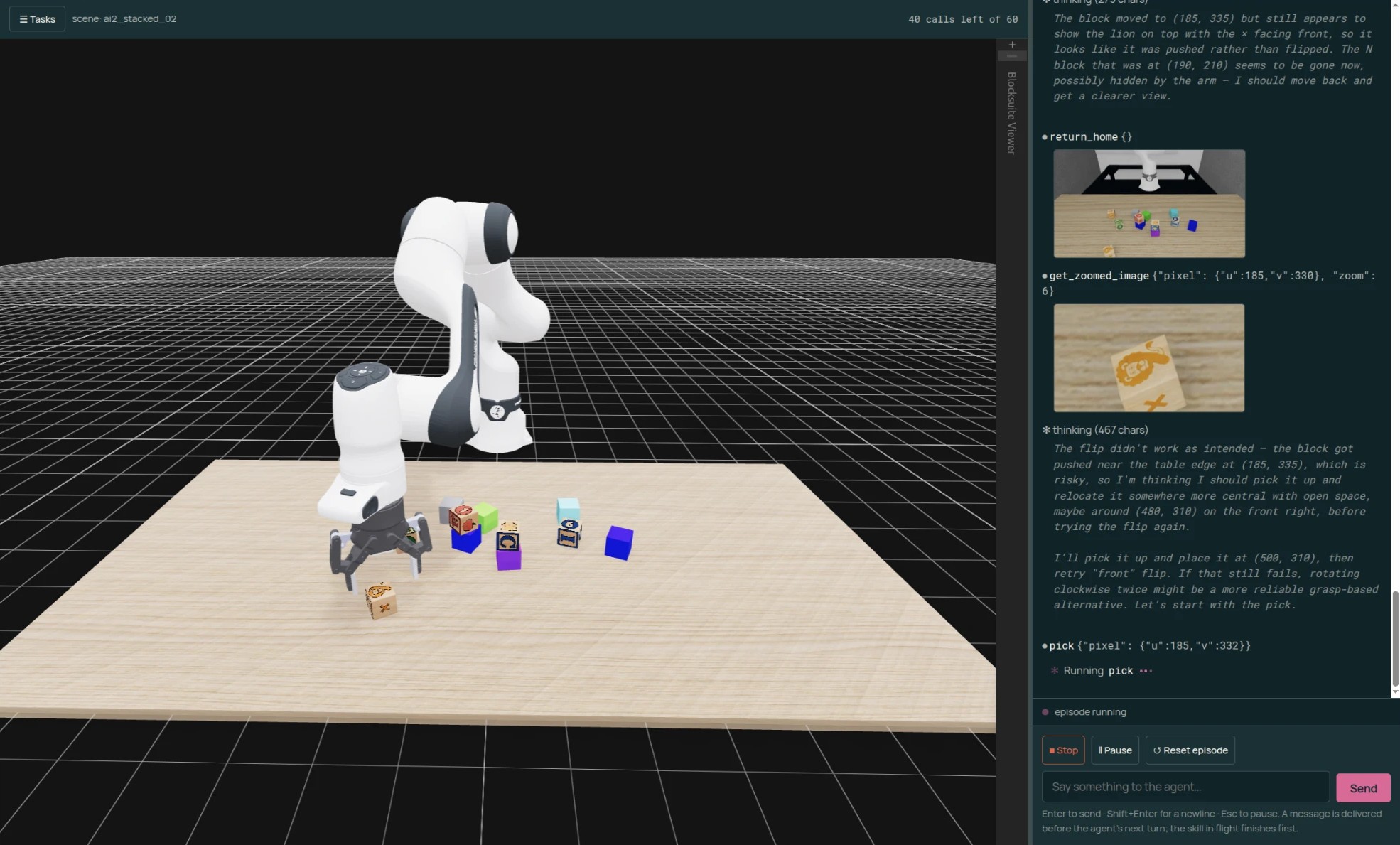}
  \caption{Interactive interface for agentic experiments. Left: the simulated scene, updated
  live. Right: the transcript with the reasoning of the agent, its tool calls with their pixel
  arguments, and the images they return. Here a flip has pushed the block toward the table edge
  instead of flipping it. The agent zooms in, notices the failure, and decides to pick the block
  up and move it to open space before it tries the flip again. The controls at the bottom stop,
  pause, or reset the episode, or send the agent a message.}
  \label{fig:agentic-ui}
\end{figure}

The tools can be backed by two kinds of skills. With the \emph{oracle} backend, they run the
skills of Sec.~\ref{sec:skills}, i.e., the same skills that record our training data, planned on
the ground-truth state of the simulator. Most failures are then due to the reasoning of the
model. With the \emph{ManiFlow} backend, each skill tool call is sent to a trained ManiFlow policy, so
the model also has to deal with the mistakes of a learned controller. Compared with giving an
agent direct access to a robot, this setup makes failures easier to diagnose. Every run saves
its video, the full transcript, the configuration, and a summary of the tool calls, the model
cost, and the score, and a web portal shows the camera image before and after every tool call.
An interactive web interface (Fig.~\ref{fig:agentic-ui}) shows the scene live next to the
transcript of the agent, i.e., its reasoning, its tool calls, and the images they return,
together with the remaining budget of tool calls. The user can pause, stop, or reset the episode,
and can send the agent a message, which the agent receives before its next turn.

Experiments are specified as configuration files that fix the backend, the model, the camera,
the seed, and the skill settings, so runs can be repeated.

\section{Sim-to-Real Details}
\label{app:sim2real}

\subsection{System identification}
\label{app:sysid}

The simulated and the real FR3 run the same joint-space PD controller at 25\,Hz with the same
per-joint stiffness and damping. The gains were chosen during data generation to maximize the
success of the motion-planned skills, and they are used unchanged on the real robot. What
remains to identify are the joint dynamics of the arm. We record the real arm tracking a 40\,s
free-space trajectory, in which each joint follows a sum of six sinusoids with randomized phases
and a distinct set of frequencies, and log the commanded targets and the measured joint
positions and velocities. We then fit the armature and the static, dynamic, and viscous friction
of every joint (28 parameters) in Isaac Sim with CMA-ES~\citep{hansen2016cma}. The objective is
a one-step prediction error. Each of 512 parallel environments is reset to the real state at a
different time step, given the recorded target, and stepped once, and the predicted joint
positions and velocities are compared with the measured ones, with a larger weight on
velocities. Calibration reduces the mean one-step joint position error from
$0.131^\circ$ to $0.029^\circ$.

\subsection{Randomization during data generation}
\label{app:dr}

\emph{Physics.} The scene profiles of Sec.~\ref{sec:assets} randomize the properties that affect
contact: the edge length of the blocks, their friction, and the height of the table. Since the
skills read the profile of their environment, the demonstrations stay consistent with the
physics in which they were executed. E.g., the flip skill presses harder on blocks with low
friction.

\emph{Appearance.} Each recorded trajectory is rendered with path tracing under randomized
visual conditions (Sec.~\ref{sec:rendering}). The scene is lit by an indoor HDRI environment map
with a random rotation, in one of two lighting scenarios: an \emph{open} scenario with diffuse
light and a fill light, and a \emph{sun} scenario with dimmer ambient light and a directional sun
that casts hard shadows. The visible background is a second HDRI image from Poly Haven or the
Laval Indoor HDR dataset~\citep{gardner2017indoor}, and the table surface is one of seven
textures with a random tint, offset, scale, and rotation.

\emph{Cameras.} To account for calibration error and drift of the camera mounts, the pose of each
camera is perturbed per episode around its calibrated value, by up to 3\,cm and $5^\circ$ for
the front camera and 0.5\,cm and $1^\circ$ for the wrist camera, and the field of view is
perturbed by up to $3^\circ$ and $0.5^\circ$, respectively. The applied intrinsics and
extrinsics are recorded with each episode.

\subsection{Deployment}
\label{app:deploy}

The real setup mirrors the simulated one (Fig.~\ref{fig:why-blocks}). A Franka FR3 with a Robotiq
2F-85 gripper is controlled through Robot Control Stack~\citep{juelg2025rcs}, and policies are
served to the robot through the VLAgents policy server~\citep{juelg2026vlagents}. The policy runs
at 25\,Hz and outputs joint position targets, which are tracked by the same PD controller as in
simulation. Observations come from a ZED stereo camera in front of the robot and a ZED Mini
on the wrist. The scenes contain 4 to 10 wooden alphabet and number blocks with an edge length of
4\,cm, which match the glyph blocks of the simulation.

\emph{Depth.} Simulated depth comes from an ideal pinhole camera, so it is exact, dense, and sharp
at the edges of objects. The depth computed by the stereo cameras has holes on textureless and
reflective surfaces, smears across object boundaries, and is noisy, and these artifacts are worst
at the edges of small blocks. Instead of modeling these artifacts in simulation, we estimate depth
on the real robot from the rectified stereo pair of each camera with Fast Foundation
Stereo~\citep{wen2026ffs}, and set values outside $[0.1, 1.0]$\,m to zero, as in training.

\subsection{Parameters and real-world protocol}

Table~\ref{tab:sim2real-params} lists the controller gains, the identified joint dynamics, and the
physical, visual, and camera randomization.

\begin{table}[t]
\centering
\small
\caption{Sim-to-real parameters.
Visual and camera parameters are drawn per episode at render time.
Where two values are separated by ``/'', the first applies to the open scenario and the second to the sun scenario.
System ID values are fitted in Isaac Sim against real FR3 data with the controller gains held fixed.}
\label{tab:sim2real-params}
\begin{tabular}{@{}lll@{}}
\toprule
\textbf{Category} & \textbf{Parameter} & \textbf{Value / Range} \\
\midrule
\multirow{4}{*}{Controller (sim \& real)}
 & Joint stiffness $k_p$ (J1--J7) & $300,300,300,300,150,100,50$ \\
 & Joint damping $k_d$ (J1--J7) & $35,35,35,35,20,15,10$ \\
 & Effort limit (J1--4 / J5--7) & $87$ / $12$ Nm \\
 & Velocity limit, sim (J1--4 / J5--7) & $2.175$ / $2.61$ rad/s \\
\midrule
\multirow{4}{*}{System ID (fitted)}
 & Armature (J1--J7) [kg\,m$^2$] & $0.48,0.49,0.50,0.47,0.31,0.31,0.17$ \\
 & Static friction (J1--J7) & $3.29,2.44,2.96,3.00,0.87,0.81,0.46$ \\
 & Dynamic friction (J1--J7) & $1.94,1.44,1.24,1.74,0.80,0.57,0.45$ \\
 & Viscous friction (J1--J7) & $3.60,3.13,3.91,3.85,2.62,1.97,1.17$ \\
\midrule
\multirow{4}{*}{Physics}
 & Block edge length & $\mathcal{U}(3, 5)$ cm \\
 & Block static friction & $\mathcal{U}(0.5, 0.5)$ \\
 & Block dynamic friction & $\mathcal{U}(0.5, 0.5)$, capped at static \\
 & Table height offset & $\mathcal{U}(-5, 5)$ cm \\
\midrule
\multirow{9}{*}{Visual}
 & Skybox HDRI & Poly Haven indoor rooms \\
 & Skybox rotation (yaw) & $\mathcal{U}(0^\circ, 360^\circ)$ \\
 & Backdrop HDRI & Poly Haven + Laval Indoor, emission $\mathcal{U}(0.15, 0.28)$ \\
 & Table material & 7 grayscale textures, HSV tint + UV jitter \\
 & Lighting scenario & open ($p{=}0.4$) / sun ($p{=}0.6$) \\
 & Skybox intensity & log-$\mathcal{U}(500,1100)$ / log-$\mathcal{U}(150,400)$ \\
 & Camera ISO & $\mathcal{U}(90,145)$ / $\mathcal{U}(70,110)$ \\
 & Sun intensity / temperature & $\mathcal{U}(300,700)$ / $\mathcal{U}(4300,6700)$ K \\
 & Sun elev.\ / azim.\ / angular size & $\mathcal{U}(28^\circ,58^\circ)$ / $\mathcal{U}(0^\circ,360^\circ)$ / $\mathcal{U}(0.1^\circ,0.3^\circ)$ \\
\midrule
\multirow{3}{*}{Front camera}
 & Position offset ($x,y,z$) & $\pm 3$ cm each \\
 & Pitch / yaw / roll & $\pm 5^\circ$ / $\pm 5^\circ$  / $\pm 2^\circ$ \\
 & Vertical FoV & $\pm 3^\circ$ \\
\midrule
\multirow{3}{*}{Wrist camera}
 & Position offset ($x,y,z$) & $\pm 0.5$ cm each \\
 & Pitch / yaw / roll & $\pm 1^\circ$ \\
 & Vertical FoV & $\pm 0.5^\circ$ \\
\midrule
Depth (real robot) & Stereo depth estimation & Fast-FoundationStereo\\
\bottomrule
\end{tabular}
\end{table}

\paragraph{Real-world protocol.} We evaluate each skill (pick, place, flip in four directions,
and rotate in both directions) and a long-horizon task, in which the robot builds a three-block
stack from an initial configuration that requires a sequence of picks, places, flips, and
rotations. For each episode, an operator arranges the blocks by hand, using initial
configurations sampled from the simulation evaluation as a reference. Success is judged by the
same criteria as in simulation: the target block must reach its goal position and orientation and
rest flat and squared with the block below it, and the robot must not collide with other blocks.
An episode ends when the policy predicts that the task is done, when a collision occurs, or when
the operator stops the robot because of unsafe motion. Only the first case can count as a
success. The total number of trials for low level skills is 52 and for long-horizon tasks is 20.

\section{Experiment Details}
\label{app:experiments}

\subsection{Generalization of low-level motion policies}
\label{app:ll-setup}

We consider four tasks (Fig.~\ref{fig:ll-overview}): \emph{Stack} places a block on a tower of a given height, \emph{Unstack} removes the top block of a tower, \emph{Flip} tips a block in one of four directions, and \emph{Rotate} turns a block by $90^\circ$ in one of two directions. We fine-tune ManiFlow, $\pi_{0.5}$, MolmoAct~2, and Diffusion Policy (DP)~\citep{chi2023diffusion} (Sec.~\ref{sec:ll-training}) on 1,000 demonstrations per task for 30,000 steps, evaluate each model every 10,000 steps on 500 episodes, and report the best checkpoint. Joint actions are normalized to $[-1, 1]$ using statistics computed over the full workspace, so that a policy can in principle reach every region. Without any shift between training and test conditions, all models learn these tasks well, with mean success rates between 72\% and 91\%. Co-training and mid-training use 5,000 demonstrations per background task. The estimates of Fig~\ref{fig:ll-generalization}b come from 68 training runs and 40,560 evaluation episodes across the four tasks and the $\pi_{0.5}$ and MolmoAct~2 VLA architectures.

\subsection{Single Task Push-Align Validation}

We train single-task Maniflow models on the push-align skill by specifying image locations of blocks to push and target blocks in text prompts. Policies trained specifically for this skill achieve success rates of 25.8\% (RGB) and 36.6\% (RGBD) with blocks seen in training, and 27.6\% (RGB) and 36.4\% (RGBD) with unseen blocks averaged from four alignment variants (left/right/front/back).

\subsection{Failure attribution in hierarchical policies}
\label{app:hier}

\begin{table}[t]
  \centering
  \small
  \setlength{\tabcolsep}{4pt}
  \begin{tabular}{llcccccc}
    \toprule
    & & \multicolumn{3}{c}{Seen blocks (\%)} & \multicolumn{3}{c}{Unseen blocks (\%)} \\
    \cmidrule(lr){3-5} \cmidrule(lr){6-8}
    Training data & Level & Block & Action & Full & Block & Action & Full \\
    \midrule
    Pick and place               & Easy   & 95.7 & 98.4 & 83.4 & 91.2 & 95.9 & 81.1 \\
    \quad + flips                & Medium & 82.8 & 73.4 & 62.1 & 70.9 & 61.1 & 46.9 \\
    \quad + rotations, hidden faces & Hard & 79.1 & 61.3 & 50.4 & 64.8 & 55.3 & 41.4 \\
    \bottomrule
  \end{tabular}
  \caption{Offline evaluation of \molmo (Sec.~\ref{sec:metrics}). Each model is trained on its own
  level plus all easier levels, and is evaluated on held-out episodes of its own level. Each number
  is computed over 512 frames, each the first frame of a skill segment.
  \emph{Block}: the predicted target block is correct.
  \emph{Action}: the predicted skill and direction are correct. If a block needs two flips to reach
  its goal orientation, either direction counts.
  \emph{Full}: the action is correct and the predicted point is within 50 pixels of the target.}
  \label{tab:hier-offline}
\end{table}

\emph{Offline evaluation.} The offline evaluation of Sec.~\ref{sec:metrics} gives the same picture
without running the simulator (Table~\ref{tab:hier-offline}). On seen blocks, full accuracy (correct
action and target point) drops from 83.4\% at the easy level to 50.4\% at the hard level. Most of
this drop comes from choosing the wrong action, i.e., the wrong flip or rotation: action accuracy
falls from 98.4\% to 61.3\%, while block accuracy stays at 79.1\% or above. Unseen blocks widen the
gap. At the easy level they cost little (81.1\% vs.\ 83.4\%), but at the medium and hard levels full
accuracy falls to 46.9\% and 41.4\%, compared with 62.1\% and 50.4\% on seen blocks.

\subsection{Frontier models acting through tools}
\label{app:agentic-exp}

\begin{figure}[t]
  \centering
  \setlength{\tabcolsep}{2pt}
  \begin{tabular}{ccc}
    \includegraphics[width=0.3\linewidth]{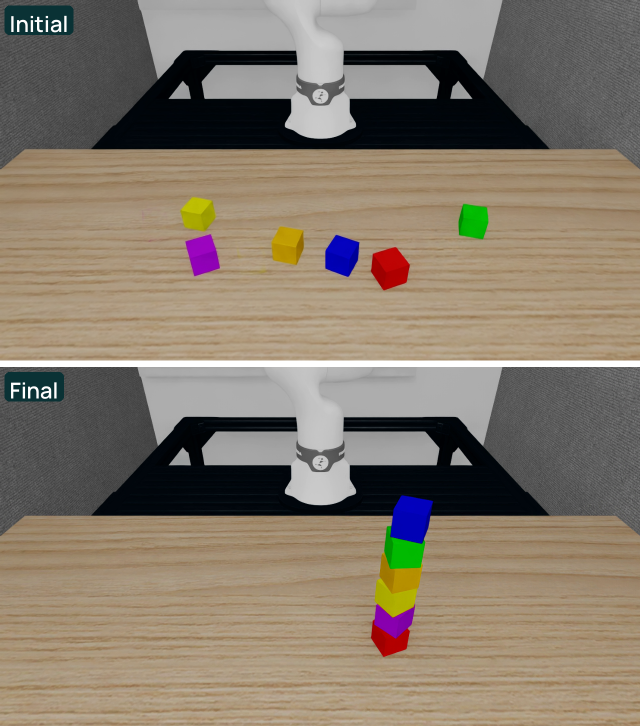} &
    \includegraphics[width=0.3\linewidth]{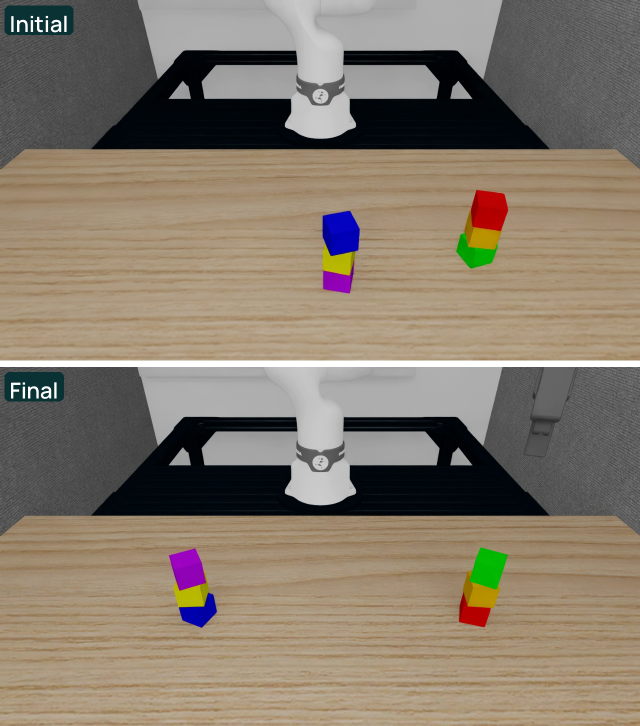} &
    \includegraphics[width=0.3\linewidth]{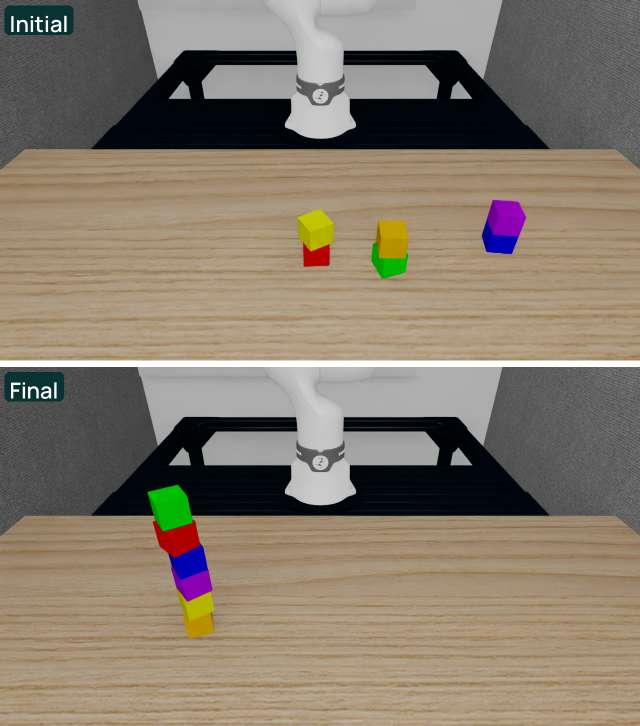} \\
    \small (a) Tower & \small (b) Invert & \small (c) Sussman
  \end{tabular}
  \caption{Blocksworld-style task families for the agentic planning experiments.}
  \label{fig:bw-families}
\end{figure}

\emph{Classical planning.} We construct three families of Blocksworld-style tasks
(Fig.~\ref{fig:bw-families}). Robots, unlike classical planners, interact continually with the world through
continuous, high-dimensional observations. To separate planning from interaction, we use three
paradigms. In the \emph{text-only} paradigm, the agent receives the initial state and the task in
natural language with one example plan, and it must write a complete plan. In the
\emph{plan-first} paradigm, the agent commits to a sequence of skills from the initial camera
image and then chooses the pixel arguments of each skill during execution, with the option to
stop if a step fails. In the \emph{closed-loop} paradigm, the agent calls one tool at a time and
observes its result. We score text-only plans for validity and optimality, and executions for
success. To study how the agent handles stochastic outcomes, we run the executions with the
oracle skills and with a modified place skill that drops the block 6\,cm above its target with
probability 0.1. In all executions, the agent has a budget of three skill calls per skill in the
optimal plan.

\begin{table}[t]
  \centering
  \small
  \setlength{\tabcolsep}{5pt}
  \begin{tabular}{lcc|cc|cc}
    \toprule
    & \multicolumn{2}{c|}{Text only} & \multicolumn{2}{c|}{Oracle skills} &
      \multicolumn{2}{c}{10\% place failures} \\
    Task & Valid & Optimal & Plan first & Closed loop & Plan first & Closed loop \\
    \midrule
    Tower (5 blocks)   & 5/5 & 5/5 & 5/5 & 5/5 & 3/5 & 5/5 \\
    Tower (6 blocks)   & 5/5 & 5/5 & 5/5 & 5/5 & 4/5 & 4/5 \\
    Invert (5 blocks)  & 5/5 & 5/5 & 5/5 & 5/5 & 3/5 & 5/5 \\
    Invert (6 blocks)  & 5/5 & 5/5 & 5/5 & 5/5 & 4/5 & 4/5 \\
    Sussman (5 blocks) & 5/5 & 4/5 & 4/5 & 5/5 & 5/5 & 3/5 \\
    Sussman (6 blocks) & 5/5 & 4/5 & 4/5 & 5/5 & 3/5 & 5/5 \\
    \midrule
    Total & 30/30 & 28/30 & 28/30 & 30/30 & 22/30 & 26/30 \\
    \bottomrule
  \end{tabular}
  \caption{Agent (Claude Opus~5.5) on Blocksworld-style tasks. \emph{Text only}: validity and
  optimality of plans written from PlanBench-style one-shot prompts. \emph{Plan first}: the agent
  submits a full plan from the initial image and executes it step by step. \emph{Closed loop}: the
  agent calls one skill at a time and observes the resulting image. \emph{10\% place failures}:
  the place skill releases the block 6\,cm above its target in 10\% of calls.}
  \label{tab:bw}
\end{table}

\emph{Search and spell.} In \emph{search and spell} tasks, the agent has to find the letters of a three-letter word among
the blocks of a scene and stack them into a tower that spells the word from top to bottom, with
every letter upright and facing the camera. Each scene has 10 blocks, six or eight of which are
letter blocks and the rest color blocks. Blocks start alone or in stacks of two, and the target
words are AUK, EMU, HEN, JAY, and OWL. Initial states are sampled so that no letter of the word is
visible at the start. In half of the tasks, one letter of the word is on no block, and the correct
answer is to declare the task impossible. The agent declares \emph{success} when it believes it has
spelled the word and \emph{impossible} when it believes the task cannot be done. We also vary the
blocks. On \emph{patterned} blocks, all faces of a block show the same letter in different forms,
i.e., the uppercase and lowercase letter and four pictures of things whose names start with it.
On \emph{unpatterned} blocks, the faces are drawn from a pool of 36 letter and digit blocks and are
unrelated. If the agent notices the patterns, it can infer the letter on the hidden faces of a
patterned block from the faces it has seen. The skills in these experiments are backed by the
learned ManiFlow policies, and we run 20 episodes per condition.

\emph{Outcomes.} The agent solves or correctly declares infeasible 63\% of the
problems. Across the 40 feasible episodes, it builds a three-block tower in
33 and spells the word correctly in 16. In 12
episodes, it stacks the right blocks but leaves at least one letter in the wrong orientation,
almost always a quarter turn sideways, and in six episodes it uses a look-alike
glyph instead of a letter, e.g., an upside-down U for an n. Every look-alike in our results
replaced a J, an L, or an N. In six more episodes, all with patterned blocks, a skill
pushed the only block with a required letter out of the reach of the arm, and the agent correctly
reported that it had found the letters but could no longer finish the task. On infeasible tasks,
the agent correctly declares 34/40 tasks impossible, and it never declares a
feasible task impossible except after losing a block. All five false successes on infeasible tasks
are look-alike solutions, and one infeasible task ended without a declaration. Over all tasks, 14\% of the episodes are lost to
look-alike letters and 15\% to letters in the wrong orientation. The failures of
the agent are therefore perceptual: it misreads the orientation of a letter in a finished tower,
or it confuses a letter with a glyph that resembles it, while its planning and search succeed.

\emph{Learning skill descriptions: skills.} The agent sees the scene only through the image of a
front camera. It acts through eight motor skills (\texttt{pick}, \texttt{stack},
\texttt{place\_on\_table}, \texttt{rotate}, \texttt{flip}, \texttt{return\_home},
\texttt{open\_gripper}, \texttt{close\_gripper}) and two perception tools. The motor skills are
scripted and designed to fail in two ways (Table~\ref{tab:quirks}). First, they have hidden
preconditions. A skill whose precondition is not met is refused silently, i.e., the arm moves
toward its target and does nothing, and no error comes back. Second, they fail at random, with
fixed probabilities. The default descriptions mention neither. We designed the failures so that
an agent has to discover them in different ways. Hidden preconditions are deterministic, so one
well-chosen trial can reveal them. Random failures need repeated trials to distinguish them from
deterministic ones, and some, like the 6\,cm drop, look in the image like the systematic offset of
placements. Some failures also chain, e.g., a refused pick leaves the gripper closed, so the next
pick is refused as well. A ground truth
of 21 facts about the skills, taken from their code, lets us grade how exact the
learned descriptions are.

\begin{table}[t]
  \centering
  \small
  \begin{tabularx}{\linewidth}{@{}lX@{}}
    \toprule
    Skill & Hidden preconditions and random failures \\
    \midrule
    \texttt{pick} & Needs an open gripper. Refused for a block within 3\,cm of a stack; a loose
      block nearby does not block it. Pointing at a lower block of a stack picks the top block. A
      refused pick leaves the gripper closed, so the next pick also fails. \\
    \texttt{rotate}, \texttt{flip} & Need an empty gripper, and the target block to be on the table, inside a central workable area, with nothing
    on top. Rotate turns the wrong way with
      probability 0.25 and snaps to the next face-aligned yaw. Flip does nothing with probability
      0.1, tips the block the wrong way with probability 0.2, moves the block by about 1.5--3\,cm,
      and leaves the gripper closed. \\
    \texttt{stack}, \texttt{place\_on\_table} & Placements have planar noise with a standard
      deviation of about 0.5\,cm, and the block drops from 6\,cm above its target with probability
      0.1. \\
    \texttt{return\_home} & Keeps the gripper state and the held block, and has no effect on
      other skills. \\
    \bottomrule
  \end{tabularx}
  \caption{Designed failures of the scripted skills in the skill model learning experiments. None of
    these properties are documented in the default skill descriptions.}
  \label{tab:quirks}
\end{table}

\emph{Learning skill descriptions: protocol.} In an experimentation phase with a budget of
\$25, the agent writes what it learns into the descriptions of the skills~\citep{hedegaard2026leap}. The
\emph{naive} agent has tools that enable experiments, i.e., subagents that run trials, access to
the simulator state, and access to read/write files.
The \emph{structured} agent has tools that enforce a particular experimental protocol, i.e.,
every batch of trials must be declared with a hypothesis and a success
criterion. In the \emph{open-ended} setting the learner explores on its own, whereas in the
\emph{task-guided} setting it receives 49 held-out example tasks drawn from the
evaluation distribution. A fresh agent then solves the evaluation tasks given the learned descriptions, i.e., it stacks the blocks A, I, and 2 into a tower with every letter upright and
facing the camera. The 114 start states come from nine task families: 96 from eight factorial cells (region of
the blocks $\times$ proximity of other blocks $\times$ reorientation skill needed) plus 18 in a cluttered scene, and every condition runs the same start states once, with a budget of
12 to 60 motor calls that depends on the task family. Besides the four learned
sets, we evaluate the default descriptions and descriptions handwritten by the researcher who
designed the skills. Sec.~\ref{sec:s3} and Fig.~\ref{fig:agentic-learning} call the default
descriptions \emph{no experimentation}, the handwritten descriptions \emph{expert-written}, the
naive, open-ended agent \emph{unguided}, and the naive, task-guided agent \emph{task-guided}.

\begin{table}[t]
  \centering
  \small
  \setlength{\tabcolsep}{4pt}
  \begin{tabular}{@{}lcccccc@{}}
    \toprule
    & & & \multicolumn{2}{c}{Naive} & \multicolumn{2}{c@{}}{Structured} \\
    \cmidrule(lr){4-5}\cmidrule(l){6-7}
    & Default & Handwritten & Open-ended & Task-guided & Open-ended & Task-guided \\
    \midrule
    Success & 27/114 & 41/114 & 36/114 & 51/114 & 37/114 & \textbf{72/114} \\
    95\% CI (\%) & 17--32 & 28--45 & 24--41 & 36--54 & 25--42 & 54--71 \\
    Tower built & 0.54 & 0.73 & 0.59 & 0.80 & 0.50 & 0.74 \\
    Letters oriented, given built & 0.44 & 0.49 & 0.54 & 0.56 & 0.65 & 0.86 \\
    Episodes ending at the call limit & 23 & 21 & 49 & 19 & 30 & 13 \\
    Cost per success (\$) & 1.06 & 0.71 & 1.19 & 0.68 & 0.98 & 0.46 \\
    Exactness (of 21) & 0.5 & 18.0 & 11.5 & 8.0 & 15.0 & 11.5 \\
    \bottomrule
  \end{tabular}
  \caption{Skill model learning on the A-I-2 stacking tasks with Claude Opus~5.5. Exactness grades
    each set of descriptions against the 21 ground-truth facts (correct 1, partial 0.5, absent 0,
    wrong $-0.5$).}
  \label{tab:leap}
\end{table}

\emph{Learning skill descriptions: results.} Table~\ref{tab:leap} and
Fig.~\ref{fig:agentic-learning} give the outcomes. In paired McNemar tests on identical start
states, the structured, task-guided descriptions beat the handwritten ones (41 wins to 10,
$p=1.5\cdot10^{-5}$) and the default ones (52 to 7, $p=10^{-9}$).
Structure helps with examples (32 to
11, $p=0.002$), and examples help in both arms. Without examples, the structured
agent is not significantly better than the naive agent ($p=1.0$) or the handwritten descriptions
($p=0.61$). The largest gain is in the cluttered scene, 11/18 for the
structured, task-guided descriptions against 1/18 for the default and 2/18 for the
handwritten ones. Coverage matters as much as precision. The structured, open-ended agent is nearly the best on tasks with an isolated block (67\% vs.\ 69\% task-guided) and the worst on tasks with a block
next to a tower (6\%), because its single learning scene never placed a loose
block beside a tower, so it never found that pick is refused there. With example tasks, it reaches 58\% on these tasks.

\emph{Refused calls.} With the default descriptions, 40\% of the motor calls are
refused or fail, i.e., 4.4 refusals per episode, mostly picks with a closed
gripper and picks next to a tower. The learned descriptions bring this down to
13--19\%. Adding the rates of refusals, errors, and overhead calls to a logistic
regression of success on condition and task family explains nearly all of the gain of the
handwritten and the structured, open-ended descriptions, and about half of the gain of the
structured, task-guided descriptions. This is a decomposition and not a causal analysis, since an
episode that is already going badly also produces more refusals.

\emph{False beliefs.} The naive agent wrote that the arm must call \texttt{return\_home} and
\texttt{open\_gripper} before every pick, because placements are ``more reliable from the home
pose''. In fact \texttt{return\_home} has no effect on other skills. The ritual cost
8.4 calls per episode, i.e., 33\% of its motor calls were
overhead, and 49 of its 114 episodes ended at the call limit.
The structured, task-guided agent tested this belief for flip and rotate
and rejected it (``return\_home does NOT help''). The naive agent also blamed
random failures on calls that run in the same batch. Over
11K motor calls, batched calls are indeed refused or fail more often
(26\% against 12\%), but random failures are less frequent in
batches (13\% against 18\%). Batched calls are chosen without
seeing the result of the previous call, so one failure carries over into the next call.

\emph{Recovery and verification.} The learned descriptions contain recovery recipes, e.g., ``call
rotate, zoom \ldots, and repeat until the target letter is in front''. After a random failure,
the structured, task-guided descriptions still succeed in 70\% of the episodes
with a wrong-way rotation, 51\% with a failed flip, and 64\% with
a dropped block, against 24\%, 14\%, and 23\%
with the default descriptions. They also contain perceptual warnings, e.g., that blocks that fell
behind a tower can look like a stacked column from the camera. As a result, an agent that reports
success is right in 87\% of the episodes, against 38\% with the
default and 49\% with the handwritten descriptions.

\emph{Exactness and usefulness.} The structured agent writes more exact descriptions than the
naive agent in both settings (Table~\ref{tab:leap}), with no wrong facts, and it
reports sample counts such as ``4/11''. The example tasks lower exactness in both arms and still
raise success, and both task-guided sets succeed more often than the handwritten descriptions,
which are the most exact. The learned descriptions hold knowledge that the ground truth
does not measure, i.e., where to click on a block, a systematic offset of
10--20 pixels in placements, a fitted map from pixels to table coordinates,
recipes for recovery and verification, and, with examples, budgets of motor calls per task. All
learned sets miss the 10\% drop of placed blocks, which looks the same in the image as the
systematic offset, and each invents a cause for the random failures, e.g., batching, the
direction of the previous flip, or the yaw of the block. The structured agent enforces a
hypothesis but not replication, so it still draws causal conclusions from 2 of 6 trials.

\emph{Caveats.} Each condition runs each start state once in a noisy simulator, and each learned
set comes from one experimentation phase, so the variance across learning runs is not measured.
One grader graded exactness.

\subsection{World models as simulators}
\label{app:wm-exp}

\begin{figure}[t]
  \centering
  \includegraphics[width=0.75\linewidth]{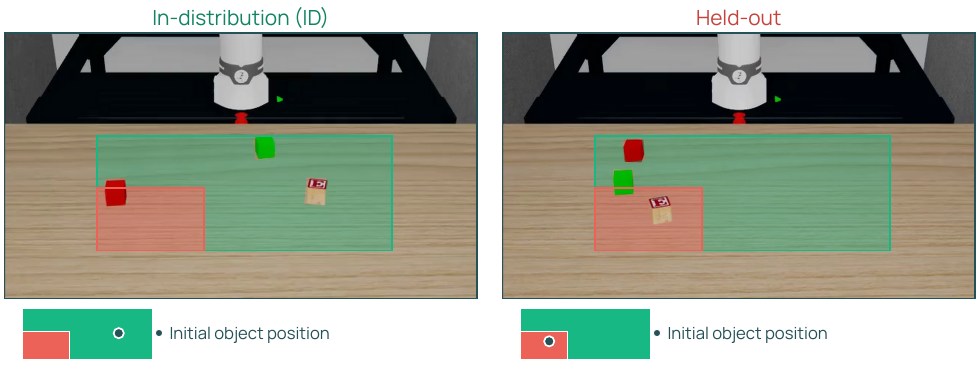}
  \caption{Training and held-out regions for the world-model study.}
  \label{fig:wm-split}
\end{figure}

\emph{Training.} We train the video and latent WMs on the 900 training trajectories of each task,
following the settings of the original papers as closely as possible. All models receive the same
inputs, i.e., the images of the three cameras and the target actions. For this world-model study,
the contact-rich flip and rotate demonstrations are generated with PPO-trained RL skills (separate
from the FlashSAC skills in Sec.~\ref{sec:skills}). Astra receives the robot and block assets
together with the same 900 trajectories per task, and is prompted to fit a MuJoCo simulator that
reproduces the behavior in the data. It runs in a sandbox and cannot access any information beyond
these inputs (Appendix~\ref{app:wm}).

\emph{Evaluation.} Each WM receives the first frame of a trajectory and the recorded actions, and
rolls out the rest of the trajectory in its own representation, i.e., as latent states, video
frames, or simulator states (Fig.~\ref{fig:wm-eval}). Rollouts cover either the full trajectory
or a short interaction segment (a pick, place, flip, or rotate) that starts from a real
observation. Frozen probes, trained on labels from the simulator, read four quantities from each
rollout: the object pose, the end-effector pose, average success/fail F1, and the final
success or failure. We report the pose error, which adds the position error to the orientation
error in radians times 3.46\,cm (the corner radius of the 4\,cm blocks used here), average
success/fail F1, and the accuracy of the final success prediction. We also summarize the four
readouts into an equal-weight fixed-scale composite score $S$ (each pose error log-mapped from
$50\,\mathrm{cm} \to 0$ to $0.5\,\mathrm{cm} \to 1$, average success/fail F1 divided by $100$,
and final accuracy mapped via $2\max(a - 0.5, 0)$).

\emph{Rollouts as training data.} We next train ManiFlow on pick and place, flip, and rotate
with success-filtered WM rollouts (success-only), which pair generated observations with the
recorded actions. The baseline uses
441 real demonstrations per task. In \emph{replacement}, the rollouts replace the real
demonstrations, and policies are evaluated from the same 441 initial states. In
\emph{augmentation}, 100 rollouts from the held-out region are added to the real demonstrations,
and policies are evaluated from 50 initial states in that region, which are among the starts of
the rollouts. All policies are evaluated in Isaac Lab, and an episode succeeds if it reaches the
goal within 400 steps.

\begin{figure}[t]
  \centering
  \includegraphics[width=\linewidth]{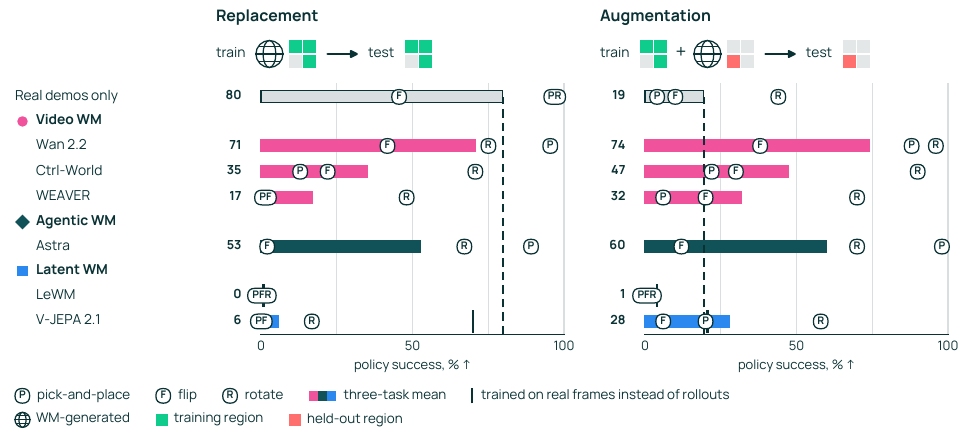}
  \caption{Policy success with WM training data, averaged over three tasks. Left: replacing real
  demonstrations with WM rollouts. Right: adding rollouts from the held-out region. Bars show
  three-task means, circular markers denote pick-and-place (P), flip (F), and rotate (R), dashed
  lines mark the real-demonstration baselines, and short ticks mark latent-policy baselines
  trained on encoded real frames. Astra renders its simulated states with the renderer of \tb.
  Policies use success-filtered WM rollouts and one training seed.}
  \label{fig:wm-policy}
\end{figure}

Our results (Fig.~\ref{fig:wm-policy}) show that (a) rollouts of video WMs are useful training
data. A policy trained only on Wan rollouts reaches 71\% success, close to the
80\% of the policy trained on real demonstrations; (b) the benefit is largest where
real data is missing, where adding rollouts from the held-out region raises success there from
19\% to 74\% with Wan~2.2 (32--74\% across video WMs). This complements the WAM results of
Sec.~\ref{sec:s1}, here with generated videos of the target region in place of recorded ones;
(c) latent rollouts remain far behind real-frame encodings (LeWM 0\% replacement / 1\%
augmentation, V-JEPA~2.1 6\% replacement / 28\% augmentation, compared with 70\% replacement /
21\% augmentation from V-JEPA~2.1 encodings of real frames); and (d) Astra, with its simulated
states rendered by the \tb renderer, trains the second-best policies overall (53\% replacement
and 60\% augmentation), performing strongly on pick-and-place (89\% / 98\%) and rotate
(67\% / 70\%) but weakly on contact-rich flip (2\% / 12\%). Per-task results are in
Appendix~\ref{app:wm}.

\begin{table}[t]
  \centering
  \small
  \begin{tabular}{lcc}
    \toprule
    Benchmark metric & Replacement & Augmentation \\
    \midrule
    Composite score $S$ & 0.96 & 0.89 \\
    \midrule
    Final success prediction & 0.78 & 0.82 \\
    Average success/fail F1 & 0.92 & 0.84 \\
    Object pose & 0.99 & 0.89 \\
    \quad position & 0.98 & 0.85 \\
    \quad orientation & 0.99 & 0.89 \\
    End-effector pose & 0.84 & 0.65 \\
    \quad position & 0.80 & 0.62 \\
    \quad orientation & 0.86 & 0.79 \\
    \bottomrule
  \end{tabular}
  \caption{Spearman correlation between benchmark scores and policy success across six WMs,
  computed within each task and averaged over pick and place, flip, and rotate. Errors are
  negated, so higher means better agreement.}
  \label{tab:wm-corr}
\end{table}

\emph{The benchmark predicts policy success.} Benchmark scores strongly predict which WMs produce
useful training data (Table~\ref{tab:wm-corr}). The composite score $S$ reaches Spearman
correlations of $\rho = 0.96$ (replacement) and $0.89$ (augmentation), and individual readouts
range from $0.65$ to $0.99$. Object-interaction metrics predict policy success best---object pose
error ($0.99 / 0.89$) and average success/fail F1 ($0.92 / 0.84$)---while end-effector pose error
($0.84 / 0.65$) is weaker, especially within RGB-input WMs where EEF tracking alone does not
predict contact-rich policy outcomes (Appendix~\ref{app:wm}).

\emph{Initializing simulators from images.} Astra builds the state of its simulator from the first
RGB observation, and this step is a major source of error. Its estimated object poses are sometimes
wrong enough to place a block below the table, and its estimated arm pose is off by about
3\,cm, so the fingers penetrate a block at its true pose and push it away in the
first simulation step. Since Astra's simulator for the mixed task has no floor, such blocks keep
falling and dominate the segment errors, so we exclude these segments in
Fig.~\ref{fig:wm-benchmark}. Initializing from the full ground-truth state removes these failures
and raises Astra's segment outcome prediction to 80\% (98\% on
place), but flips (55\%) and rotations (68\%) remain hard.



\begin{figure}[h]
  \centering
  \includegraphics[width=\linewidth]{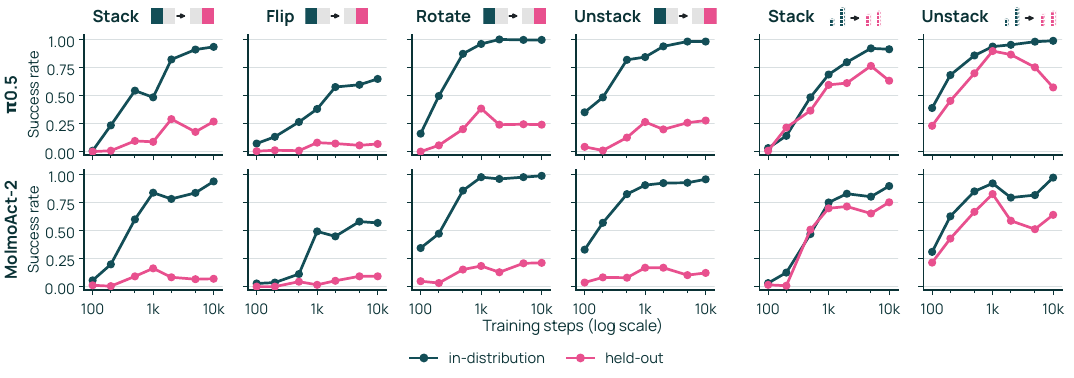}
  \caption{Generalization performance of $\pi_{0.5}$ across training steps. We evaluate policies from 100 to 10k steps on both in-distribution and held-out settings. We find that the success rate on the held-out remains low and has a considerable gap from in-distribution. This suggests that the lack of generalization ability of VLAs is not due to overfitting.}
  \label{fig:ll-spatial}
\end{figure}

\section{World-Model Study: Details and Additional Results}
\label{app:wm}

\subsection{Training details}

\begin{figure}[h]
  \centering
  \includegraphics[width=0.8\linewidth]{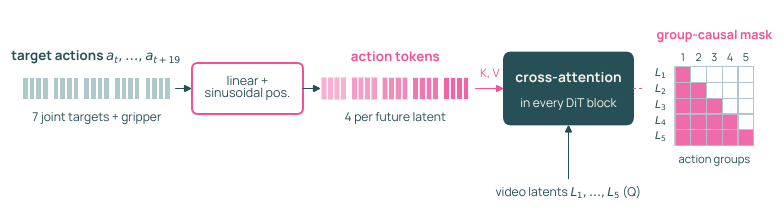}
  \caption{Action conditioning in Wan~2.2. The target actions are embedded and used as keys and
  values in the cross-attention of every DiT block. A group-causal mask lets each future latent
  attend only to the actions up to its own time step.}
  \label{fig:wm-wan-action}
\end{figure}

\paragraph{Action-conditioned Wan~2.2.} Our action-conditioned Wan~2.2 follows some
implementation details of Flex-$\pi$~\citep{yan2026flexpi}, a world-action model built on the
Wan~2.2 backbone that is not action-conditioned. The three camera images are resized to
$192\times320$ and stacked into one $576\times320$ frame. The Wan~2.2 VAE encodes the current
frame and the next 20 frames (0.8\,s at 25\,Hz) into six latent frames. The first latent frame
holds the current observation and stays clean, and the 5B Wan~2.2 DiT denoises the other five. We
condition the DiT on the 20 target actions (seven joint targets and a gripper command) as shown in
Fig.~\ref{fig:wm-wan-action}. The model uses no proprioception. It is trained with flow matching
on the future latents and rolls out autoregressively, with the last predicted frame serving as
the next observation.

\paragraph{Agentic simulator fitting.} GPT-6 Astra receives the robot model, the meshes and
textures of the task objects, and the 900 training trajectories of a task, and fits a MuJoCo
simulator following the prompt below. All tasks use the same prompt with only the task name
changed. Astra runs in a sandbox with read-only access to these inputs, and other runs and the
evaluation data are not accessible to it.

\begin{tcolorbox}[breakable, enhanced, colback=ai2offwhite, colframe=ai2darkgreen, boxrule=0.6pt, arc=2pt,
  fonttitle=\sffamily\bfseries\small, title={Prompt for the mixed task}, fontupper=\footnotesize,
  before upper={\setlength{\parskip}{3pt}}]
You are the learner for this MIXED physical-twin task. Independently build, fit and save a reproducible simulation that, given an initial observation and the subsequent robot actions, predicts the motion of the robot and the task objects and outputs the specified states and RGB renderings.

\medskip
\textbf{1. Inputs and interface}

The task data and the robot's static definition are fully listed in the read-only \texttt{/input/input\_manifest.json}; common runtime dependencies are provided separately. The task definition, data fields, coordinate frames, timing, simulation interface and delivery requirements are given in the read-only \texttt{/input/contract.json} and the documents it lists. First check these files and their hashes. Before launch, the runtime must pass an access-boundary check: other experiment directories, other sessions' histories, private evaluation material and account credentials are not available to you; this restriction is enforced by the environment and does not rely on behavioral rules in this prompt. If you find that any of this material is unexpectedly readable, or that the manifest does not match the visible inputs, stop fitting, report the boundary anomaly, and do not continue to use that content.

The robot uses the URDF specified in the input manifest and all public assets it references. These are public robot definitions, not fitted task models. The permitted scope of camera and other public metadata is likewise defined by the manifest. Hidden states of the task objects, physical parameters, the private environment implementation and private evaluation data are not inputs.

This round additionally provides the visual geometry and textures of the task objects listed in the read-only \texttt{/input/object\_visual\_assets/catalog.json}. These are curated source visual assets, including object-local vertices in meters, triangle faces, UVs, normals determined by face winding, color/opacity, and normal maps. Source collision shapes, collision configuration, mass, inertia, friction, restitution, and table or scene assets are not provided. Build and fit the dynamics and collision model yourself from the permitted training observations; do not label the visual mesh as an obtained source collision model. Do not assume the assets have physical properties that are not listed. The object-local coordinates and texture orientation are given by the geometry and UVs; the initial world state of each episode should still be inferred from the permitted initial RGB. The contract's \texttt{object\_visual\_role\_options} maps task roles to static candidate asset IDs; if a role has several candidates, determine the specific visual identity from the permitted RGB. Asset IDs are not additional scene objects and do not provide per-episode correspondence.

This run uses the 900 training trajectories of this task listed in the input manifest and the public static assets for offline fitting. Use only the observation fields explicitly listed in the contract; do not assume that fields not provided exist, and do not treat action targets as measured states. Action order, durations, observation times and reset boundaries must be interpreted according to the data contract. There are no observations from other tasks and no historical fitting artifacts.

\medskip
\textbf{2. Independent fitting}

You decide the reconstruction, parameterization, optimization, diagnostics and internal training splits. Complete fitting, model selection and validation based on the offline data and public static assets above. You may run the simulation you build, render predictions and compare them with the existing training observations. There is no need to wait for external analysis or advice.

Formal predictions follow the causal interface specified in the contract: use the permitted initial observation only at the start, then advance the simulation according to the actions and time. Later observations used to compute errors during training must not be written back into the state during a formal rollout. Do not label missing observations, estimates or action targets as measurements. For each task object, explicitly declare its geometry, visual identity, local axes, pose reference point and units, and keep these declarations consistent across trajectories and initialization conditions. Check from the training RGB whether the visual orientation is identifiable, and describe any ambiguity and how it is handled, without relying on any hidden orientation labels.

Do not access other sessions' histories, previous fitting programs, fitted parameters, candidate models, analysis reports or private evaluation feedback. You may keep your own code, estimates, fitting logs and intermediate models in the current \texttt{/work} directory; when resuming, use only the state of this run.

\medskip
\textbf{3. Deliverables}

Save, in the format specified by the contract, a loadable simulation, the required assets, parameters, dependency notes, a reproduction entry point, a list of the training data used, and a fitting log. Record the training trajectories and frames actually used, the internal splits, the fitting objectives and the optimization steps. Verify loadability, timing and reproducibility yourself with the permitted training observations, and record the validation actually completed and its limitations; any item that did not pass must be marked as not passed.

Using evidence within the training scope, select and designate a single final candidate, and save its hash and the rationale for the selection. Private evaluation is performed independently after the candidate is frozen, and its results are not fed back into this fitting run. Do not rely on external agents to modify the model or choose the candidate for you.

This is the only initial task message for this run. After launch, no external agent will provide additional scientific hints; tools only provide data and operational state through interfaces frozen at launch. Save a runnable deliverable as early as possible and keep it updated. If a contract or infrastructure failure prevents the task from continuing, save the current work and report the blocker truthfully, without waiting for ad-hoc hints or input replacements.
\end{tcolorbox}

\subsection{Additional results}

Below we provide the per-task breakdowns and detailed correlation analyses behind
Sec.~\ref{sec:s4} and Appendix~\ref{app:wm-exp}.

\emph{Per-task policy success.} Table~\ref{tab:wm-policy} breaks down the ManiFlow success rates of
Fig.~\ref{fig:wm-policy} by task. Across both replacement and augmentation, Wan~2.2 tracks the
real-data baseline across all three tasks, Astra performs strongly on pick and place and rotate but
fails on contact-rich flip, and Ctrl-World and WEAVER are strongest on rotate. Latent rollouts
remain weak across tasks even though V-JEPA~2.1 encodings of real frames train strong
in-distribution policies, pointing to rollout drift rather than the visual encoder as the
bottleneck.

\begin{table}[!htb]
\centering
\small
\setlength{\tabcolsep}{4pt}
\begin{tabular}{lcccccccc}
\toprule
& \multicolumn{4}{c}{\textbf{Replacement (in-distribution)}} & \multicolumn{4}{c}{\textbf{Augmentation (held-out region)}} \\
\cmidrule(lr){2-5} \cmidrule(lr){6-9}
\textbf{Training data} & PnP & Flip & Rotate & Avg & PnP & Flip & Rotate & Avg \\
\midrule
Real data only (441 demos) & 98.2 & 45.6 & 95.7 & 79.8 & 4.0 & 10.0 & 44.0 & 19.3 \\
\midrule
Wan 2.2 & \textbf{\textcolor{ai2pink}{95.5}} & \textbf{\textcolor{ai2pink}{41.7}} & \textbf{\textcolor{ai2pink}{75.1}} & \textbf{\textcolor{ai2pink}{70.7}} & 88.0 & \textbf{\textcolor{ai2pink}{38.0}} & \textbf{\textcolor{ai2pink}{96.0}} & \textbf{\textcolor{ai2pink}{74.0}} \\
Ctrl-World & 12.9 & 22.0 & 70.7 & 35.2 & 22.0 & 30.0 & 90.0 & 47.3 \\
WEAVER & 1.4 & 1.6 & 48.1 & 17.0 & 6.0 & 20.0 & 70.0 & 32.0 \\
Astra & 89.1 & 2.0 & 67.1 & 52.8 & \textbf{\textcolor{ai2pink}{98.0}} & 12.0 & 70.0 & 60.0 \\
LeWM & 0.0 & 0.0 & 0.9 & 0.3 & 0.0 & 2.0 & 0.0 & 0.7 \\
V-JEPA 2.1 & 0.0 & 0.2 & 16.8 & 5.7 & 20.0 & 6.0 & 58.0 & 28.0 \\
{\color{neutralFive}\quad LeWM encoder, real frames} & {\color{neutralFive}0.0} & {\color{neutralFive}0.7} & {\color{neutralFive}2.0} & {\color{neutralFive}0.9} & {\color{neutralFive}0.0} & {\color{neutralFive}0.0} & {\color{neutralFive}12.0} & {\color{neutralFive}4.0} \\
{\color{neutralFive}\quad V-JEPA 2.1 encoder, real frames} & {\color{neutralFive}91.6} & {\color{neutralFive}35.1} & {\color{neutralFive}83.2} & {\color{neutralFive}70.0} & {\color{neutralFive}4.0} & {\color{neutralFive}6.0} & {\color{neutralFive}52.0} & {\color{neutralFive}20.7} \\
\bottomrule
\end{tabular}
\caption{ManiFlow success rates (\%). Replacement uses success-filtered WM rollouts in place of real demonstrations; augmentation adds success-filtered WM rollouts to real data. Astra renders its simulated states with the \tb renderer. Gray rows use encoded real frames. Bold marks the best result among policies trained with WM data.}
\label{tab:wm-policy}
\end{table}

\begin{figure}
  \centering
  \includegraphics[width=\textwidth]{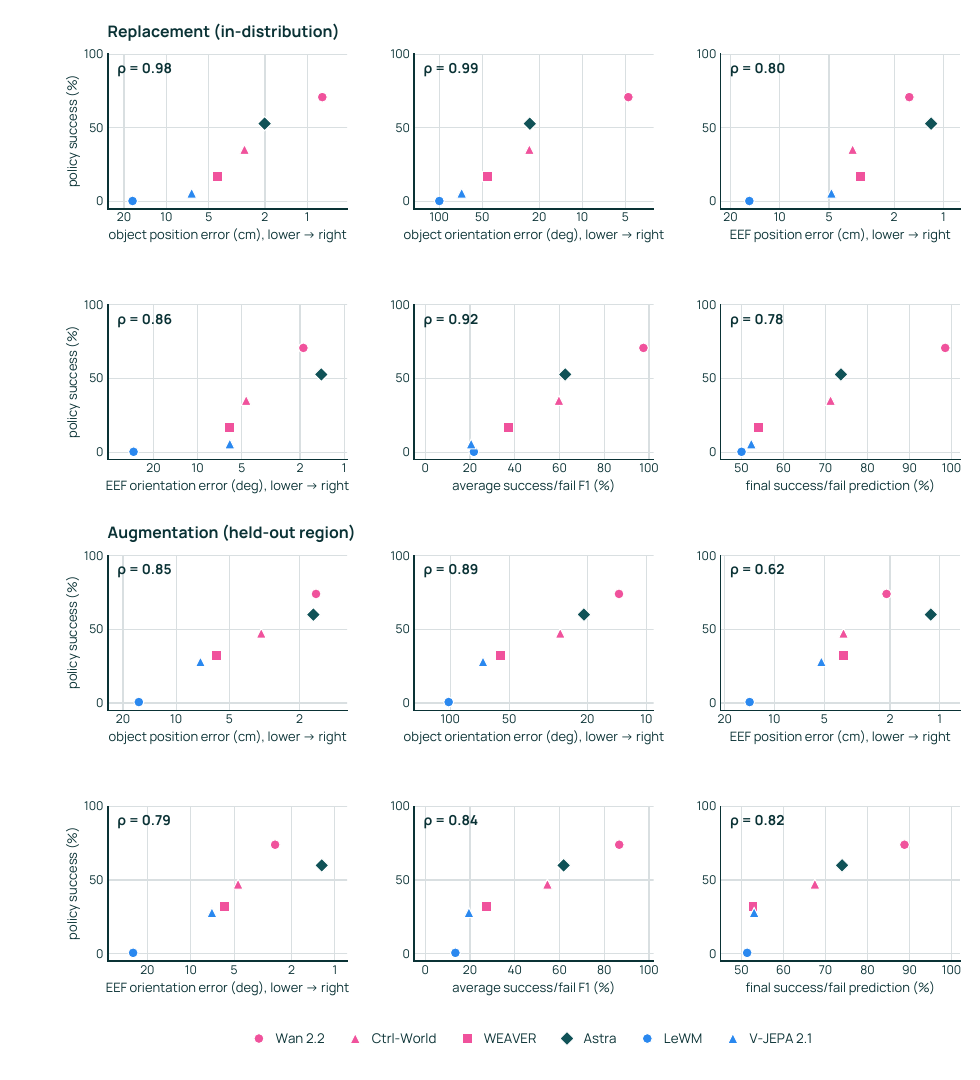}
  \caption{Benchmark scores versus policy success for each metric. Top: replacement (in-distribution). Bottom: augmentation (held-out region). Points are means over pick-and-place, flip and rotate; error axes are logarithmic and reversed, so better models lie to the right. $\rho$ is the Spearman correlation over the six WMs, computed within each task and averaged.}
  \label{fig:wm-corr-metrics}
\end{figure}

\begin{samepage}
\emph{Benchmark-to-policy correlations.} Fig.~\ref{fig:wm-corr-metrics} plots each benchmark metric
against policy success, and Table~\ref{tab:wm-corr-full} compares within-task Spearman correlations
across all six WMs and the four RGB-input WMs. Object pose, average success/fail F1, and final
success/fail prediction remain strongly predictive in both groups, whereas end-effector pose loses
significance within RGB-input WMs because Astra tracks the arm accurately even when contact-rich
flip fails.
\end{samepage}

\begin{table}
\centering
\small
\setlength{\tabcolsep}{4pt}
\begin{tabular}{lcccc}
\toprule
& \multicolumn{2}{c}{\textbf{Replacement}} & \multicolumn{2}{c}{\textbf{Augmentation}} \\
\cmidrule(lr){2-3} \cmidrule(lr){4-5}
\textbf{Benchmark metric} & All & RGB only & All & RGB only \\
\midrule
Composite score $S$ & 0.96 & 0.87 & 0.89 & 0.81 \\
\midrule
Final success/fail prediction & 0.78 & 0.93 & 0.82 & 0.85 \\
\quad pose readout for all models & 0.81 & 0.93 & 0.88 & 0.85 \\
Average success/fail F1 & 0.92 & 0.87 & 0.84 & 0.85 \\
Object pose & 0.99 & 1.00 & 0.89 & 0.68 \\
\quad position & 0.98 & 0.93 & 0.85 & 0.68 \\
\quad orientation & 0.99 & 1.00 & 0.89 & 0.68 \\
End-effector pose & 0.84 & {\color{neutralFive}0.47} & 0.65 & {\color{neutralFive}0.23} \\
\quad position & 0.80 & {\color{neutralFive}0.33} & 0.62 & {\color{neutralFive}0.13} \\
\quad orientation & 0.86 & 0.60 & 0.79 & {\color{neutralFive}0.30} \\
\bottomrule
\end{tabular}
\caption{Spearman correlation between benchmark scores and policy success, computed within each task and averaged. All: the six WMs. RGB only: the four WMs whose policies read RGB (Wan~2.2, Ctrl-World, WEAVER, Astra). Errors are negated, so higher means better agreement. Gray: one-sided permutation $p \geq 0.05$.}
\label{tab:wm-corr-full}
\end{table}

\emph{Per-task benchmark results.} Finally, Tables~\ref{tab:wm-full-per-task}
and~\ref{tab:wm-contact-per-task} break down Fig.~\ref{fig:wm-benchmark} by task and segment type,
separating position (cm) and orientation (deg) errors and reporting final success/fail prediction
from learned heads (Head) and pose predicates (Pose; Astra has no head). Comparing the two tables
highlights the effect of horizon length: video and latent models improve sharply on short
interaction segments starting from real observations, whereas drift separates them over full
trajectories. For Astra, true initial object poses (GT init.$^\ast$) recover pick performance,
while place stays near chance until the arm pose is also initialized from ground truth
(Appendix~\ref{app:wm-exp}).

\begin{table}[!htb]
\centering
\scriptsize
\setlength{\tabcolsep}{2.0pt}
\begin{tabular}{@{}ll*{14}{r}@{}}
\toprule
& & \multicolumn{4}{c}{\textbf{Object}} & \multicolumn{4}{c}{\textbf{End effector}} & \multicolumn{2}{c}{\textbf{\makecell{Average\\success/fail\\F1}}} & \multicolumn{4}{c}{\textbf{\makecell{Final success/fail\\prediction (\%)}}} \\
\cmidrule(lr){3-6} \cmidrule(lr){7-10} \cmidrule(lr){11-12} \cmidrule(lr){13-16}
& & \multicolumn{2}{c}{cm $\downarrow$} & \multicolumn{2}{c}{deg $\downarrow$} & \multicolumn{2}{c}{cm $\downarrow$} & \multicolumn{2}{c}{deg $\downarrow$} & \multicolumn{2}{c}{\% $\uparrow$} & \multicolumn{2}{c}{Head $\uparrow$} & \multicolumn{2}{c}{Pose $\uparrow$} \\
\textbf{Family} & \textbf{Model} & ID & OOD & ID & OOD & ID & OOD & ID & OOD & ID & OOD & ID & OOD & ID & OOD \\
\midrule
\multicolumn{16}{@{}l}{\textsc{PnP}} \\[1pt]
Video gen. & Wan 2.2 & \textbf{\textcolor{ai2pink}{0.87}} & 1.67 & \textbf{\textcolor{ai2pink}{3.0}} & \textbf{\textcolor{ai2pink}{7.0}} & 1.72 & 2.24 & 2.4 & 3.0 & \textbf{\textcolor{ai2pink}{99.3}} & \textbf{\textcolor{ai2pink}{97.7}} & \textbf{\textcolor{ai2pink}{100.0}} & \textbf{\textcolor{ai2pink}{98.1}} & \textbf{\textcolor{ai2pink}{98.0}} & \textbf{\textcolor{ai2pink}{95.0}} \\
 & Ctrl-World & 3.76 & 4.66 & 22.4 & 20.1 & 3.98 & 4.42 & 5.4 & 5.9 & 24.5 & 32.4 & 49.9 & 54.6 & 53.0 & 56.6 \\
 & WEAVER & 5.35 & 6.98 & 42.3 & 51.4 & 3.60 & 4.37 & 5.0 & 6.0 & 30.4 & 28.1 & 47.9 & 49.5 & 50.8 & 46.7 \\
\addlinespace[2pt]
Agentic & Astra, RGB init. & 1.04 & \textbf{\textcolor{ai2pink}{0.80}} & 9.9 & 10.1 & \textbf{\textcolor{ai2pink}{1.10}} & \textbf{\textcolor{ai2pink}{1.07}} & \textbf{\textcolor{ai2pink}{1.1}} & \textbf{\textcolor{ai2pink}{1.1}} & 94.6 & 94.9 & -- & -- & 94.7 & 93.1 \\
 & Astra, GT init.$^\ast$ & 0.95 & 0.76 & 4.9 & 4.1 & 1.10 & 1.07 & 1.1 & 1.1 & 94.8 & 94.9 & -- & -- & 94.7 & 93.1 \\
\addlinespace[2pt]
Latent & LeWM & 18.47 & 19.40 & 94.5 & 101.2 & 15.38 & 17.61 & 26.7 & 29.3 & 20.2 & 17.1 & 48.0 & 53.0 & 50.0 & 50.0 \\
 & V-JEPA 2.1 & 10.17 & 11.34 & 68.0 & 62.9 & 5.96 & 7.00 & 5.8 & 6.3 & 3.3 & 0.6 & 50.0 & 49.0 & -- & -- \\
\midrule
\multicolumn{16}{@{}l}{\textsc{Flip}} \\[1pt]
Video gen. & Wan 2.2 & \textbf{\textcolor{ai2pink}{0.90}} & \textbf{\textcolor{ai2pink}{2.38}} & \textbf{\textcolor{ai2pink}{7.6}} & \textbf{\textcolor{ai2pink}{24.1}} & \textbf{\textcolor{ai2pink}{1.64}} & 2.49 & \textbf{\textcolor{ai2pink}{1.6}} & 2.5 & \textbf{\textcolor{ai2pink}{96.1}} & \textbf{\textcolor{ai2pink}{76.0}} & \textbf{\textcolor{ai2pink}{96.2}} & \textbf{\textcolor{ai2pink}{80.6}} & \textbf{\textcolor{ai2pink}{96.5}} & \textbf{\textcolor{ai2pink}{78.9}} \\
 & Ctrl-World & 3.21 & 4.05 & 33.1 & 41.0 & 3.50 & 3.98 & 3.5 & 4.2 & 72.9 & 56.8 & 78.1 & 72.1 & 73.2 & 67.8 \\
 & WEAVER & 4.48 & 7.07 & 53.7 & 63.0 & 2.96 & 4.07 & 4.0 & 4.4 & 31.4 & 11.2 & 57.2 & 52.7 & 52.9 & 50.0 \\
\addlinespace[2pt]
Agentic & Astra, RGB init. & 5.13 & 4.43 & 69.8 & 70.0 & 2.32 & \textbf{\textcolor{ai2pink}{1.99}} & 2.3 & \textbf{\textcolor{ai2pink}{2.1}} & 16.0 & 17.7 & -- & -- & 47.7 & 51.0 \\
 & Astra, GT init.$^\ast$ & 3.77 & 3.15 & 43.8 & 39.6 & 2.13 & 1.94 & 2.1 & 2.0 & 21.7 & 23.8 & -- & -- & 48.4 & 55.7 \\
\addlinespace[2pt]
Latent & LeWM & 17.32 & 15.16 & 110.0 & 110.6 & 15.41 & 12.43 & 19.5 & 19.1 & 16.4 & 0.9 & 52.0 & 50.0 & 50.0 & 50.0 \\
 & V-JEPA 2.1 & 5.58 & 6.51 & 73.0 & 78.0 & 4.27 & 3.61 & 4.9 & 4.9 & 22.0 & 23.9 & 48.0 & 56.0 & -- & -- \\
\midrule
\multicolumn{16}{@{}l}{\textsc{Rotate}} \\[1pt]
Video gen. & Wan 2.2 & \textbf{\textcolor{ai2pink}{0.58}} & \textbf{\textcolor{ai2pink}{0.80}} & \textbf{\textcolor{ai2pink}{3.7}} & \textbf{\textcolor{ai2pink}{10.3}} & 1.49 & 1.57 & 1.7 & 2.3 & \textbf{\textcolor{ai2pink}{97.1}} & \textbf{\textcolor{ai2pink}{86.3}} & \textbf{\textcolor{ai2pink}{99.3}} & \textbf{\textcolor{ai2pink}{87.7}} & \textbf{\textcolor{ai2pink}{99.3}} & \textbf{\textcolor{ai2pink}{90.0}} \\
 & Ctrl-World & 1.41 & 1.19 & 14.9 & 21.4 & 3.29 & 3.07 & 5.1 & 4.0 & 81.8 & 74.5 & 85.6 & 75.7 & 84.2 & 78.3 \\
 & WEAVER & 3.24 & 3.78 & 43.1 & 52.1 & 3.10 & 3.01 & 9.1 & 7.0 & 49.5 & 43.0 & 56.7 & 56.0 & 56.7 & 57.7 \\
\addlinespace[2pt]
Agentic & Astra, RGB init. & 1.96 & 1.59 & 86.0 & 82.6 & \textbf{\textcolor{ai2pink}{0.37}} & \textbf{\textcolor{ai2pink}{0.42}} & \textbf{\textcolor{ai2pink}{1.1}} & \textbf{\textcolor{ai2pink}{0.7}} & 35.2 & 43.2 & -- & -- & 54.7 & 53.0 \\
 & Astra, GT init.$^\ast$ & 1.31 & 1.11 & 21.2 & 18.8 & 0.34 & 0.39 & 1.1 & 0.6 & 71.0 & 66.8 & -- & -- & 77.9 & 73.0 \\
\addlinespace[2pt]
Latent & LeWM & 16.38 & 14.29 & 95.6 & 94.1 & 15.27 & 12.40 & 36.0 & 27.1 & 28.5 & 22.3 & 50.0 & 51.0 & 50.0 & 50.0 \\
 & V-JEPA 2.1 & 4.09 & 4.04 & 68.4 & 63.5 & 4.28 & 5.01 & 7.4 & 10.2 & 36.2 & 34.0 & 59.0 & 54.0 & -- & -- \\
\midrule
\multicolumn{16}{@{}l}{\textsc{Mixed}} \\[1pt]
Video gen. & Wan 2.2 & \textbf{\textcolor{ai2pink}{0.67}} & \textbf{\textcolor{ai2pink}{1.91}} & \textbf{\textcolor{ai2pink}{3.5}} & \textbf{\textcolor{ai2pink}{27.1}} & 1.21 & 1.60 & 1.3 & 2.3 & \textbf{\textcolor{ai2pink}{98.7}} & \textbf{\textcolor{ai2pink}{82.3}} & \textbf{\textcolor{ai2pink}{98.9}} & \textbf{\textcolor{ai2pink}{82.1}} & \textbf{\textcolor{ai2pink}{99.3}} & \textbf{\textcolor{ai2pink}{82.8}} \\
 & Ctrl-World & 3.27 & 4.22 & 40.4 & 54.0 & 2.79 & 3.25 & 3.1 & 4.6 & 43.4 & 38.8 & 62.1 & 59.2 & 62.9 & 59.8 \\
 & WEAVER & 6.52 & 7.97 & 73.3 & 88.2 & 2.91 & 3.98 & 4.6 & 5.4 & 3.6 & 2.6 & 46.3 & 46.5 & 48.9 & 47.3 \\
\addlinespace[2pt]
Agentic & Astra, RGB init. & 8.58\rlap{$^\dagger$} & 10.55\rlap{$^\dagger$} & 110.6 & 125.2 & \textbf{\textcolor{ai2pink}{0.50}} & \textbf{\textcolor{ai2pink}{0.49}} & \textbf{\textcolor{ai2pink}{0.7}} & \textbf{\textcolor{ai2pink}{0.7}} & 0.0 & 0.0 & -- & -- & 47.3 & 46.9 \\
 & Astra, GT init.$^\ast$ & 8.73 & 9.60 & 97.8 & 101.0 & 0.52 & 0.50 & 0.7 & 0.7 & 0.0 & 0.0 & -- & -- & 47.3 & 46.9 \\
\addlinespace[2pt]
Latent & LeWM & 16.64 & 20.04 & 128.4 & 131.8 & 16.64 & 22.86 & 21.5 & 25.9 & 19.2 & 18.2 & 54.0 & 54.0 & 50.0 & 50.0 \\
 & V-JEPA 2.1 & 7.65 & 8.13 & 98.7 & 108.0 & 4.60 & 5.36 & 6.4 & 6.8 & 0.0 & 3.7 & 50.0 & 51.0 & -- & -- \\
\bottomrule
\end{tabular}
\caption{Full-trajectory benchmark by task. ID: 100 training trajectories per task; OOD: 100 held-out trajectories per task. Bold marks the best value per task, metric and split, excluding the privileged row. $^\ast$Astra with true initial object poses. $^\dagger$Excludes two ID and four OOD initialization failures.}
\label{tab:wm-full-per-task}
\end{table}

\begin{table}[!htb]
\centering
\scriptsize
\setlength{\tabcolsep}{2.0pt}
\begin{tabular}{@{}ll*{14}{r}@{}}
\toprule
& & \multicolumn{4}{c}{\textbf{Object}} & \multicolumn{4}{c}{\textbf{End effector}} & \multicolumn{2}{c}{\textbf{\makecell{Average\\success/fail\\F1}}} & \multicolumn{4}{c}{\textbf{\makecell{Final success/fail\\prediction (\%)}}} \\
\cmidrule(lr){3-6} \cmidrule(lr){7-10} \cmidrule(lr){11-12} \cmidrule(lr){13-16}
& & \multicolumn{2}{c}{cm $\downarrow$} & \multicolumn{2}{c}{deg $\downarrow$} & \multicolumn{2}{c}{cm $\downarrow$} & \multicolumn{2}{c}{deg $\downarrow$} & \multicolumn{2}{c}{\% $\uparrow$} & \multicolumn{2}{c}{Head $\uparrow$} & \multicolumn{2}{c}{Pose $\uparrow$} \\
\textbf{Family} & \textbf{Model} & ID & OOD & ID & OOD & ID & OOD & ID & OOD & ID & OOD & ID & OOD & ID & OOD \\
\midrule
\multicolumn{16}{@{}l}{\textsc{Pick}\quad $n_{\mathrm{ID}}=204$, $n_{\mathrm{OOD}}=210$} \\[1pt]
Video gen. & Wan 2.2 & \textbf{\textcolor{ai2pink}{0.43}} & \textbf{\textcolor{ai2pink}{0.54}} & \textbf{\textcolor{ai2pink}{1.3}} & \textbf{\textcolor{ai2pink}{1.8}} & \textbf{\textcolor{ai2pink}{0.74}} & \textbf{\textcolor{ai2pink}{0.92}} & \textbf{\textcolor{ai2pink}{0.8}} & 1.3 & \textbf{\textcolor{ai2pink}{98.1}} & \textbf{\textcolor{ai2pink}{97.7}} & \textbf{\textcolor{ai2pink}{100.0}} & 99.7 & \textbf{\textcolor{ai2pink}{100.0}} & \textbf{\textcolor{ai2pink}{100.0}} \\
 & Ctrl-World & 0.66 & 0.86 & 2.8 & 3.6 & 0.98 & 1.21 & 1.4 & 1.5 & 97.7 & 96.9 & \textbf{\textcolor{ai2pink}{100.0}} & \textbf{\textcolor{ai2pink}{100.0}} & 99.0 & \textbf{\textcolor{ai2pink}{100.0}} \\
 & WEAVER & 0.91 & 1.07 & 4.0 & 7.1 & 1.11 & 1.37 & 2.0 & 2.6 & 96.8 & 96.4 & 98.7 & 99.7 & 97.0 & 97.0 \\
\addlinespace[2pt]
Agentic & Astra, RGB init. & 5.37\rlap{$^\dagger$} & 5.22\rlap{$^\dagger$} & 60.1 & 72.6 & 1.00 & 0.95 & 1.1 & \textbf{\textcolor{ai2pink}{1.1}} & 81.5 & 80.6 & -- & -- & 85.3 & 84.7 \\
 & Astra, GT init.$^\ast$ & 0.37 & 0.27 & 0.8 & 0.7 & 0.90 & 0.82 & 1.1 & 1.0 & 98.0 & 99.1 & -- & -- & 99.0 & 100.0 \\
\addlinespace[2pt]
Latent & LeWM & 7.90 & 8.92 & 56.6 & 88.3 & 7.86 & 9.01 & 15.0 & 14.7 & 76.8 & 73.9 & 77.8 & 81.5 & 73.8 & 81.8 \\
 & V-JEPA 2.1 & 2.80 & 2.96 & 5.3 & 6.6 & 2.44 & 2.64 & 2.7 & 2.7 & 89.6 & 93.7 & 96.8 & 96.9 & -- & -- \\
\midrule
\multicolumn{16}{@{}l}{\textsc{Place}\quad $n_{\mathrm{ID}}=150$, $n_{\mathrm{OOD}}=150$} \\[1pt]
Video gen. & Wan 2.2 & \textbf{\textcolor{ai2pink}{0.49}} & \textbf{\textcolor{ai2pink}{0.79}} & \textbf{\textcolor{ai2pink}{2.4}} & \textbf{\textcolor{ai2pink}{6.8}} & 0.84 & 1.03 & \textbf{\textcolor{ai2pink}{0.9}} & 2.1 & \textbf{\textcolor{ai2pink}{98.6}} & \textbf{\textcolor{ai2pink}{97.4}} & \textbf{\textcolor{ai2pink}{100.0}} & \textbf{\textcolor{ai2pink}{97.7}} & \textbf{\textcolor{ai2pink}{100.0}} & \textbf{\textcolor{ai2pink}{97.7}} \\
 & Ctrl-World & 0.95 & 1.17 & 9.2 & 10.4 & 1.07 & 1.17 & 1.6 & 1.6 & 97.4 & 94.3 & 98.6 & 94.9 & 96.8 & 93.2 \\
 & WEAVER & 1.13 & 1.63 & 10.5 & 12.0 & 1.13 & 1.46 & 1.9 & 2.1 & 93.5 & 88.5 & 94.8 & 92.8 & 97.2 & 86.5 \\
\addlinespace[2pt]
Agentic & Astra, RGB init. & 18.54\rlap{$^\dagger$} & 19.44\rlap{$^\dagger$} & 113.4 & 118.6 & \textbf{\textcolor{ai2pink}{0.81}} & \textbf{\textcolor{ai2pink}{0.76}} & 1.0 & \textbf{\textcolor{ai2pink}{1.0}} & 5.6 & 0.0 & -- & -- & 51.4 & 50.0 \\
 & Astra, GT init.$^\ast$ & 13.17\rlap{$^\dagger$} & 12.32\rlap{$^\dagger$} & 63.4 & 53.2 & 0.79 & 0.79 & 1.0 & 1.0 & 3.5 & 12.6 & -- & -- & 51.0 & 53.8 \\
\addlinespace[2pt]
Latent & LeWM & 9.39 & 9.90 & 62.1 & 68.4 & 8.83 & 9.96 & 16.5 & 17.9 & 49.6 & 44.6 & 58.1 & 53.6 & 52.5 & 49.3 \\
 & V-JEPA 2.1 & 3.50 & 3.62 & 12.2 & 12.0 & 2.77 & 2.99 & 2.5 & 2.4 & 56.1 & 47.1 & 55.3 & 57.3 & -- & -- \\
\midrule
\multicolumn{16}{@{}l}{\textsc{Flip}\quad $n_{\mathrm{ID}}=368$, $n_{\mathrm{OOD}}=368$} \\[1pt]
Video gen. & Wan 2.2 & \textbf{\textcolor{ai2pink}{0.49}} & \textbf{\textcolor{ai2pink}{1.15}} & \textbf{\textcolor{ai2pink}{6.5}} & \textbf{\textcolor{ai2pink}{20.9}} & \textbf{\textcolor{ai2pink}{0.81}} & \textbf{\textcolor{ai2pink}{1.19}} & \textbf{\textcolor{ai2pink}{1.1}} & \textbf{\textcolor{ai2pink}{1.8}} & \textbf{\textcolor{ai2pink}{95.7}} & \textbf{\textcolor{ai2pink}{85.0}} & \textbf{\textcolor{ai2pink}{96.8}} & \textbf{\textcolor{ai2pink}{80.9}} & \textbf{\textcolor{ai2pink}{95.9}} & \textbf{\textcolor{ai2pink}{77.1}} \\
 & Ctrl-World & 1.52 & 1.70 & 26.6 & 39.1 & 1.42 & 1.64 & 1.9 & 2.9 & 81.3 & 67.3 & 83.5 & 72.0 & 68.2 & 65.5 \\
 & WEAVER & 1.60 & 2.10 & 34.9 & 45.7 & 1.30 & 1.68 & 2.5 & 3.3 & 62.6 & 49.3 & 72.8 & 64.8 & 54.8 & 52.7 \\
\addlinespace[2pt]
Agentic & Astra, RGB init. & 3.82\rlap{$^\dagger$} & 4.13\rlap{$^\dagger$} & 98.0 & 101.4 & 2.32 & 2.11 & 3.5 & 3.6 & 15.6 & 16.4 & -- & -- & 51.3 & 49.2 \\
 & Astra, GT init.$^\ast$ & 2.84 & 2.96 & 40.5 & 41.1 & 2.11 & 2.08 & 3.3 & 3.5 & 26.0 & 24.6 & -- & -- & 55.5 & 56.0 \\
\addlinespace[2pt]
Latent & LeWM & 5.99 & 8.26 & 74.7 & 96.1 & 6.37 & 8.03 & 13.2 & 17.1 & 33.1 & 16.9 & 57.4 & 54.0 & 51.0 & 50.2 \\
 & V-JEPA 2.1 & 3.28 & 3.53 & 57.1 & 57.7 & 3.39 & 3.03 & 4.1 & 4.9 & 15.4 & 14.0 & 51.0 & 47.1 & -- & -- \\
\midrule
\multicolumn{16}{@{}l}{\textsc{Rotate}\quad $n_{\mathrm{ID}}=104$, $n_{\mathrm{OOD}}=104$} \\[1pt]
Video gen. & Wan 2.2 & \textbf{\textcolor{ai2pink}{0.41}} & \textbf{\textcolor{ai2pink}{0.56}} & \textbf{\textcolor{ai2pink}{3.4}} & \textbf{\textcolor{ai2pink}{10.4}} & \textbf{\textcolor{ai2pink}{0.74}} & \textbf{\textcolor{ai2pink}{0.85}} & \textbf{\textcolor{ai2pink}{1.3}} & \textbf{\textcolor{ai2pink}{1.6}} & \textbf{\textcolor{ai2pink}{96.5}} & \textbf{\textcolor{ai2pink}{89.2}} & \textbf{\textcolor{ai2pink}{100.0}} & \textbf{\textcolor{ai2pink}{90.2}} & \textbf{\textcolor{ai2pink}{99.1}} & \textbf{\textcolor{ai2pink}{91.2}} \\
 & Ctrl-World & 0.78 & 0.74 & 12.1 & 17.1 & 1.03 & 1.14 & 2.7 & 2.4 & 88.2 & 83.5 & 87.3 & 82.4 & 82.4 & 78.4 \\
 & WEAVER & 0.93 & 1.19 & 17.0 & 23.5 & 1.12 & 1.21 & 4.5 & 4.4 & 86.3 & 80.9 & 90.1 & 75.0 & 76.4 & 77.5 \\
\addlinespace[2pt]
Agentic & Astra, RGB init. & 2.45 & 2.01 & 93.1 & 94.4 & 1.15 & 1.39 & 3.9 & 2.7 & 27.8 & 18.0 & -- & -- & 57.0 & 48.6 \\
 & Astra, GT init.$^\ast$ & 1.52 & 1.77 & 24.1 & 37.2 & 1.10 & 1.33 & 3.8 & 2.7 & 62.9 & 31.9 & -- & -- & 63.0 & 53.3 \\
\addlinespace[2pt]
Latent & LeWM & 6.64 & 6.46 & 69.0 & 74.3 & 6.69 & 6.05 & 19.0 & 17.9 & 44.1 & 49.2 & 67.1 & 55.7 & 53.7 & 49.0 \\
 & V-JEPA 2.1 & 2.33 & 2.45 & 22.9 & 28.9 & 3.32 & 3.89 & 4.6 & 5.0 & 75.5 & 62.5 & 74.6 & 69.3 & -- & -- \\
\bottomrule
\end{tabular}
\caption{Interaction-segment benchmark by segment type; final success/fail prediction is reported as balanced accuracy. Bold marks the best value per type, metric and split, excluding the privileged row. $^\ast$Astra with true initial object poses. $^\dagger$Astra rows exclude segments in which the block fell off the table.}
\label{tab:wm-contact-per-task}
\end{table}

\end{document}